\documentclass[journal,twoside,web]{ieeecolor}
\usepackage{generic}
\usepackage{amsmath,amsfonts}
\usepackage{algorithmic}
\usepackage{algorithm}
\usepackage{array}
\usepackage[caption=false,font=footnotesize,labelfont=rm,textfont=rm]{subfig} 
\usepackage{textcomp}
\usepackage{stfloats}
\usepackage{url}
\usepackage{graphicx}
\usepackage{cite}
\usepackage{amssymb}
\usepackage{xcolor}
\usepackage[acronym]{glossaries}
\usepackage{hyperref}
\hypersetup{hidelinks}
\usepackage{orcidlink}
\usepackage{booktabs} 
\usepackage{siunitx}

\makeatletter
\def\fnum@figure{{\color{subsectioncolor}\sf Fig.~\thefigure}}
\def\fnum@table{{\color{subsectioncolor}\sf TABLE~\thetable}}
\makeatother
\DeclareMathOperator{\tr}{tr}

\DeclareMathOperator{\p95}{P_{95}}
\newcommand{\zAMR}{z_{\mathrm{AMR}}}
\newcommand{\zLRP}{z_{\mathrm{LRP}}}

\newacronym{GNSS}{GNSS}{global navigation satellite system}
\newacronym{ISM}{ISM}{industrial, scientific and medical}
\newacronym{BLE}{BLE}{Bluetooth low energy}
\newacronym{TOA}{TOA}{time of arrival}
\newacronym{TDOA}{TDOA}{time difference of arrival}
\newacronym{AOA}{AOA}{angle of arrival}
\newacronym{RF}{RF}{radio frequency}
\newacronym{SNR}{SNR}{signal-to-noise ratio}
\newacronym{FFT}{FFT}{fast Fourier transform}
\newacronym{FMCW}{FMCW}{frequency-modulated continuous-wave}
\newacronym{CPI}{CPI}{coherent processing interval}
\newacronym{CS}{CS}{chirp-sequence}
\newacronym{CFAR}{CFAR}{constant false-alarm rate}
\newacronym{OS-CFAR}{OS-CFAR}{ordered statistic constant false-alarm rate}
\newacronym{rD}{rD}{range-Doppler}
\newacronym{RCS}{RCS}{radar cross section}
\newacronym{FA}{FA}{false alarm}
\newacronym{LiDAR}{LiDAR}{light detection and ranging}
\newacronym{CUT}{CUT}{cell under test}
\newacronym{MLAT}{MLAT}{multilateration}
\newacronym{UWB}{UWB}{ultra-wideband}
\newacronym{PSO}{PSO}{particle swarm optimization}
\newacronym{LOS}{LOS}{line of sight}
\newacronym{HDOP}{HDOP}{horizontal dilution of precision}
\newacronym{FIM}{FIM}{Fisher information matrix}
\newacronym{RMSE}{RMSE}{root-mean-square error}
\newacronym{AMR}{AMR}{autonomous mobile robot}
\newacronym{IPS}{IPS}{indoor positioning system}
\newacronym{IMU}{IMU}{inertial measurement unit}
\newacronym{SLAM}{SLAM}{simultaneous localization and mapping}
\newacronym{GG}{GG}{GroundGazer}
\newacronym{NLOS}{NLOS}{non-line-of-sight}
\newacronym{CDF}{CDF}{cumulative distribution function}
\newacronym{LRP}{LRP}{local reference point}
\newacronym{OMOPSO}{OMOPSO}{optimized multi-objective particle swarm optimization}
\newacronym{MO}{MO}{multi-objective}
\newacronym{VND}{VND}{variable number of dimensions}
\newacronym{VND-MO}{VND-MO}{variable number of dimensions, multi-objective}
\newacronym{JPDA}{JPDA}{joint probabilistic data association}
\newacronym{NN}{NN}{nearest neighbor}
\newacronym{GNN}{GNN}{global nearest neighbor}
\newacronym{MCL}{MCL}{Monte Carlo localization}
\newacronym{KLD}{KLD}{Kullback--Leibler divergence}
\newacronym{RL}{RL}{reinforcement learning}
\newacronym{pdf}{pdf}{probability density function}
\newacronym{GA}{GA}{genetic algorithm}
\glsaddall

\makeatletter
\def\ps@submittedpreprint{%
  \ps@empty
  \def\@oddhead{\parbox{\textwidth}{\centering\sffamily\footnotesize
    This work has been submitted to the IEEE for possible publication.\\
    Copyright may be transferred without notice, after which this version may no longer be accessible.}}%
  \let\@evenhead\@oddhead}
\makeatother
\begin{document}

\title{RadarLRP---Part~II: Placement of Passive Reflectors with Multi-Objective Particle Swarm Optimization}
\author{Sven Hinderer\textsuperscript{\orcidlink{0009-0008-5230-3034}} and Bin Yang\textsuperscript{\orcidlink{0000-0002-8322-117X}}, \IEEEmembership{Senior Member, IEEE}
\thanks{The authors are with the Institute of Signal Processing and System Theory, University of Stuttgart, Stuttgart, Germany (corresponding author: Sven Hinderer, e-mail: sven.hinderer@iss.uni-stuttgart.de).}}

\markboth{}
{Hinderer and Yang: RadarLRP---Part~II: Placement of Passive Reflectors with Multi-Objective Particle Swarm Optimization}

\maketitle
\thispagestyle{submittedpreprint}

\begin{abstract}
RadarLRP is an indoor self-localization system for autonomous mobile robots.
A single-channel chirp-sequence radar senses passive ceiling reflectors at known positions.
We call these reflectors local reference points.
In Part~I of this two-part article, we presented the overall system, discussed the radar processing and localization, and performed experiments with both raytracing-simulated and real radar signals.
Part~II addresses the placement of the local reference points, which affects the robot localization.
The unidentifiable, passive reflectors cause ambiguity due to similar measurements at different locations.
An optimal local reference point placement minimizes the global positioning ambiguity and maximizes the local tracking accuracy for a given number of reflectors.
Unfortunately, the ambiguity and local tracking objectives conflict.
Further, installation and coverage constrain the reflector placement.
Its optimization is formulated as a constrained multi-objective optimization problem with a variable number of reflectors.
To solve this problem, we propose a particle swarm optimization algorithm.
It extends an established multi-objective particle swarm optimizer by mutations that add or remove local reference points, a permutation-invariant velocity update, and a physics-inspired routine that projects infeasible placements to feasible ones.
We test our algorithm in three rooms with simple shapes and different sizes.
It finds better reflector placements than brute-force random search.
Using raytracing-simulated radar signals and the localization framework of Part~I, we show that optimal reflector placements tend to lead to better localization.
\end{abstract}

\begin{IEEEkeywords}
Indoor localization, local reference point, mobile robots, multi-objective optimization, particle swarm optimization, radar, reference placement optimization, variable number of dimensions
\end{IEEEkeywords}
\glsresetall

\section{Introduction}
\label{sec:intro}
Many \gls{AMR} applications require positioning with absolute dm to cm accuracy, which satellite navigation cannot provide indoors. To achieve absolute indoor positioning, position references such as \gls{UWB} anchors, Wi-Fi access points, \gls{BLE} beacons, or visual markers \cite{review_indoor_pos_habil, review_indoor_loc, indoor_pos_review_2019, ips_review_2020} are installed at known locations.
The placement of these references determines where they are observable and how well they support positioning.
Its optimization is therefore an important step in the design of such systems \cite{iterative_placement_gdop, popt_nsga2, wiwi_ap_pso}.

In our RadarLRP system \cite{ipin_pascal, ipin_sven, irs25}, a low-cost, single-channel, mm-wave \gls{CS} radar \cite{infineon2023bgt60tr13c_datasheet} on the AMR is oriented towards the ceiling.
The radar observes passive retro-reflectors that are mounted on the ceiling at known positions and that we call \glspl{LRP} \cite{ipin_pascal}.
For each detected LRP, the radar measures its range and relative velocity in a \gls{rD} map.
In the companion paper Part~I \cite{radarlrp_part1}, we present the LRP detection and the \gls{AMR} localization with \gls{MCL}, and we demonstrate cm positioning accuracy with real radar hardware.

Compared with active references, passive LRPs are inexpensive and require no maintenance or power supply, but they cannot be identified with an ID.
Hence, different AMR positions may produce similar sets of LRP ranges, which makes positioning with RadarLRP ambiguous.
The LRP placement therefore affects both the global positioning ambiguity and the local positioning accuracy.
Low ambiguity and high accuracy are conflicting aims.
For example, regular LRP layouts can give good accuracy, but cause ambiguities that are hard to resolve.
In addition, the number of LRPs should be small to reduce cost, and the LRP placement must satisfy coverage and installation constraints in rooms of complex shape.
This results in a nonlinear, constrained, multi-objective optimization problem with a variable number of optimized parameters, which we solve with a \gls{PSO} algorithm.

\begin{figure}[t]
	\centering
	\includegraphics[width=0.6\linewidth]{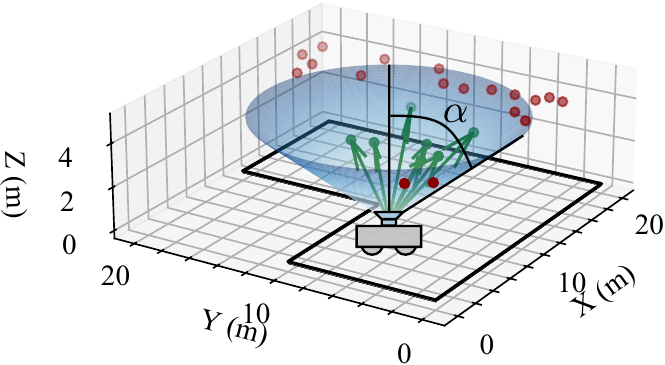}
	\caption{The theoretical RadarLRP model \cite{ipin_sven} used for the placement optimization of the local reference points (LRPs). The radar on the AMR is located at the cone vertex. Visible LRPs are shown as green dots and all other LRPs as red dots.}
	\label{fig:abstract_model}
\end{figure}

Fig.~\ref{fig:abstract_model} depicts the theoretical RadarLRP model that we use for the LRP placement optimization.
The radar with limited LRP sensing range detects the LRPs inside the cone above it.
Given an LRP placement and the AMR position and velocity, this model yields the exact LRP ranges and relative velocities.
The model omits \glspl{FA} and missed detections.
Its high abstraction level allows fast evaluation of many candidate LRP placements, a requirement of the LRP placement optimization.
All LRPs are installed at the same, known height, which simplifies their installation and prevents LRPs from shadowing each other.

\textbf{Contributions:} This article extends our conference paper \cite{ipin_sven} and makes three contributions.
\begin{itemize}
	\item Problem formulation: We formulate the LRP placement as a constrained, multi-objective problem with a variable number of LRPs.
	Two complementary objectives describe the global error regime, through the ambiguity of LRP range fingerprints, and the local error regime, through the \gls{HDOP}.
	Both objectives replace those of \cite{ipin_sven} and are conflicting.
	We search for Pareto optimal trade-offs instead of weighting these objectives due to the difficult choice of the weights as hyperparameters.

	\item Optimization algorithm: In our conference paper \cite{ipin_sven}, we extended \gls{OMOPSO} \cite{omopso} to a \gls{VND-MO} \gls{PSO} with LRP-count mutations, an assignment-based, permutation-invariant velocity update, and a force-based boundary condition routine for complex room geometries, but described it only briefly due to the page limit.
	In this article, we describe the complete algorithm, including its mechanisms to handle multiple objectives with a variable number of LRPs.

	\item Evaluation: We optimize LRP placements for three rooms of increasing size and compare them with the best random placements.
	Using raytracing-simulated baseband signals and the localization framework of Part~I \cite{radarlrp_part1}, we evaluate how optimized LRP placements lead to improved localization accuracy.
\end{itemize}
Together, Part~I \cite{radarlrp_part1} and this article describe our low-cost, high-accuracy indoor localization system and its implementation as a demonstrator.
The code of the placement optimization and the data of this article, i.e., the optimized and random LRP placements, the simulated baseband signals, and the localization results, are publicly available.\footnote{Code: \url{https://github.com/SvenHinderer/RadarLRP}. Data: \url{https://doi.org/10.5281/zenodo.25629710}.}

This article is structured as follows.
Section~\ref{sec:rel_works} reviews related work on radar-based positioning with reflectors and on position reference placement optimization.
Section~\ref{sec:model} introduces the system model and notation.
Section~\ref{sec:pso} formulates the LRP placement as a multi-objective optimization problem and defines the objectives.
Section~\ref{sec:vndmopso} presents our \gls{VND-MO} \gls{PSO} algorithm.
Section~\ref{sec:exp} evaluates the optimized LRP placements in terms of their objective values and of the resulting localization performance.
Finally, Sec.~\ref{sec:discussion} outlines future directions, and Sec.~\ref{sec:con} concludes this article.

\section{Related Work}
\label{sec:rel_works}
\subsection{Radar-Based Indoor Positioning With Reflectors}
Radar-based \glspl{IPS} with position references mostly employ semi-passive backscatter tags, whose modulation of the reflected signal makes them identifiable and separable from static clutter \cite{mm_siemens, hawkeye, van_atta_mimo_newer, dopplertag1, minav_drones}.
Fully passive reflectors are rarely used as position references, because they are difficult to identify and to separate from clutter \cite{radarlrp_part1}.
Part~I \cite{radarlrp_part1} reviews these systems in detail and relates them to RadarLRP.

\subsection{Position Reference Placement Optimization}
One key step in RadarLRP is the offline placement of the passive LRPs in a given room.
It affects both the LRP ambiguity and the AMR localization accuracy.
The spectrum of algorithms for nonlinear optimization of position reference placement is broad.
Heuristic, iterative placement of references \cite{greedy_iterative_placement, MI_pruning, iterative_placement_gdop} has low cost.
However, the performance of such methods is limited by simple heuristics and sequential placement, which is suboptimal.

Many studies, including ours, use metaheuristic algorithms.
They can be based on physics as in simulated annealing \cite{wifi_ap_simulated_annealing}, biological evolution as in evolutionary algorithms
\cite{popt_nsga2, mlat_nsga2, ga_anchor_node, ble_beacon_evolutionary_algo, placement_ea_drones}, swarm behavior like in our \gls{PSO} \cite{wiwi_ap_pso, ipin_pso_23, MI_pso}, and many more, as described in \cite{clever_algorithms}.

Deep \gls{RL} has increased in popularity for placement problems after its use for chip floorplanning in AlphaChip \cite{alphachip}.
It is also found in position reference placement problems \cite{ddpg_ap_placement, drl_ap_placement}.
Deep \gls{RL} is the most sophisticated of these approaches, but developing a deep \gls{RL} algorithm that substantially outperforms our \gls{PSO} would require considerable effort and is beyond the scope of this paper.

\gls{PSO} is simpler to implement, can handle multiple objectives and boundary conditions, and is highly parallelizable.
We optimize the 2D LRP coordinates, and PSO is well suited for such continuous-valued optimization.
\gls{OMOPSO} \cite{omopso}, which our algorithm extends, has shown high competitiveness compared with the popular \gls{GA} NSGA-II and other \gls{MO} \gls{PSO} variants on common \gls{MO} benchmarks \cite{nsga2vsomopso,mopso_benchmark, omopso}.

Common objectives for position reference placement optimization include coverage \cite{perm_ga, mlat_nsga2, popt_nsga2}, deployment cost \cite{iterative_placement_gdop, mlat_nsga2, wifi_ap_simulated_annealing, fingerprint_anchor_deployment}, objectives based on the \gls{FIM} \cite{greedy_iterative_placement, iterative_placement_gdop}, and feature/fingerprint diversity \cite{wiwi_ap_pso, fingerprint_anchor_deployment}.
Our LRP placement must consider the above optimization goals and additional constraints.

In our conference paper \cite{ipin_sven}, we introduced the \gls{PSO}-based LRP placement for RadarLRP and evaluated the resulting placements with noisy LRP ranges from the theoretical model.
This article differs from \cite{ipin_sven} in three points.
1) Both objectives are replaced, 2) the algorithm is described completely, and 3) the LRP placements are evaluated with raytracing-simulated radar signals and the localization framework of Part~I \cite{radarlrp_part1}.

\section{System Model and Notation}
\label{sec:model}
The theoretical model in Fig.~\ref{fig:abstract_model} is defined as follows.

\emph{Room:} The room is a polygonal 2D area $\Omega_{\mathrm{room}}\subset\mathbb{R}^2$.
We model its walls but no objects inside it.
Hence, the \gls{LOS} between the radar and an LRP can only be blocked by walls, which is a limitation of this work (see Sec.~\ref{sec:discussion}).

\emph{LRPs:} $R$ LRPs are located at $\underline{q}_j=[x_j, y_j, \zLRP]^T\in\mathbb{R}^3$, $1\leq j\leq R$, where $(\cdot)^T$ denotes the vector transpose.
All LRPs share the same room-dependent height $\zLRP$, so only their continuous $(x,y)$-coordinates are optimized.
The LRP positions form the set $\mathcal{R}=\{\underline{q}_j, 1\leq j\leq R \}$.

\emph{AMR:} The AMR position is the position $\underline{p}=[x, y, \zAMR]^T\in\mathbb{R}^3$ of its radar, which is mounted at the fixed height $\zAMR$.

\emph{Discretization:} For each AMR position, we can compute objectives that describe how well a given LRP placement supports localization at this position (Sec.~\ref{sec:pso}).
For the whole room, these objectives would have to be integrated over all AMR positions in $\Omega_{\mathrm{room}}$.
We approximate this integral by a sum over a planar grid of square grid elements of size $d\times d$ in the $xy$-plane, with $d=\SI{10}{cm}$ in this work.
The center $\underline{p}_i=[x_i, y_i, \zAMR]^T$ of grid element $i$ serves as its AMR position.
The $K$ grid element centers inside the room form the set $\mathcal{I}_{\mathrm{grid}}=\{\underline{p}_1,\,\dots,\,\underline{p}_K\}$ of evaluated AMR positions.

From each grid element $i$, only a subset of all LRPs is visible, whose indices form the set $\mathcal{J}_i\subseteq\{1,\,\dots,R\}$.
LRPs have to lie in the cone spanned by the radar, as shown in Fig.~\ref{fig:abstract_model}.
The cone models the visibility limitation through the angle-dependent antenna gains of the radar's transmit and receive antennas and the angle-dependent \gls{RCS} of the reflectors.
It also sets a boundary on the maximum LRP detection range.
As we consider planar LRP placements, this cone check is equivalent to a 2D disk model with radius $r_{\mathrm{disk}}=(\zLRP-\zAMR)\tan(\alpha)$, where $\alpha$ denotes the half-opening angle of the cone measured from its vertical axis.
In addition to this angle-based visibility restriction, LRPs need to have \gls{LOS} to the radar, tested through raycasting \cite{ipin_sven}.

The AMR at position $\underline{p}_i$ moves with the velocity vector $\underline{v}_i=[v_{i,x}, v_{i,y}, 0]^T\in\mathbb{R}^3$.
For each pair of the $i$-th AMR and the $j$-th LRP position, we define the so-called feature vector $\underline{m}_i^j=[r_i^j, v_i^j]^T\in\mathbb{R}^2$ containing the range $r_i^j$ and relative radial velocity $v_i^j$ between the AMR and the visible LRP $j\in\mathcal{J}_i$ for AMR localization.
The LRP feature set $\mathcal{Z}_i =\left\{\underline{m}_i^{j},j\in\mathcal{J}_i \right\}$ of AMR position $\underline{p}_i$ contains $R_i=|\mathcal{J}_i|$ LRP features.
The range between the AMR at $\underline{p}_i$ and the LRP at $\underline{q}_j$ is
\begin{equation}
	\label{eq:LRPrange}
	r_i^j=\|\underline{p}_i-\underline{q}_j\|.
\end{equation}
The relative radial velocity
\begin{equation}
	\label{eq:LRPvelocity}
	v_i^j= \underline{v}_i^T\frac{\underline{p}_i-\underline{q}_j}{\|\underline{p}_i-\underline{q}_j\|}
\end{equation}
is the component of the AMR velocity $\underline{v}_i$ along the line of sight from $\underline{q}_j$ to $\underline{p}_i$.
It is negative when the AMR approaches the LRP.
Velocity information will only be used during localization, but not in the following \gls{PSO}-based LRP placement optimization.

\section{LRP Placement Problem}
\label{sec:pso}
\subsection{Aims of LRP Placement}
\label{sec:problem}
The LRP placement determines the continuous $(x,y)$-coordinates of all LRPs in a given room.
It has three aims.
First, the ambiguity in positioning with RadarLRP, stemming from the unidentifiable, passive \glspl{LRP}, should be minimal.
Second, the positioning accuracy should be maximal once the ambiguity is resolved.
Third, the number of LRPs should be small, because fewer LRPs reduce system complexity and cost.
Too few LRPs, however, cause insufficient LRP coverage for reliable localization.
In addition, the LRP placement must satisfy installation constraints like minimum distances to walls and between LRPs.

\subsection{Optimization Problem}
An LRP placement with $R$ LRPs is described by the parameter vector $\underline{\theta}=[x_1, y_1,\,\dots\,,\,x_R, y_R]^T$, which holds the $x$ and $y$ coordinates of all LRPs.
Its length $\dim(\underline{\theta})=2R$ changes with the number of LRPs.
For a given number of LRPs $R$, we formulate the LRP placement as the multi-objective optimization problem \cite{ipin_sven}
\begin{align}
	&\min_{\underline{\theta}\in\Theta_R}\;\underline{f}(\underline{\theta})=\left[f_1(\underline{\theta}), f_2(\underline{\theta})\right]^T \\
	\label{eq:max_LRPs}\textrm{s.t.}\, & R\leq R_{\mathrm{max}},\\
	& R_i \geq 4\,\,\forall i\label{eq:coverage},\\
	&  \lVert\underline{q}_j-\underline{q}_{j'}\rVert \geq\SI{0.5}{m}\,\,\forall j\neq j'\label{eq:min_distance},\\
	&[x_j, y_j]^T\in\Omega_{\mathrm{LRP}}\label{eq:roomboundary}\,\,\forall j.
\end{align}
The objective $f_1$ quantifies the positioning ambiguity and $f_2$ the positioning accuracy.
They are defined in Secs.~\ref{sec:f1} and~\ref{sec:f2}.
Both objectives are minimized simultaneously.
Since they conflict, the solution of this problem is not a single LRP placement, but the set of Pareto optimal LRP placements defined in Sec.~\ref{sec:pareto}.
We call an LRP placement \emph{feasible} if it satisfies the constraints \eqref{eq:max_LRPs}--\eqref{eq:roomboundary}. The set of all feasible 2D LRP placements with $R$ LRPs is denoted by $\Theta_R$.
We solve this problem separately for each number of LRPs $R\leq R_{\mathrm{max}}$, i.e., the solution consists of one set of Pareto optimal LRP placements per $R$.
The number of LRPs could also be minimized as a third objective, which we do not consider in this work since using fewer \glspl{LRP} is not strictly better.
It reduces not only system cost, but also robustness to missed LRP detections.
The first constraint \eqref{eq:max_LRPs} bounds the maximum number of LRPs by $R_{\mathrm{max}}$.
The second constraint \eqref{eq:coverage} ensures a minimum number of 4 visible~\glspl{LRP} in all evaluated grid elements.
\Gls{MLAT} requires three references for planar localization, but since we do not know the LRP IDs and wish to have redundancy in case of undetected LRPs, we chose four.
We note, however, that the Bayesian localization algorithm of Part~I \cite{radarlrp_part1} can handle cases with fewer than three LRPs by using the prior AMR position information from the past.
We denote the lowest number of LRPs for which the PSO finds a feasible LRP placement by $R_{\mathrm{min}}$.
The third constraint \eqref{eq:min_distance} denotes a minimum distance of \SI{0.5}{m} between all~\glspl{LRP}, which facilitates installing LRPs and resolving them in the measured \gls{rD} maps.
The last constraint \eqref{eq:roomboundary} bounds LRPs to the area $\Omega_{\mathrm{LRP}}\subset \Omega_{\mathrm{room}}$, which keeps a distance of \SI{0.5}{m} to the room boundary, i.e., to the nearest wall.

\subsection{Pareto Optimality}
\label{sec:pareto}
The two objectives $f_1$ and $f_2$ are conflicting.
As we show in Sec.~\ref{sec:exp}, the LRP placement with the best $f_2$ tends to have a regular shape, e.g., an almost rectangular placement in a small room.
Such regular placements cause large ambiguities, i.e., a bad $f_1$.
A conventional approach combines multiple objectives into a single objective by a weighted linear combination.
The ideal trade-off between $f_1$ and $f_2$ is, however, unknown in advance, and finding suitable objective weights is a time-consuming hyperparameter optimization \cite{pareto_overview}.
We therefore search for the set of best trade-offs between the objectives defined by Pareto dominance \cite{mopso_review}.

Given $M$ objectives $f_m(\underline{\theta})$, $1 \leq m\leq M$, to be minimized, a solution $\underline{\theta}_1$ \emph{dominates} another solution $\underline{\theta}_2$ if
\begin{align}
	&f_m(\underline{\theta}_1)\le f_m(\underline{\theta}_2)\quad \forall m\quad \mathrm{and}\label{eq:dominance1}\\
	&f_m(\underline{\theta}_1)<f_m(\underline{\theta}_2)\quad \exists m,\label{eq:dominance2}
\end{align}
i.e., if it is not worse in any objective and better in at least one.
A solution that is not dominated by any other solution in a given set is \emph{non-dominated} w.r.t. this set.
A feasible solution that is non-dominated w.r.t. all feasible solutions with the same number of LRPs is \emph{Pareto optimal}.
The set of all Pareto optimal solutions is the \emph{Pareto optimal set}, and its image in objective space is the \emph{Pareto front} \cite{mopso_review}.
The Pareto front is unknown.
The goal of \gls{MO} optimization is to find many non-dominated solutions that are close to the Pareto front and spread along the whole front \cite{mopso_review}.

A relaxed form of dominance is $\epsilon$-dominance \cite{omopso}.
A solution $\underline{\theta}_1$ $\epsilon$-dominates $\underline{\theta}_2$ for some $\epsilon>0$ if \eqref{eq:dominance1} and \eqref{eq:dominance2} hold with $f_m(\underline{\theta}_1)$ replaced by $f_m(\underline{\theta}_1)/(1+\epsilon)$.
It is used to bound the number of reported solutions (Sec.~\ref{sec:leader_sets}).

\begin{figure}[h!]
	\centering
	\includegraphics[width=0.7\linewidth]{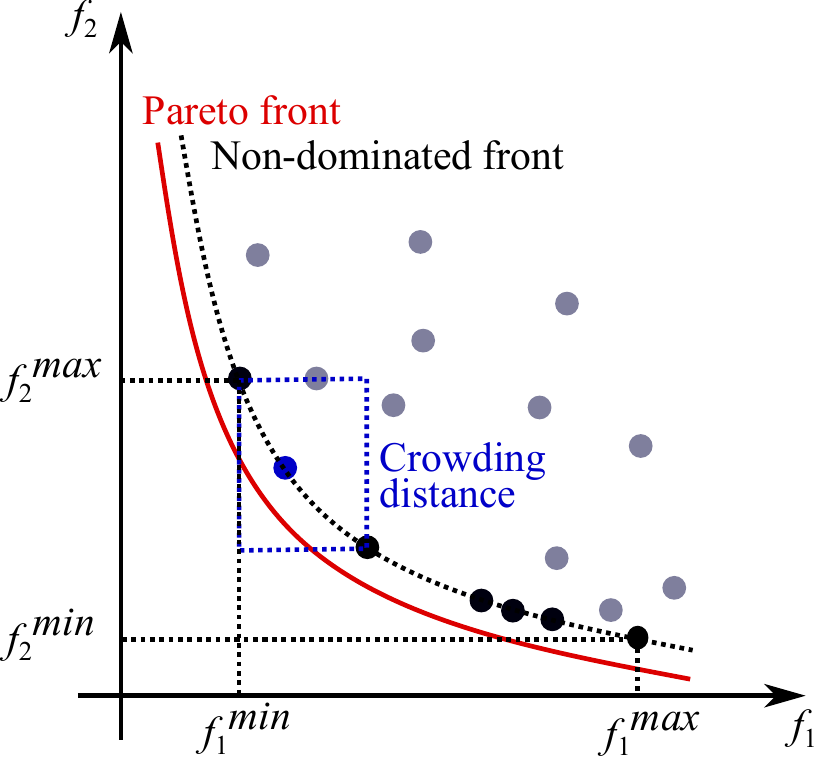}
	\caption{Solutions (dots) in objective space with two objectives $f_1$ and $f_2$, where lower values are better. Black dots form the non-dominated front, gray dots are dominated solutions, and the rectangle spanned by the two neighbors of the blue dot defines its crowding distance (Sec.~\ref{sec:crowding}).}
	\label{fig:pareto}
\end{figure}

Fig.~\ref{fig:pareto} depicts a typical set of solutions (dots) in objective space for two objectives $f_1$ and $f_2$.
The found non-dominated solutions (black dots) form the \emph{non-dominated front}, which approximates the Pareto front.
Feasible but dominated solutions (gray dots) are ignored.
From the reported non-dominated front, the user can choose their favorite LRP placement that satisfies the localization system requirements best in an objective or subjective sense.

\subsection{Crowding Distance}
\label{sec:crowding}
To prune the number of non-dominated solutions, and to guide the search towards sparse regions in objective space, \gls{OMOPSO} adopts the crowding distance from NSGA-II \cite{nsga2}.
The crowding distance of a solution is the sum of the side lengths of the rectangle spanned by its two neighbors on the non-dominated front, as shown for the blue dot in Fig.~\ref{fig:pareto}.
For this sum, each side length is normalized by the value range of the corresponding objective, i.e., divided by $f_m^{\mathrm{max}} - f_m^{\mathrm{min}}$.
The two outer solutions of the front, i.e., the solutions with the lowest $f_1$ and the lowest $f_2$, have crowding distance $\infty$ \cite{nsga2}.

\subsection{Ambiguity Objective $f_1$}
\label{sec:f1}
The first objective $f_1$ quantifies the ambiguity in RadarLRP's positioning.
For this purpose, we view RadarLRP as a fingerprinting system \cite{ipin_pascal}.
In fingerprinting, a characteristic measurement, the fingerprint, is stored for each grid element.
Positioning is then performed by table lookup, i.e., by selecting the grid element whose stored fingerprint matches the measured fingerprint best.
For RadarLRP, the simplest fingerprint of grid element $i$ could be its ranges $r_i^j$ to all visible LRPs as in its LRP feature set $\mathcal{Z}_i$.
Unlike a feature vector, which describes a single LRP, a fingerprint describes a whole grid element.
Because the passive LRPs have no measurable IDs, this fingerprint contains only ranges without LRP association.
Hence, multiple grid elements may have similar or identical fingerprints, which makes the \gls{AMR} localization ambiguous.
This is a global ambiguity because grid elements far away may have similar fingerprints.
The worst-case ambiguity happens when a static \gls{AMR} ($v_i^j=0\,\,\forall i,j$) is initialized from an unknown position.

To reduce the fingerprint ambiguity, we use a different fingerprint definition in comparison to \cite{ipin_pascal} and \cite{ipin_sven}.
We face two problems.
1) The number of visible LRPs varies per grid element because the final LRP placement will not be spatially uniform.
This complicates the comparison of fingerprints of varying length from different grid elements.
2) Evaluating the ambiguity of one grid element requires comparing its fingerprint with the fingerprints of all other $K-1$ grid elements, leading to $O(K^2)$ operations for all $K$ grid elements.
This becomes expensive for large rooms and small grid elements.

\begin{figure}
	\centering
	\includegraphics[width=0.7\linewidth]{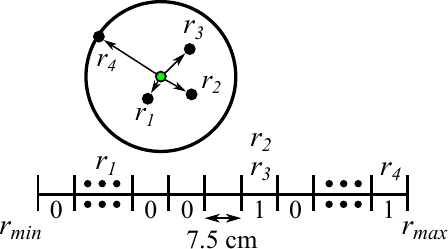}
	\caption{To compute the fixed-length binary fingerprint of an \gls{AMR} position (green dot), the true 3D ranges from the radar position to its visible LRPs (black dots) are computed. Those ranges then fall into discretized range bins of width \SI{7.5}{cm}. The binary vector of bin values $\underline{b}_i=[0,\dots,0,1,0,\dots,0,1,0,\dots,0,1]^T$ is the fingerprint.}
	\label{fig:fingerprint}
\end{figure}

We therefore define a fixed-length binary fingerprint.
Instead of directly using the variable number of ranges in $\mathcal{Z}_i$, we divide the range interval $[r_{\mathrm{min}}, r_{\mathrm{max}}]$ into $N_b$ range bins of width $\Delta_b$, similar to the \gls{FFT} bins in a radar range profile.
Its lower bound is the minimum detectable LRP range $r_{\mathrm{min}}=\zLRP-\zAMR$. The upper bound $r_{\mathrm{max}}$ is rounded up to the next range bin.
We use $\Delta_b=\SI{7.5}{cm}$, which equals the range resolution $c/(2B)$ with the bandwidth $B=\SI{2}{GHz}$ of our localization experiments in Sec.~\ref{sec:exp_loc}, where $c$ is the speed of light.
It lies between the range resolutions of \SI{15}{cm} and \SI{3.75}{cm} with $B=\SI{1}{GHz}$ and $B=\SI{4}{GHz}$, the lowest and highest bandwidths investigated with our demonstrator in Part~I \cite{radarlrp_part1}.
The binary fingerprint $\underline{b}_i=[b_{i,1},\,\dots\,,b_{i,N_b}]^T\in\{0,1\}^{N_b}$ of grid element $i$ is
\begin{equation}
	\label{eq:fingerprint}
	b_{i,n}=
	\begin{cases}
		1, & \exists j\in\mathcal{J}_i: r_i^j\in\mathcal{B}_n,\\
		0, & \mathrm{else},
	\end{cases}
\end{equation}
where $\mathcal{B}_n=[r_{\mathrm{min}}+(n-1)\Delta_b,\, r_{\mathrm{min}}+n\Delta_b)$ is the $n$-th range bin,
i.e., a vector of the form $\underline{b}_i=[0,\dots,0,1,0,\dots,0,1,0,\dots,0,1]^T$ with a one in each range bin that contains at least one LRP range.
LRPs whose ranges fall into the same range bin are only counted once, as with $r_2$ and $r_3$ in Fig.~\ref{fig:fingerprint}.
This reflects the ambiguity in detection, where we cannot differentiate LRPs whose ranges fall into the same range bin at zero Doppler.
Such a fixed-length binary fingerprint greatly simplifies the comparison of fingerprints.
The computation of the binary fingerprint for a given AMR position $\underline{p}_i$ is visualized in Fig.~\ref{fig:fingerprint}.

To measure the difference between the binary fingerprints of two grid elements, we use the low-cost Hamming distance $d_H(\cdot,\cdot)$, i.e., the number of bins in which two fingerprints differ.
Similar fingerprints with high ambiguity have a low Hamming distance.
We focus on the grid elements with high ambiguity, so that the AMR can be initialized from anywhere in the room.
For each grid element $i$, it is therefore sufficient to consider the $T$ grid elements $i_1,\,\dots\,,i_T$ with the most similar fingerprints, i.e., with the lowest Hamming distances to $\underline{b}_i$, $T\leq K-1$.
We define the value of the $f_1$ map in grid element $i$ as the reciprocal of the mean of these $T$ Hamming distances
\begin{equation}
	\label{eq:f1map}
	f_{1,i} = \frac{1}{\frac{1}{T}\sum_{\ell=1}^{T} d_H(\underline{b}_i,\underline{b}_{i_\ell})}.
\end{equation}
A high $f_{1,i}$ hence indicates a high ambiguity, which we minimize.
We set $T=20$.
In preliminary experiments, larger values of $T$ mainly smoothed the $f_1$ map, while its structure remained almost identical.
We compute the $T$ nearest neighbors of each of the $K$ fingerprints with Faiss \cite{faiss} using an exact search.

The scalar objective $f_1$ for a given LRP placement is the 95th percentile $\p95$ of the $f_1$ map
\begin{equation}
	f_1 = \p95\left(\left\{ f_{1,i} \right\}_{i=1}^{K}\right).
\end{equation}
Compared with, e.g., the mean or the median, $\p95$ puts more emphasis on the grid elements with high ambiguity.
Examples of $f_1$ maps and of the following $f_2$ maps are shown in Sec.~\ref{sec:exp_pso}.

\subsection{Accuracy Objective $f_2$}
\label{sec:f2}
While the $f_1$ objective considers the localization ambiguity, which leads to large global position errors, the second objective $f_2$ takes the small error regime into account.
It describes local positioning accuracy in the absence of ambiguity.
Therefore, we assume that all LRP peaks in the \gls{rD} maps are measured with sufficient resolution and accuracy to assign them correctly to their LRPs.
In this case, RadarLRP becomes a simpler \gls{MLAT} system, where the \acrfull{HDOP} \cite{dops} can be applied to quantify the LRP placement quality.

For an idealized \gls{MLAT} system with absolute range measurements, we assume independently measured LRP ranges with zero-mean, i.i.d., Gaussian noise for all LRPs.
Since we know the AMR height $\zAMR$, only the horizontal AMR position is estimated.
The matrix $\mathbf{H}_i$ for AMR grid element $i$ contains the geometric information of the LRP placement and is computed with the positions of the LRPs $j\in\mathcal{J}_i$ visible from $\underline{p}_i$ as \cite{ipin25}
\begin{align}
	\mathbf{H}_i = \left[\underline{h}_{i,j}\right]^T_{j\in\mathcal{J}_i} \quad\mathrm{with}\quad
	\underline{h}_{i,j} = \begin{bmatrix} 1 & 0 & 0\\ 0 & 1 & 0\end{bmatrix}\frac{\underline{p}_i-\underline{q}_j}{\lVert\underline{p}_i-\underline{q}_j \rVert},
\end{align}
i.e., its rows are the horizontal components of the unit vectors pointing from the LRPs to the AMR, which are the derivatives of the 3D LRP ranges w.r.t. the AMR coordinates $x$ and $y$.
With $\mathbf{P}_i=\left(\mathbf{H}_i^T\mathbf{H}_i\right)^{-1}\in\mathbb{R}^{2\times 2}$, the \gls{HDOP} \cite{ipin25, dops} is the value of the $f_2$ map
\begin{align}
	f_{2,i} = \mathrm{HDOP}(\underline{p}_i) = \sqrt{\tr(\mathbf{P}_i)} = \sqrt{[\mathbf{P}_i]_{1,1}+[\mathbf{P}_i]_{2,2}},
	\label{eq:rmse_ideal}
\end{align}
where $\tr(\cdot)$ denotes the trace of a matrix.
The scalar objective $f_2$ is the mean HDOP of all grid elements
\begin{equation}
	f_2 = \frac{1}{K}\sum_{i=1}^K f_{2,i}.
\end{equation}
To simplify the optimization problem, and as the \gls{SNR} of LRPs is difficult to estimate, we omit both SNR and Doppler in the objectives.

\section{Variable-Dimension Multi-Objective PSO}
\label{sec:vndmopso}
To solve the above nonlinear, nondifferentiable, multi-objective optimization problem with a variable number of LRPs subject to multiple constraints, we propose an advanced~\gls{PSO} algorithm.
Instead of reporting back one optimized LRP placement, it outputs a set of non-dominated solutions with different numbers of LRPs and different objective values.
Since the length $\dim(\underline{\theta})=2R$ of the optimized vector varies with the number of LRPs, such problems are said to have a \gls{VND} \cite{vndpso}.
Throughout this article, we use the number of LRPs $R$ instead of the dimension.
A few works on \gls{VND-MO} \gls{PSO} exist, e.g., for robot path planning \cite{vndmopso}, gene selection \cite{vndmopso2014}, and wireless sensor network deployment \cite{vndpso_wireless_net}.

We first describe the basic PSO algorithm and its high-level \gls{VND-MO} functionality, followed by a detailed description of the iterative PSO routine.

\subsection{Particles and Swarm}
\gls{PSO} \cite{pso} is a meta-heuristic algorithm that mimics the collective behavior of a swarm of particles.
Each particle $k$ of the swarm $\mathcal{P}$ has a position\footnote{In swarm optimization, the position vector $\underline{\theta}^k$ contains all optimized parameters and is unrelated to the AMR and LRP positions.} $\underline{\theta}^k=[x^k_{1},y^k_{1},\,\dots\,,x^k_{R},y^k_{R}]^T$, which is a candidate solution, here a 2D LRP placement. We only optimize the 2D LRP coordinates but store the 3D LRP positions, which are required to compute the LRP ranges.
A particle's \emph{pbest} solution is the best position that it has visited so far.
All particles share the \emph{gbest} solution, the best position found by the swarm as a whole.
The \emph{pbest} and \emph{gbest} solutions guide the search of a particle and are therefore called \emph{leaders}.
During each~\gls{PSO} iteration $o$, a particle $k$ is updated by first calculating its velocity vector $\underline{v}^{k}(o)=[v^k_{x,1}, v^k_{y,1},\,\dots\,,v^k_{x,R}, v^k_{y,R}]^T$ with~\cite{omopso}
\begin{equation}
	\begin{aligned}
		\underline{v}^{k}(o) =  w\underline{v}^{k}(o-1)\:&+c_{1}r_{1}(\underline{\theta}^k_{\mathrm{pbest}}-\underline{\theta}^{k}(o-1))\\\:&+ c_{2}r_2(\underline{\theta}_{\mathrm{gbest}}-\underline{\theta}^{k}(o-1))
		\label{eq:velocity}.
	\end{aligned}
\end{equation}
The first term on the right-hand side keeps a fraction of the previous velocity, weighted by the inertia $w$.
The second term pushes the particle $k$ towards its~\emph{pbest} leader and has a random factor $r_1$ and a cognitive factor $c_1$.
The third term moves the particle $k$ towards the~\emph{gbest} leader and has another random factor $r_2$ and a social factor $c_2$.
Following \gls{OMOPSO} \cite{omopso}, we randomly draw $w\sim\mathcal{U}(0.1, 0.5)$, $c_1, c_2\sim\mathcal{U}(1.5, 2.0)$, $r_1,r_2\sim\mathcal{U}(0.0, 1.0)$ in each velocity update.
The particle then moves according to
\begin{align}
	\underline{\theta}^{k}(o) = \underline{\theta}^{k}(o-1) + \underline{v}^{k}(o).
	\label{eq:position}
\end{align}

\subsection{Variable Number of LRPs: Upmutation and Downmutation}
Two mutation operations let a particle add LRPs to or remove LRPs from its placement, which enables the optimization with a variable number of LRPs.
This choice is inspired by \cite{vndpso}, which proposed such dimension mutation operations for a single-objective PSO algorithm and later for a \gls{VND-MO} PSO algorithm for robot path planning \cite{vndmopso}.
We name our LRP-count mutation operations \emph{upmutation} and \emph{downmutation}.
Both operations can be applied sequentially several times to add or remove multiple LRPs.

\begin{figure}[h!]
	\centering
	\includegraphics[width=0.5\linewidth]{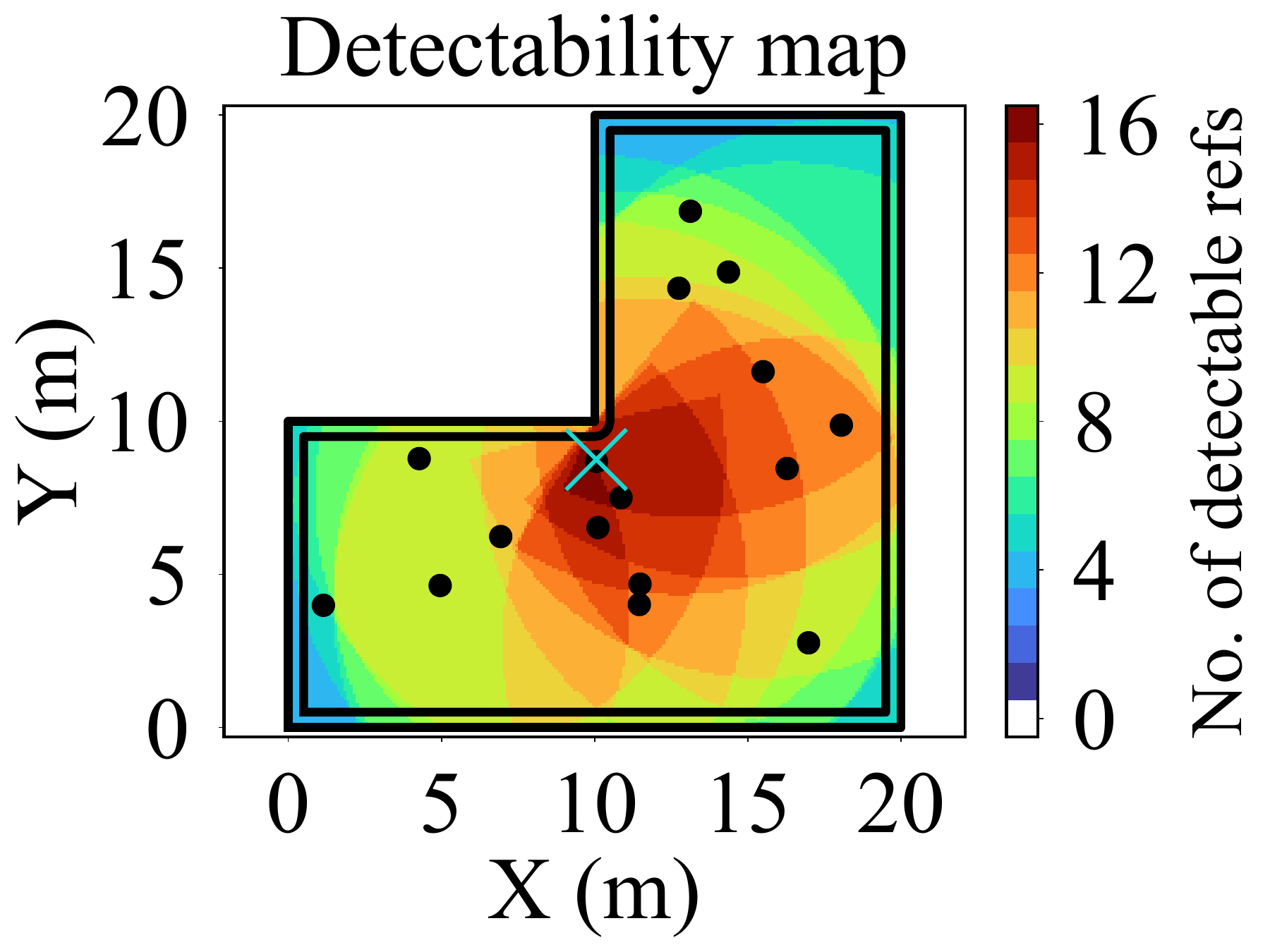}
	\caption{\emph{Downmutation}: We remove the crossed-out LRP (black dot) where most LRPs are visible to avoid coverage violations after \emph{downmutation}. The background is the detectability map, i.e., the number of visible LRPs $R_i$ in each grid element.}
	\label{fig:downmutation}
\end{figure}

\emph{Upmutation}: As long as the particle has fewer than $R_{\mathrm{max}}$ LRPs \eqref{eq:max_LRPs}, we append a new LRP at a random position inside $\Omega_{\mathrm{LRP}}$ (the inner boundary in Fig.~\ref{fig:downmutation}) to $\underline{\theta}^k$.
Its velocity is initialized randomly and appended to $\underline{v}^k$.

\emph{Downmutation}: Random LRP deletion would create many coverage violations.
Instead, we determine the cluster of connected grid elements with maximum $R_i$ in $\mathcal{I}_{\mathrm{grid}}$ and compute its centroid. We then remove the LRP closest to this centroid. The procedure is shown in Fig.~\ref{fig:downmutation}.

\subsection{Leader Sets for Multiple Objectives and a Variable Number of LRPs}
\label{sec:leader_sets}
For optimizing multiple objectives, the \emph{gbest} solution becomes a set of non-dominated solutions, from which one leader is selected for each particle \cite{mopso_review}.
To determine which solutions to keep in a solution set, and how to draw single \emph{gbest} leaders from a solution set for the particle velocity update \eqref{eq:velocity}, \gls{OMOPSO} makes use of Pareto dominance, $\epsilon$-dominance \cite{omopso}, and crowding distance \cite{nsga2}.
We extend \gls{OMOPSO} to a \gls{VND-MO} \gls{PSO} so that the number of LRPs can vary.

\emph{Pbest} set: Instead of holding a single \emph{pbest} solution as in \gls{OMOPSO}, our particles save one \emph{pbest} solution per number of LRPs.
Each holds the most recent, feasible, and Pareto non-dominated solution the particle has found with this number of LRPs.

\emph{Gbest} set:
In \gls{OMOPSO}, the single \emph{gbest} solution shared by the swarm becomes a set of Pareto non-dominated solutions.
The size of this set is bounded.
If the number of solutions exceeds the maximum size, only solutions with the largest crowding distance are preserved \cite{omopso}.
We extend this solution set to what we call the \emph{gbest} set, where we have one set of non-dominated solutions per number of LRPs.
We set the maximum number of \emph{gbest} solutions per number of LRPs to 50.

$\epsilon$-archive:
OMOPSO employs a third solution set, an external archive \cite{mopso_review} named $\epsilon$-archive, which is reported back by the algorithm after optimization.
It contains all solutions that entered the \emph{gbest} set and that are non-dominated following $\epsilon$-dominance.
We adopt the $\epsilon$-archive with a similar extension as the \emph{gbest} set, where we have one non-dominated solution set per number of LRPs.
However, the found number of solutions with $f_1$ and $f_2$ does not require pruning.
Therefore, we set $\epsilon$ to a negligible value of $\epsilon=10^{-6}$ for both objectives.

\subsection{PSO Optimization Loop}
\label{sec:pso_loop}
The pseudo-code of the PSO loop is given in Algorithm~\ref{alg:optloop}.
After initializing all particles and leader sets, we update all particles $k\in\mathcal{P}$ in each iteration $o$.
To update a particle, one \emph{pbest} and one \emph{gbest} leader are drawn from the respective leader sets.
With those two leaders, the particle velocity vector $\underline{v}^k(o)$ is computed and the particle position $\underline{\theta}^k(o)$ is updated using this velocity vector and a subsequent boundary condition routine.
After the boundary condition routine, the objectives $f_1, f_2$ are evaluated w.r.t. the particle's position.
Then, the \emph{pbest} set, the \emph{gbest} set, and the $\epsilon$-archive are updated.
We directly update the shared \emph{gbest} set and the $\epsilon$-archive after each particle update (inner loop), whereas \gls{OMOPSO} updates them after each swarm update (outer loop).
This gives direct access to the updated \emph{gbest} set with little runtime overhead.
Next, LRP-count mutations may add LRPs to or remove LRPs from the particle.
Finally, mutation operations that re-initialize existing LRPs in a particle follow.
Such mutations increase exploration at the cost of less exploitation.
After the inner loop over all particles, we check the stop condition.
We stop optimizing if we find no solution that Pareto dominates any solution in the \emph{gbest} set in 50 consecutive iterations or if the maximum iteration number $o_{\mathrm{max}}=500$ is reached.
Finally, the algorithm returns the $\epsilon$-archive.

\begin{algorithm}
	\caption{PSO loop}
	\label{alg:optloop}
	\begin{algorithmic}[1]
		\STATE Initialize swarm and leaders Sec.~\ref{sec:init_swarm}
		\FOR{$o = 1$ \TO $o_{\mathrm{max}}$}
		\FORALL{$k \in \mathcal{P}$}
		\STATE $\text{\emph{pbest}}_k,\text{\emph{gbest}}_k  \gets \text{Leader selection Sec.~\ref{sec:leader_selection}} $
		\STATE $\underline{v}^k(o) \gets \text{Velocity update \eqref{eq:velocity}}$ Sec.~\ref{sec:vel_pos_update}
		\STATE $\underline{\theta}^k(o) \gets \text{Position update \eqref{eq:position}}$ Sec.~\ref{sec:vel_pos_update}
		\STATE $\underline{\theta}^k(o) \gets \text{Boundary cond. routine Sec.~\ref{sec:boundary_cond}}$
		\STATE $f_{1},f_{2} \gets \text{Particle evaluation Sec.~\ref{sec:eval_updates}}$
		\STATE $\text{\emph{pbest}/\emph{gbest} set, } \epsilon\text{-archive}\gets\text{Leader upd. Sec.~\ref{sec:eval_updates}}$
		\STATE $\underline{v}^k(o),\underline{\theta}^k(o) \gets \text{LRP-count mutation Sec.~\ref{sec:dim_mutation}}$
		\STATE $\underline{v}^k(o),\underline{\theta}^k(o) \gets \text{Mutation Sec.~\ref{sec:mutation}}$
		\ENDFOR
		\IF{stop condition is \TRUE~Sec.~\ref{sec:pso_loop}}
		\STATE \textbf{break}
		\ENDIF
		\ENDFOR
	\RETURN $\epsilon$\text{-archive}
	\end{algorithmic}
\end{algorithm}

\subsection{Initialize Swarm and Leaders}
\label{sec:init_swarm}
Our particle swarm has $|\mathcal{P}|=500$ particles.
Each particle has to find an initial, feasible LRP placement.
The number of LRPs in this initial placement is drawn from the discrete uniform distribution over $\left\{R_{\mathrm{max}}-V,\,\dots\,,R_{\mathrm{max}}\right\}$.
We set this range by hand and choose $R_{\mathrm{max}}$ and $V$ depending on the room.
The LRPs are then placed uniformly at random inside the continuous area $\Omega_{\mathrm{LRP}}$.
As such LRP placements often contain constraint violations, we run the boundary condition routine to fix them as explained in Sec.~\ref{sec:boundary_cond}.
If this fails, we repeat the process until a feasible LRP placement for a particle is found.
$R_{\mathrm{max}}$ and $R_{\mathrm{max}}-V$ above have to be set such that this is possible.
The initial velocity components $[v^k_{x,j}(0),v^k_{y,j}(0)]^T\in\underline{v}^k(0)$ of each LRP $j$ are randomly drawn from the Gaussian $v^k_{x,j}(0),v^k_{y,j}(0)\sim\mathcal{N}\left(0, \left(\SI{0.3}{m/step}\right)^2\right)$.
Then, the objective functions are evaluated w.r.t. this initial particle LRP placement.

The initial LRP placement enters the \emph{pbest} set of the respective particle as its \emph{pbest} solution for this number of LRPs.
Every solution tries to enter the shared \emph{gbest} set following Pareto dominance and the maximum set size for each number of LRPs.
If the particle solution is not Pareto dominated by a solution in the \emph{gbest} set, it also tries to enter the $\epsilon$-archive following the $\epsilon$-dominance criterion.

\subsection{Leader Selection}
\label{sec:leader_selection}
The particle velocity update \eqref{eq:velocity} requires one \emph{pbest} and one \emph{gbest} leader.
For the \emph{pbest} leader selection, we choose the solution in the particle's \emph{pbest} set whose number of LRPs is closest to the particle's current number of LRPs.
When a particle was previously mutated to a number of LRPs for which no solution in its \emph{pbest} set exists yet, these numbers may differ.
Those cases are handled in the following velocity update section.

For the \emph{gbest} leader selection, we similarly first select the number of LRPs in the \emph{gbest} set which is closest to the particle's number of LRPs.
We then follow the selection process of \gls{OMOPSO} for the \emph{gbest} solutions with this number of LRPs.
If only one non-dominated solution exists for this number of LRPs, it becomes the \emph{gbest} leader.
Otherwise, two of these \emph{gbest} solutions are drawn randomly with equal probability.
The two drawn solutions then perform a binary tournament, where the solution with the larger crowding distance wins and becomes the \emph{gbest} leader.
This focuses the search on less explored regions in the objective space while retaining explorative randomness in the \emph{gbest} leader selection.

\subsection{Velocity and Position Update}
\label{sec:vel_pos_update}
\begin{figure}[h]
	\centering
	\subfloat[Standard PSO: Erratic vectors in the particle velocity computation.]{%
		\includegraphics[width=0.23\textwidth]{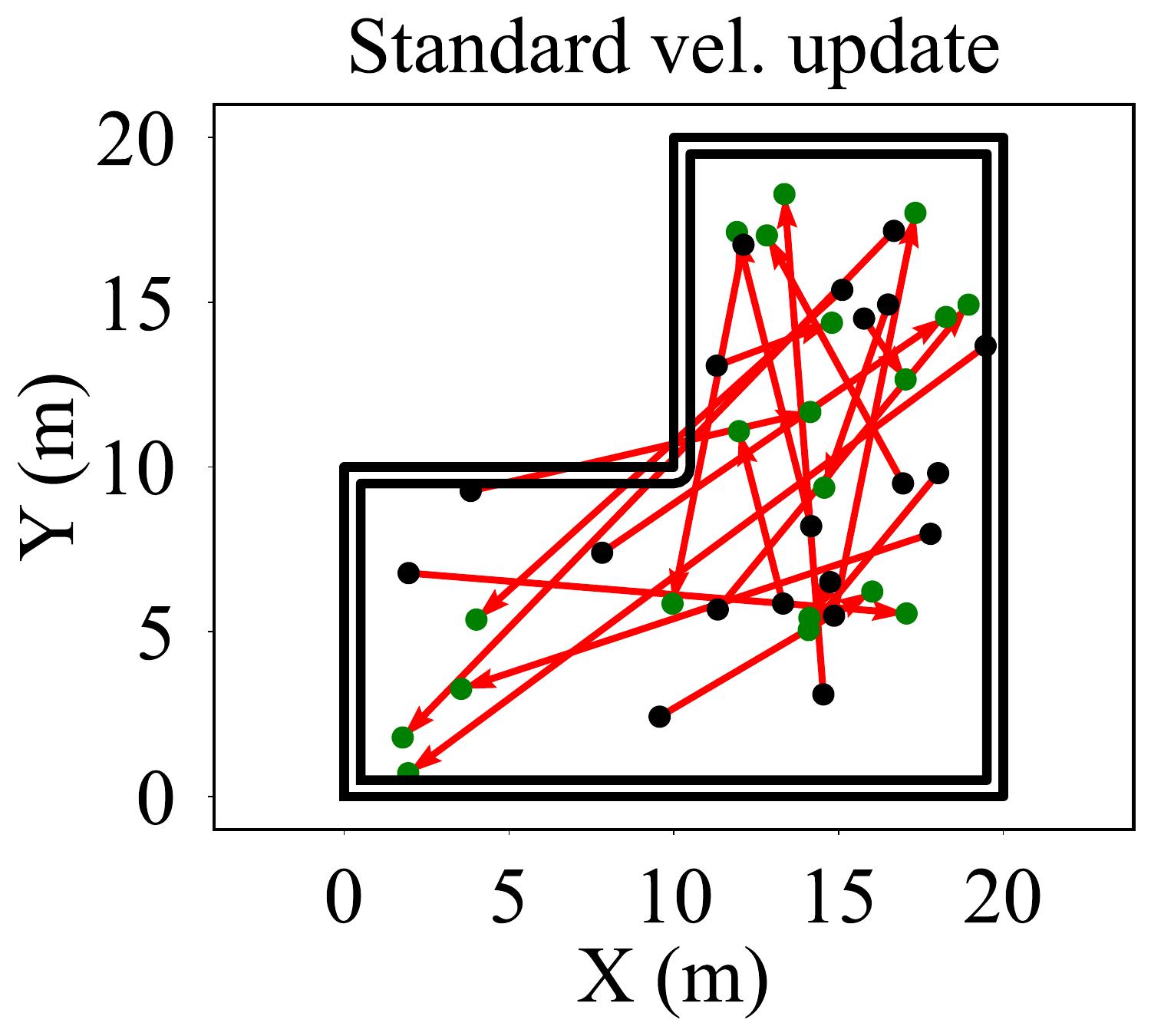}%
		\label{fig:vel_standard}
	}\hfill%
	\subfloat[Permutation-invariant PSO: Smooth particle LRP movements.]{%
		\includegraphics[width=0.23\textwidth]{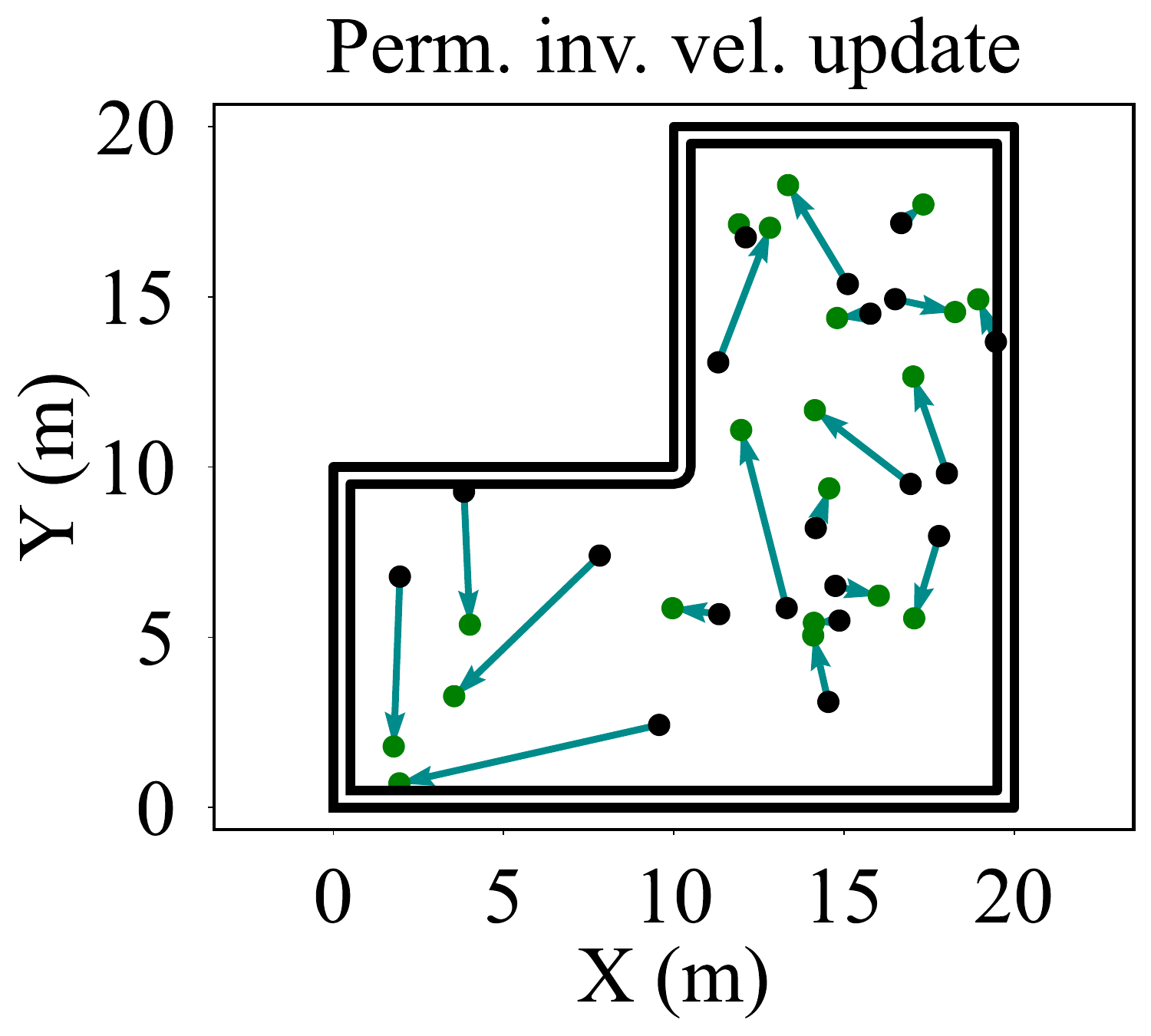}%
		\label{fig:vel_hungarian}
	}
	\caption{Depiction of the vectors on the right-hand side of \eqref{eq:velocity} that point from the LRPs of a particle (black dots) to the LRPs in its \emph{pbest} or \emph{gbest} leader (green dots). (a) In standard PSO updates, vectors that point between LRPs with the same index cause erratic updates and constraint violations. (b) The LRP assignment-based, permutation-invariant version gives more meaningful velocity updates.}
	\label{fig:vel_update}
\end{figure}

Besides the leader selection process, \eqref{eq:velocity} brings two other issues for LRP placement.
First, the particle may have a different number of LRPs than its \emph{pbest} leader, its \emph{gbest} leader, or both.
Second, the vector differences in \eqref{eq:velocity} point from the $j$-th LRP of the particle to the $j$-th LRP of the leader, i.e., they depend on the arbitrary order of the LRPs in $\underline{\theta}$.
As those LRPs can be anywhere in the room, this standard PSO velocity update causes erratic updates and many constraint violations, as shown in Fig.~\ref{fig:vel_standard}.

We assign references by proximity instead of by their order and solve an LRP assignment problem \cite{perm_ga}.
The LRPs in a \emph{pbest} or \emph{gbest} leader are permuted such that the summed Euclidean distance between assigned LRP pairs from the particle's LRP placement and its leader is minimized.

If the leader has the same or a larger number of LRPs than the particle, unassigned leader LRPs are ignored.
When a leader has fewer LRPs than the particle, the leader is equipped with the missing number of LRPs.
These additional leader LRPs are randomly placed inside $\Omega_{\mathrm{LRP}}$ and removed again from the leader after the particle's velocity vector computation.
The improved velocity vectors are shown in Fig.~\ref{fig:vel_hungarian}.

In \cite{perm_ga}, the assignment idea was proposed for a \gls{GA} to solve a maximum coverage problem.
It also discusses the cases where the references belong to different equivalence classes, in our case different LRP types as in \cite{ipin_sven}.
LRPs in our problem are either assumed unidentifiable (for $f_1$) or perfectly identifiable (for $f_2$).
In both cases, arbitrary re-ordering of LRPs gives equivalent LRP placements.
Hence, we compute the leader LRP permutation w.r.t. all LRPs.

With the assignment-based vectors pointing from the particle LRPs to the permuted leader LRPs, the particle's velocity vector \eqref{eq:velocity} and its position \eqref{eq:position} can be updated.
To avoid large jumps, we bound the velocity vector of each LRP by $\|[v_{x,j},v_{y,j}]^T\|\leq\SI{2}{m/step}$.
In contrast to bounding the individual vector components as usual in \gls{PSO}, this preserves the direction of each LRP's velocity vector.

\subsection{Boundary Condition Routine}
\label{sec:boundary_cond}
The boundary condition routine moves the LRPs of an infeasible LRP placement until the constraints \eqref{eq:coverage}--\eqref{eq:roomboundary} are satisfied.
A common method to enforce feasible solutions is adding penalty terms to objective functions in case of constraint violations.
After initial, unsatisfactory experiments using this method, we chose a different approach.
We enforce feasible LRP placements using two physics-inspired, force-based models that can project an infeasible LRP placement back to a feasible one.
The idea of using attractive and repulsive forces in placement optimization problems has a long history \cite{placement_forces_first} and has been used in various placement problems \cite{perm_ga, vforce, force_directed_popt,vlsi_cell_placement,alphachip}.
We also integrated our two models in the initialization of LRP placements, since the PSO default of random LRP placement is only practical for relatively small rooms with simple shapes.

The boundary condition routine runs for at most 30 iterations.
In each iteration, a gravitation velocity vector $\underline{v}_{g,j}$ and a magnet velocity vector $\underline{v}_{m,j}$ are computed for each individual LRP $j$, as described below.
They enforce the LRP coverage \eqref{eq:coverage} and the minimum distance between LRPs \eqref{eq:min_distance}, respectively.
The boundary condition velocity vector $\underline{v}_{b,j}$ applied to each LRP in every iteration is the sum of those two vectors
\begin{equation}
	\underline{v}_{b,j} = \underline{v}_{g,j} +\underline{v}_{m,j}.
\end{equation}
The position of each LRP $\underline{q}_j$ becomes
\begin{equation}
	\underline{q}_j \gets \underline{q}_j + \underline{v}_{b,j}.
\end{equation}
LRPs that are outside of $\Omega_{\mathrm{LRP}}$ are then projected to the nearest point on $\Omega_{\mathrm{LRP}}$ to satisfy \eqref{eq:roomboundary} and the next iteration starts.

The routine stops when a feasible LRP placement is found or when the limit of 30 iterations is reached.
If no feasible LRP placement was found, we check if the particle's number of LRPs is lower than the lowest number of LRPs in the \emph{gbest} set.
If so, we \emph{upmutate} with one or two LRPs to avoid searching for LRP placements with an infeasible number of LRPs.
For LRP placement initialization, we skip this step.

\subsubsection{Gravitation Model}
\begin{figure}[h]
	\centering
	\subfloat[Gravitation vectors of LRPs pointing towards their closest gravitation centers (red crosses).]{%
		\includegraphics[width=0.23\textwidth]{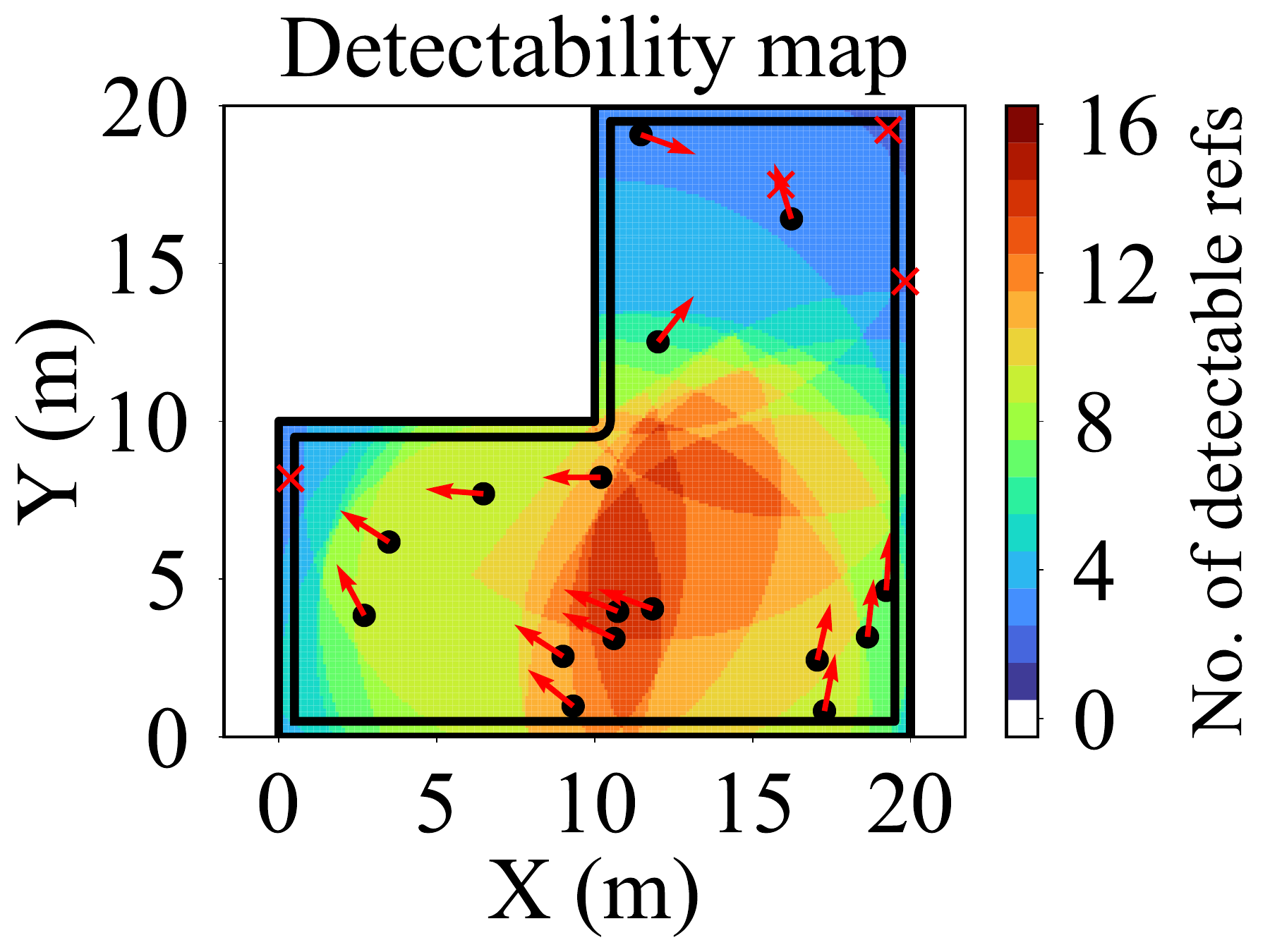}%
		\label{fig:grav_model}
	}\hfill%
	\subfloat[Magnet vectors of LRPs that repulse each other.]{%
		\includegraphics[width=0.23\textwidth]{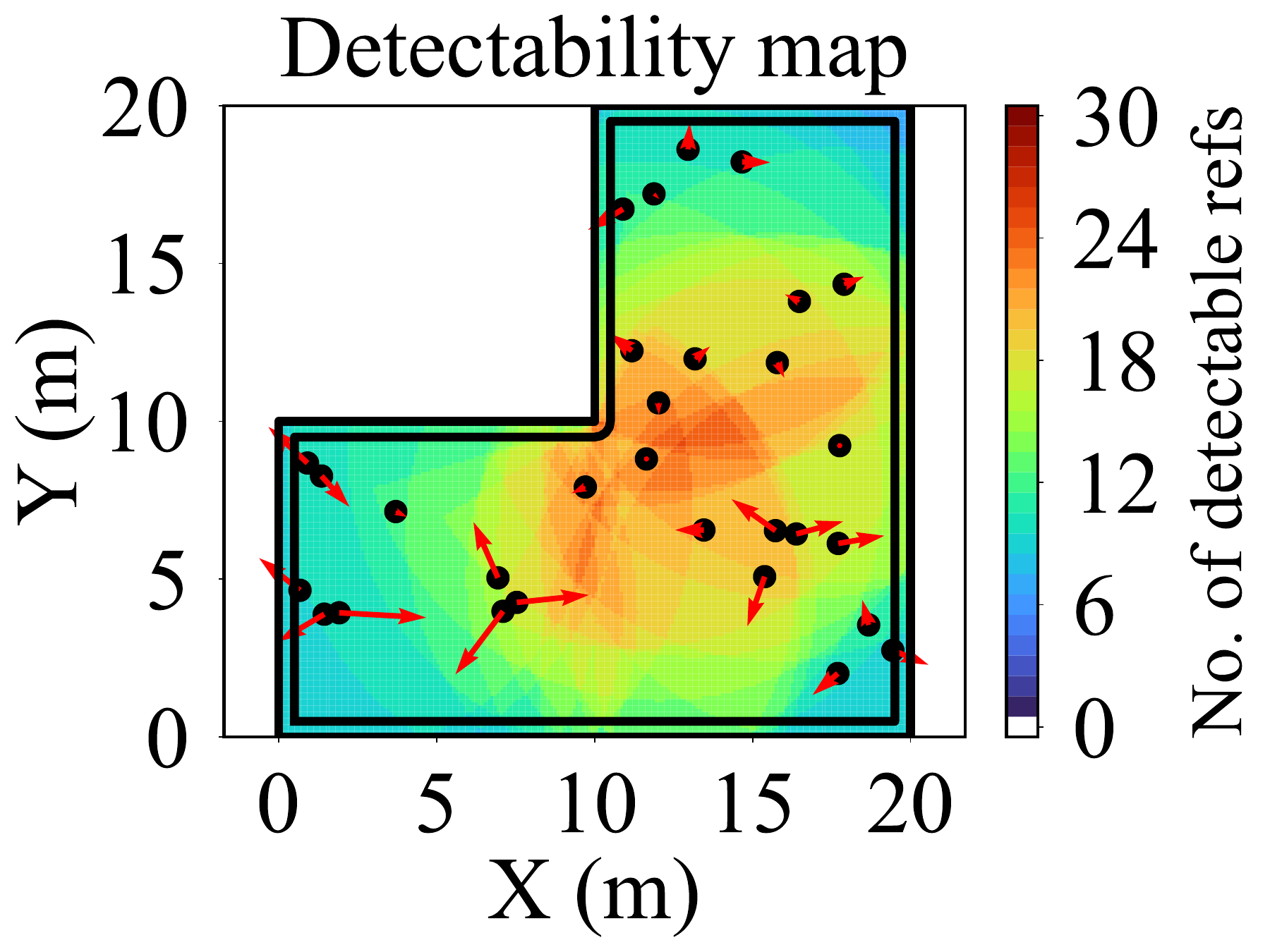}%
		\label{fig:mag_model}
	}
	\caption{Visualization of (a) the gravitation and (b) the magnet velocity vectors that we apply to enforce feasible LRP placements.}
	\label{fig:boundary_conditions}
\end{figure}

Coverage is enforced by a model inspired by gravitation to compute $\underline{v}_{g,j}$.
We cluster $\mathcal{I}_{\mathrm{grid}}$ into regions with identical numbers of visible LRPs $R_i$.
The centroids of clusters where the coverage is violated act as gravitation centers, and LRPs are drawn towards their closest gravitation center.
Our model draws each LRP only toward the nearest center, and the magnitude of the attraction is independent of mass and distance.
Given the gravitation scaling factor $\lambda_g$, the LRP position $\underline{q}_j$, and its corresponding closest gravitation center $\underline{g}_c$ at height $\zLRP$, the gravitation velocity vector $\underline{v}_{g,j}$ is computed as
\begin{equation}
	\underline{v}_{g,j} = \lambda_g \frac{\underline{g}_c-\underline{q}_j}{\|\underline{g}_c-\underline{q}_j\|}.
\end{equation}
The scaling factor $\lambda_g$ is randomly drawn each iteration from $\mathcal{U}(0.2, 0.5)$.
The gravitation vectors are depicted in Fig.~\ref{fig:grav_model}.
In case of no coverage violations, all gravitation vectors are $\underline{v}_{g,j}=[0,0,0]^T$.

\subsubsection{Magnet Model}
\begin{figure*}[h!]
	\centering
	\subfloat[LRP placement before routine.]{%
		\includegraphics[width=0.24\textwidth]{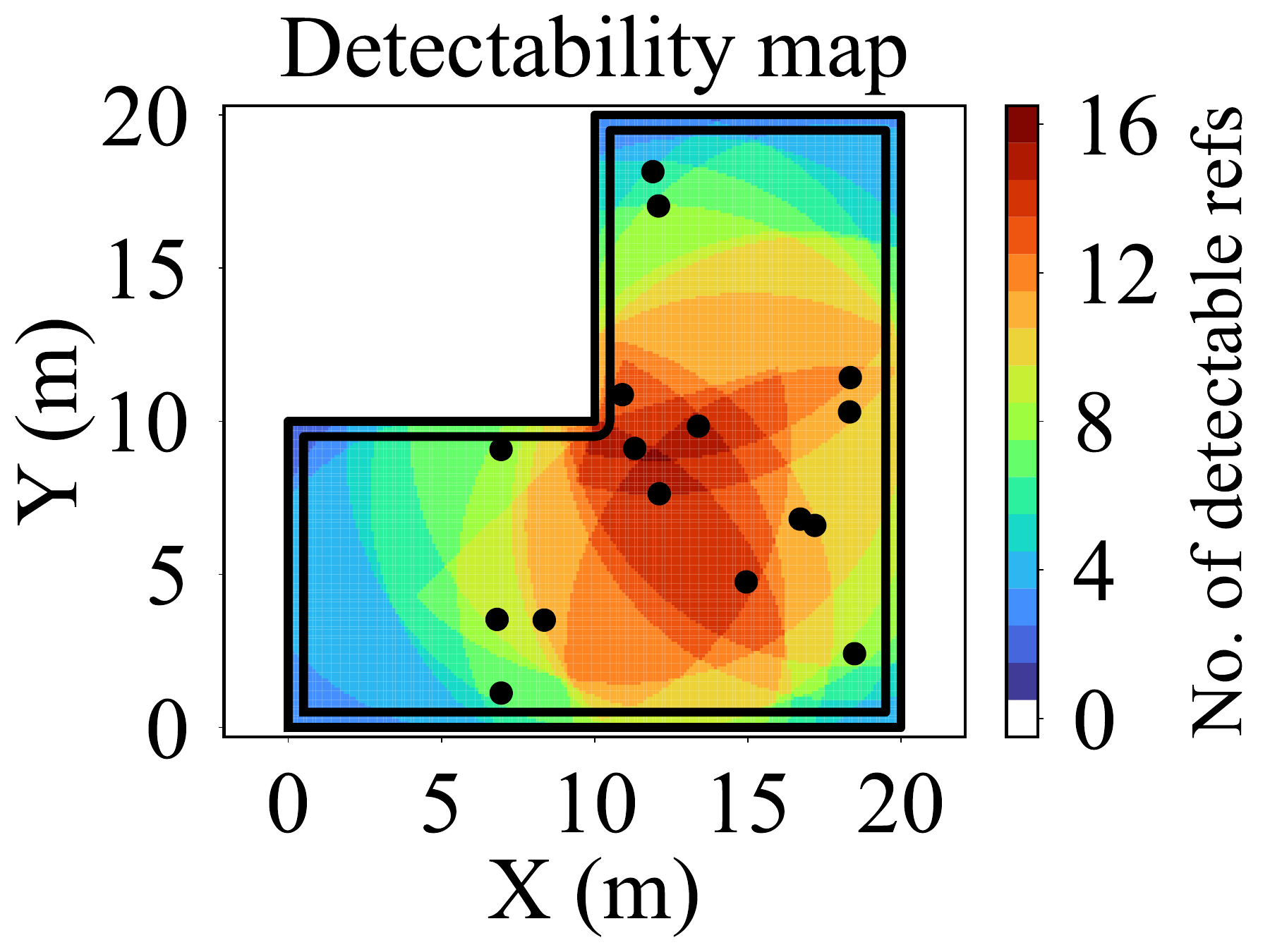}%
	}\hspace{0.07\textwidth}%
	\subfloat[After iteration 5.]{%
		\includegraphics[width=0.24\textwidth]{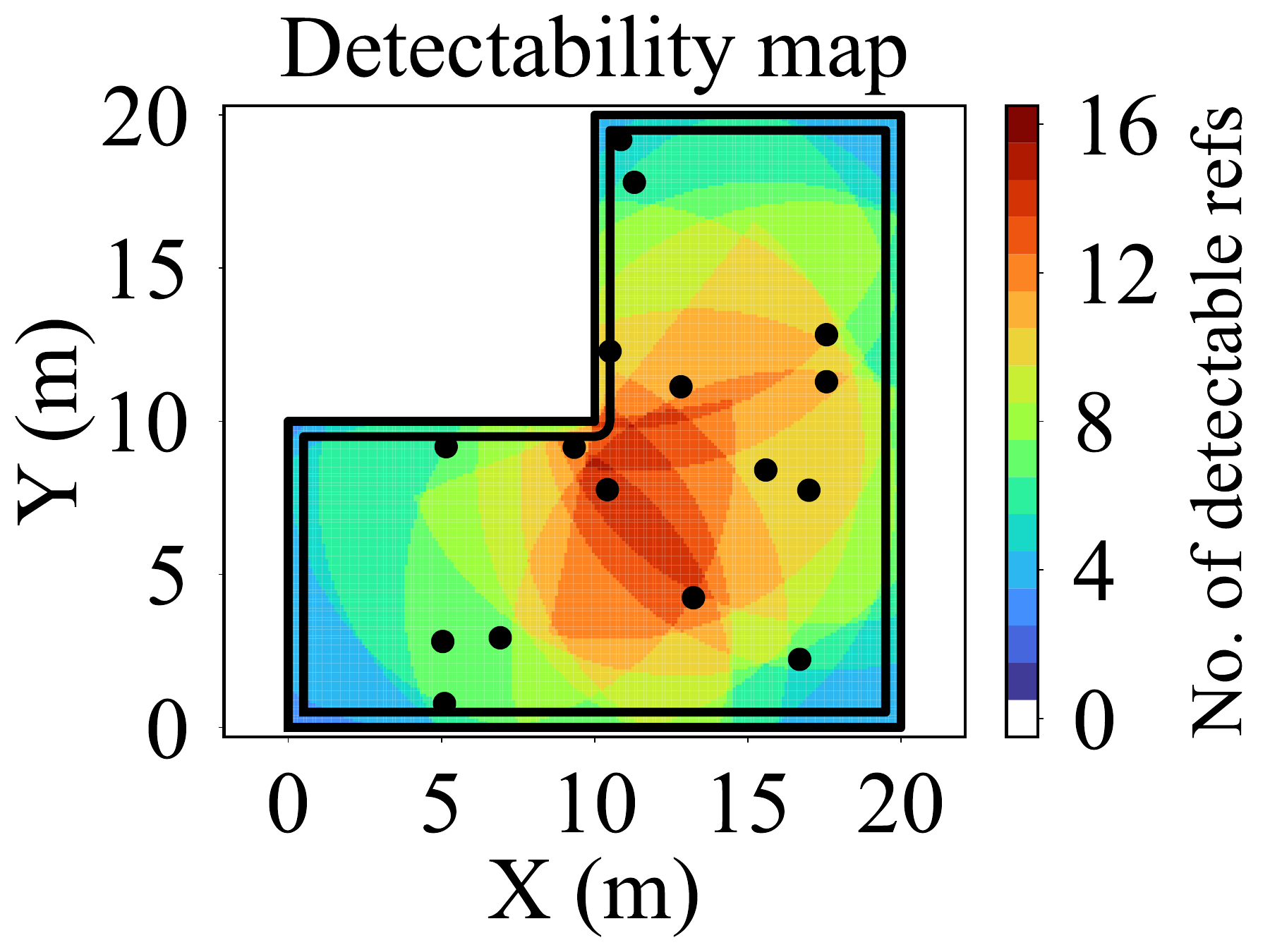}%
	}\hspace{0.07\textwidth}%
	\subfloat[After iteration 14 (feasible).]{%
		\includegraphics[width=0.243\textwidth]{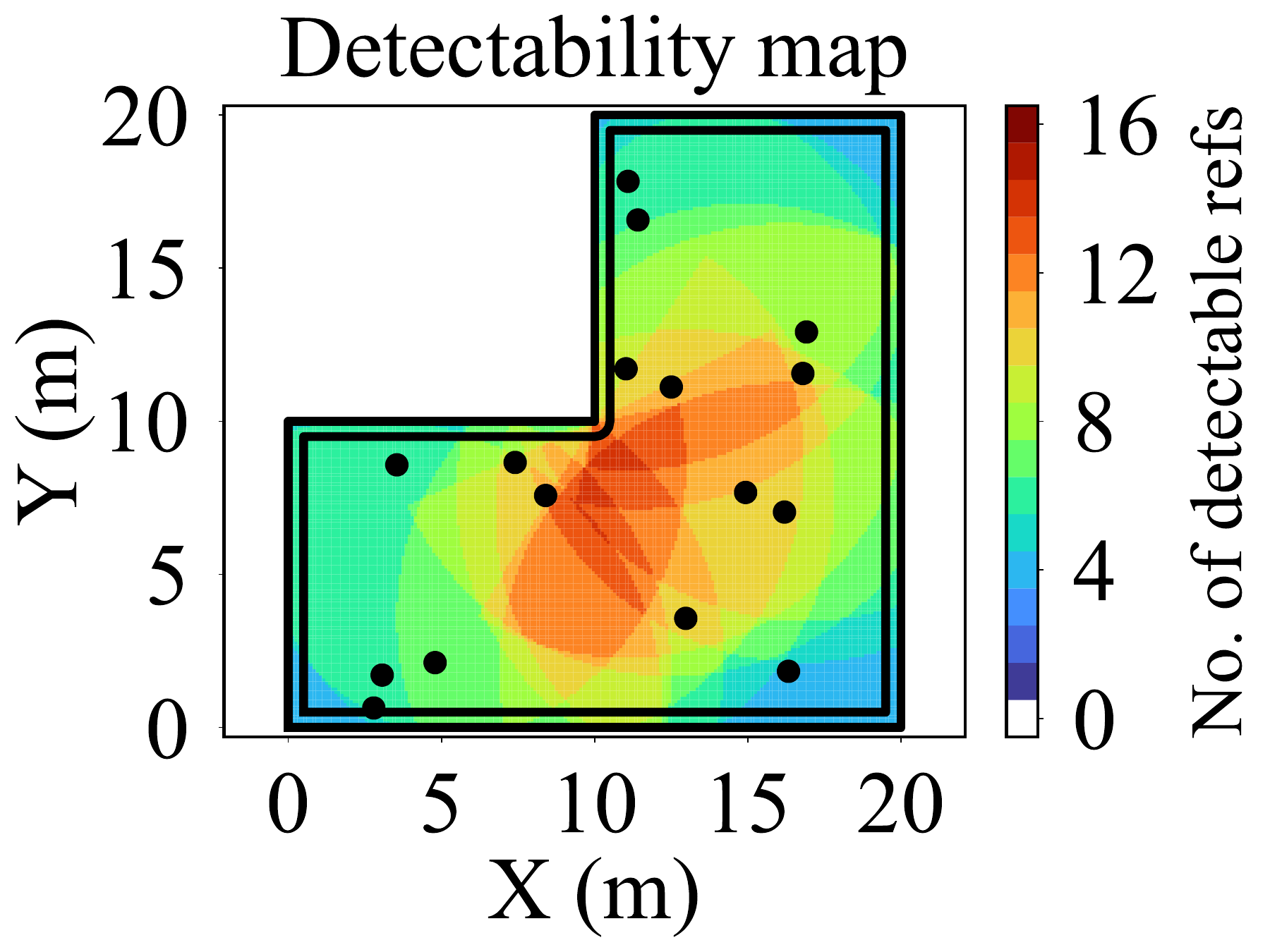}
	}
	\caption{Our boundary condition routine that projects an infeasible LRP placement to a feasible one using the gravitation model, the magnet model, and the projection of LRPs outside of $\Omega_{\mathrm{LRP}}$ onto $\Omega_{\mathrm{LRP}}$. The insufficient LRP coverage in room corners in (a) is resolved in (c).}
	\label{fig:boundary_conditions_routine}
\end{figure*}

The magnet model makes LRPs repel each other, like magnets of the same polarity.
If two LRPs are too close to each other, violating \eqref{eq:min_distance}, we compute a magnet vector $\underline{v}_{m,j}$ for each LRP.
LRP $j$ experiences a repulsive force from all other LRPs that lie inside a radius $r_m$ around itself, where $r_m$ is a hyperparameter and $r_m=\SI{3}{m}$ in this work.
Denoting the set of LRPs in this circle as $\mathcal{M}_j$, the magnet vector for LRP $j$ becomes
\begin{equation}
	\underline{v}_{m,j} = \lambda_m \frac{1}{R}\sum_{j'\in\mathcal{M}_j} \frac{\underline{q}_{j}-\underline{q}_{j'}}{\|\underline{q}_{j}-\underline{q}_{j'}\|^2}.
\end{equation}
We draw $\lambda_m\sim\mathcal{U}(0.5, 5.0)$ and bound the magnitude of the velocity with $\|\underline{v}_{m,j}\|\leq \SI{2}{m/step}$.
In case of no distance violations between LRPs, all magnet vectors are $\underline{v}_{m,j}=[0,0,0]^T$.
The magnet velocity vectors are shown in Fig.~\ref{fig:mag_model}.
The LRP placement before, during, and after an iterative boundary condition routine is depicted in Fig.~\ref{fig:boundary_conditions_routine}.
In case of very complex room geometries, LRPs might still get stuck.
Usually, the magnet model can fix this.

\subsection{Particle Evaluation and Leader Set Updates}
\label{sec:eval_updates}
The particle's LRP placement after the boundary condition routine is evaluated for $f_1$ and $f_2$.
If the LRP placement is still infeasible, both objectives become $\infty$ and no leader sets are updated.
Otherwise, we try to insert the solution into the particle's \emph{pbest} set.
If it is inserted, we also try to insert it into the \emph{gbest} set and the $\epsilon$-archive.

\subsection{LRP-Count Mutation}
\label{sec:dim_mutation}
The LRP-count mutations change the number of LRPs in a particle.
Because these mutations can make an LRP placement infeasible, we apply them after evaluation.
We define six events with the following probabilities:
\begin{itemize}
	\item \emph{no} (0.95): the number of LRPs remains unchanged.
	\item \emph{pb} and \emph{gb} (0.01 each): the particle is mutated to the lowest number of LRPs in its \emph{pbest} set or in the \emph{gbest} set, respectively. While we explore LRP placements with different numbers of LRPs, this shifts the focus to lower-cost placements.
	\item \emph{do} and \emph{up} (0.01 each): we \emph{downmutate} or \emph{upmutate} one or two LRPs, chosen randomly. A \emph{downmutation} does not go below one LRP fewer than the lowest number of LRPs in the \emph{gbest} set, and an \emph{upmutation} not above $R_{\mathrm{max}}$.
	\item \emph{rand} (0.01): we mutate to a randomly chosen number of LRPs in the \emph{gbest} set.
\end{itemize}
In each LRP-count mutation, one event is drawn following these probabilities.
The change in the number of LRPs is carried out with \emph{upmutation} and \emph{downmutation}.

\subsection{Mutation}
\label{sec:mutation}
We adopt the uniform mutation of evolutionary algorithms, which replaces a variable by a value drawn uniformly from its domain \cite{clever_algorithms}.
In our case, a mutation re-initializes one LRP of a particle, i.e., it draws a new position uniformly within $\Omega_{\mathrm{LRP}}$ and a new random velocity, while the number of LRPs remains unchanged.
The mutation probability is the probability that an LRP of a particle is re-initialized in a PSO iteration.
As in \gls{OMOPSO}, we split the swarm into three approximately equally sized sub-swarms with the following mutation probabilities:
\begin{itemize}
	\item \emph{constant} ($p_{\mathrm{c}}=0.02$): the mutation probability is fixed. This is the maximum exploration case.
	\item \emph{decaying} ($p_{\mathrm{d}} = p_{\mathrm{c}}\cdot0.99^{o-1}$): the mutation probability decreases exponentially with the PSO iteration $o$.
	\item \emph{none} (probability 0): the LRPs are never re-initialized. This is the maximum exploitation case.
\end{itemize}
\gls{OMOPSO} uses the same three sub-swarms, but its mutations perturb a variable around its current value with a constant probability, either by a uniformly distributed step of fixed size or by a step that shrinks over the iterations (non-uniform mutation) \cite{omopso}.
In contrast, our mutations relocate an LRP anywhere within $\Omega_{\mathrm{LRP}}$, and we reduce the exploration over time by decreasing the mutation probability instead of the step size.
We additionally equipped our particles with a mutation counter.
If a particle has not found a new \emph{pbest} solution in 100 consecutive PSO iterations, all of its LRPs are mutated to improve exploration.

\section{Experiments}
\label{sec:exp}
We evaluate our PSO in two experiments.
In Experiment~1 (Sec.~\ref{sec:exp_pso}), we optimize LRP placements for three rooms and compare them with the best of 500 random LRP placements in terms of the objectives $f_1$ and $f_2$.
In Experiment~2 (Sec.~\ref{sec:exp_loc}), we evaluate whether better objective values translate into better localization, using realistic, raytracing-simulated radar signals and the localization algorithm of Part~I \cite{radarlrp_part1}.

\subsection{Experiment 1: LRP Placement Optimization}
\label{sec:exp_pso}
\subsubsection{Setup}
We optimize LRP placements for three rooms.
The half-opening angle of the cone is set to $\alpha=65^{\circ}$ in all rooms.
The small room is rectangular, has a size of $3\times4\times2.5$ m and resembles our laboratory.
In the rectangular small room, all LRPs are in LOS from anywhere in the room.
The medium and large rooms are L-shaped as in Fig.~\ref{fig:boundary_conditions_routine} and of size $10\times10\times4$ m and $20\times20\times5$ m, respectively, where LRP visibility is restricted by both the cone and LOS.
For the bounds $R_{\mathrm{max}}$ and $R_{\mathrm{max}}-V$ on the number of LRPs during LRP placement initialization, we set $R_{\mathrm{max}}$ to 9, 18, and 31, and $V$ to 5, 10, and 15 for the small, medium, and large rooms, respectively.
The LRPs are installed \SI{0.5}{m} below the ceiling.
The LRP height $\zLRP$ hence also increases with the room size and is \SI{2.0}{m}, \SI{3.5}{m}, and \SI{4.5}{m}, respectively.
The radar height on the AMR is $\zAMR=\SI{33.6}{cm}$ in all rooms.

For each room, we run the PSO ten times with different random seeds.
The localization experiments in Sec.~\ref{sec:exp_loc} use 4, 8, and 18 LRPs in the small, medium, and large rooms, respectively.
Of the ten runs of a room, we select the one whose $\epsilon$-archive contains the solution with the lowest $f_2$ for this number of LRPs.
All following results stem from this run, unless stated otherwise.
We evaluate the reported $\epsilon$-archives and the $f_1$ and $f_2$ maps of the PSO-optimized LRP placements.
As a baseline, we draw 500 feasible, random LRP placements for each evaluated number of LRPs, where infeasible draws are discarded.
We select the best of them w.r.t. $f_1$ and w.r.t. $f_2$.
As finding feasible LRP placements through random placement is only practical in rooms with simple geometries, we use L-shaped medium and large rooms.
Our PSO algorithm with the force-based models and \emph{downmutation} can find well-optimized LRP placements with few LRPs in much more challenging rooms \cite{ipin_sven}.
In a large room with a complex polygonal shape, random placement required several hundred thousand tries on average to find a single feasible placement with 32 LRPs, whereas our PSO found feasible placements with only 24 LRPs \cite{ipin_sven}.

\subsubsection{Results}
\begin{figure}[h!]
	\centering
	\subfloat[Small room.]{%
		\includegraphics[scale=0.4]{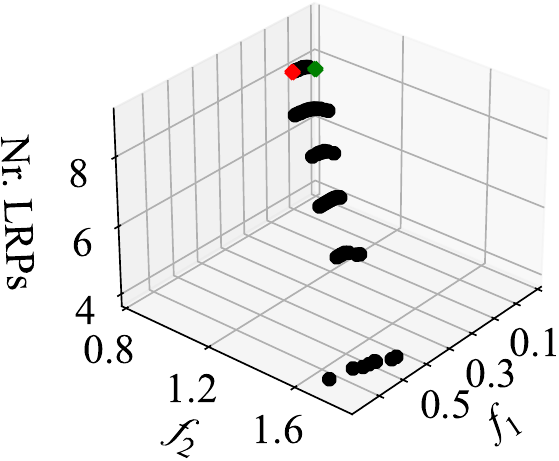}%
		\label{fig:pso_fronts_small}
	}
		\subfloat[Medium room.]{%
		\includegraphics[scale=0.4]{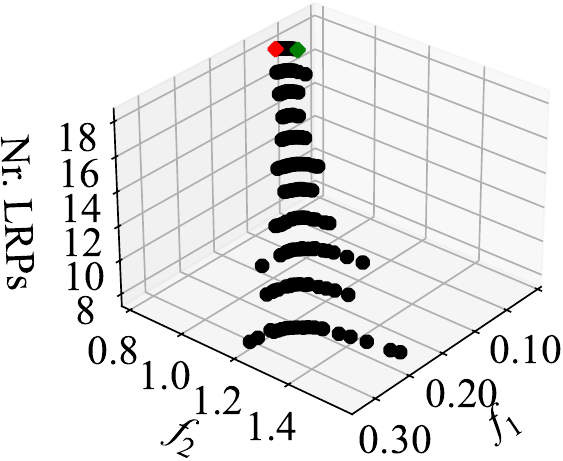}%
		\label{fig:pso_fronts_medium}
	}
	\\
	\subfloat[Large room.]{%
		\includegraphics[scale=0.4]{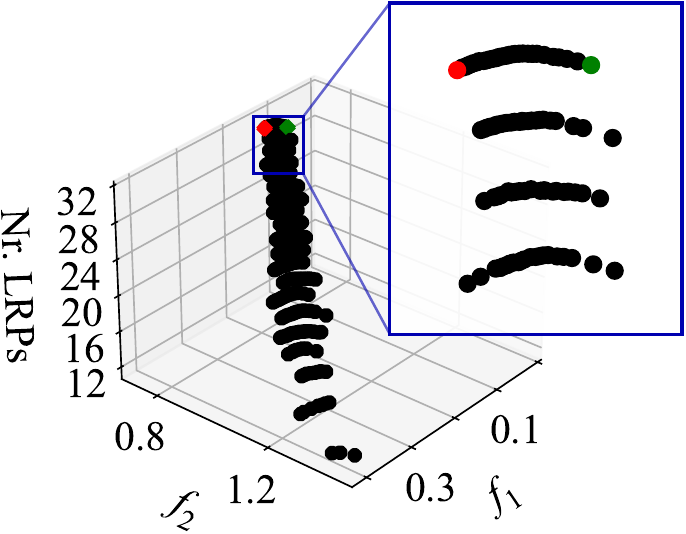}%
		\label{fig:pso_fronts_large}
	}
	\subfloat[Large room, different view.]{%
	\includegraphics[scale=0.4]{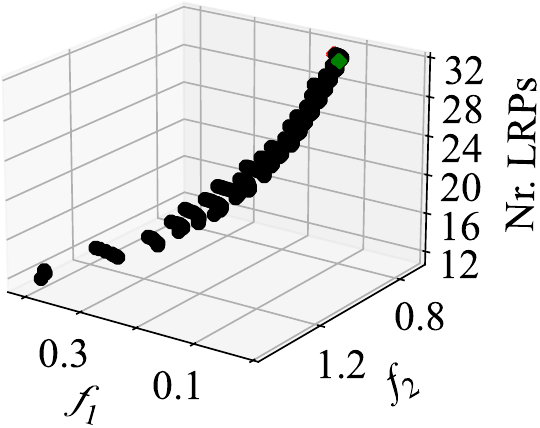}%
	\label{fig:pso_fronts_large2}
	}

	\caption{$\epsilon$-archives for (a) the small, (b) the medium, and (c)/(d) the large room. Black dots are the non-dominated solutions. The green and the red dot are the solutions with the best $f_1$ and the best $f_2$, respectively, over all numbers of LRPs. The inset in (c) magnifies the solutions with the four highest numbers of LRPs.}
	\label{fig:pso_fronts}
\end{figure}

The $\epsilon$-archives are depicted in Fig.~\ref{fig:pso_fronts}.
Each $\epsilon$-archive contains one non-dominated front per number of LRPs plotted over $f_1$ and $f_2$.
Both objectives improve with more LRPs, as expected in localization, which is best visible in Fig.~\ref{fig:pso_fronts_large2}.
For the large room in Fig.~\ref{fig:pso_fronts_large}, the PSO found fewer solutions with small numbers of LRPs.
Feasible LRP placements with few LRPs are harder to find, because the coverage constraint restricts them heavily.
Moreover, the PSO only explores LRP placements with $R<R_{\mathrm{max}}-V=16$ LRPs after it has found a first feasible placement with $R+1$ LRPs (Sec.~\ref{sec:boundary_cond} and Sec.~\ref{sec:dim_mutation}).

\begin{figure*}[h!]
	\centering
	\footnotesize\textbf{Small room}\\
	\subfloat[Best $f_1$, \% above the best run]{%
		\includegraphics[width=0.3\textwidth,trim=0 0 0 28,clip]{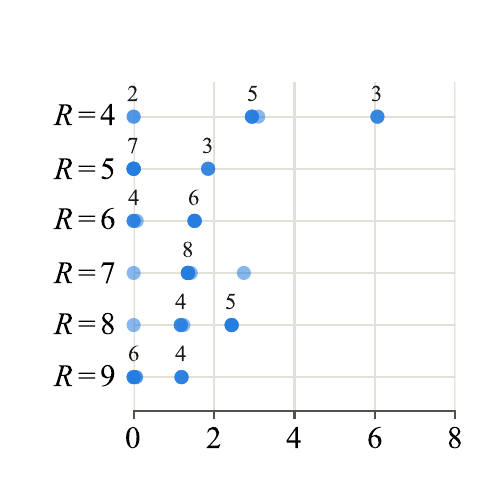}%
		\label{fig:pso_seeds_small_f1}
	}
	\subfloat[Best $f_2$, \% above the best run]{%
		\includegraphics[width=0.3\textwidth,trim=0 0 0 28,clip]{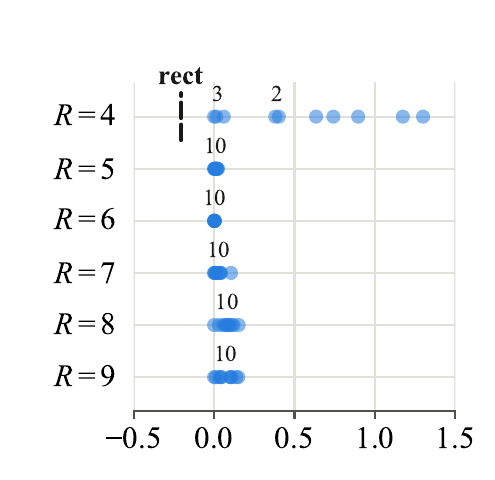}%
		\label{fig:pso_seeds_small_f2}
	}
	\subfloat[Number of non-dominated solutions]{%
		\includegraphics[width=0.3\textwidth,trim=0 0 0 28,clip]{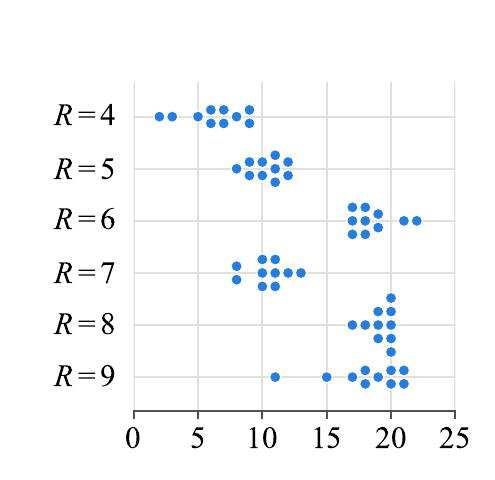}%
		\label{fig:pso_seeds_small_size}
	}\\[5mm]
	\footnotesize\textbf{Medium room}\\
	\subfloat[Best $f_1$, \% above the best run]{%
		\includegraphics[width=0.3\textwidth,trim=0 0 0 28,clip]{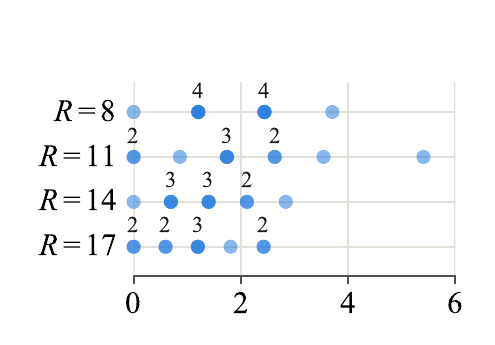}%
		\label{fig:pso_seeds_medium_f1}
	}
	\subfloat[Best $f_2$, \% above the best run]{%
		\includegraphics[width=0.3\textwidth,trim=0 0 0 28,clip]{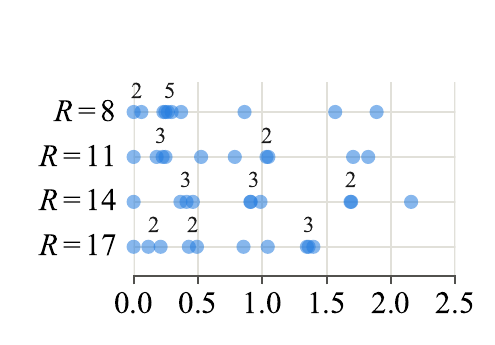}%
		\label{fig:pso_seeds_medium_f2}
	}
	\subfloat[Number of non-dominated solutions]{%
		\includegraphics[width=0.3\textwidth,trim=0 0 0 28,clip]{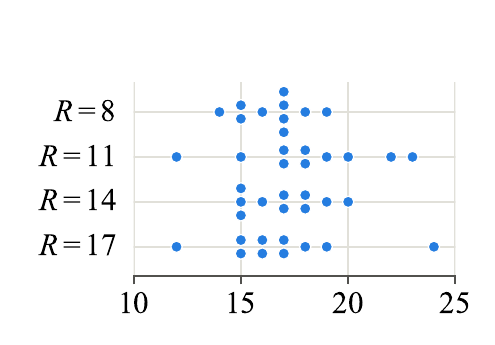}%
		\label{fig:pso_seeds_medium_size}
	}\\[5mm]
	\footnotesize\textbf{Large room}\\
	\subfloat[Best $f_1$, \% above the best run]{%
		\includegraphics[width=0.3\textwidth,trim=0 0 0 28,clip]{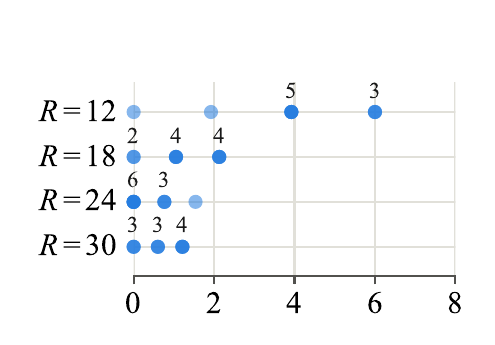}%
		\label{fig:pso_seeds_large_f1}
	}
	\subfloat[Best $f_2$, \% above the best run]{%
		\includegraphics[width=0.3\textwidth,trim=0 0 0 28,clip]{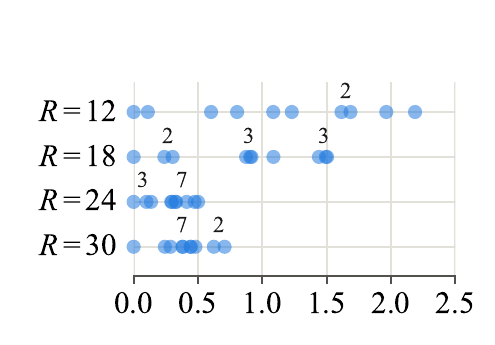}%
		\label{fig:pso_seeds_large_f2}
	}
	\subfloat[Number of non-dominated solutions]{%
		\includegraphics[width=0.3\textwidth,trim=0 0 0 28,clip]{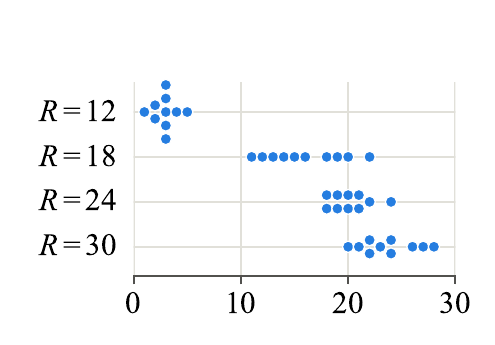}%
		\label{fig:pso_seeds_large_size}
	}
	\caption{Results of the ten PSO runs with different seeds. Each panel has one row per number of LRPs $R$ and one dot per run. The left and the middle column show the best $f_1$ and the best $f_2$ solutions with $R$ LRPs of a run, in percent above the best of all ten runs. A number above overlapping dots gives the number of runs. The right column shows the number of solutions with $R$ LRPs in the $\epsilon$-archive of a run, where runs with equal numbers are stacked. The medium and the large room show every third and every sixth $R$, respectively. The dashed line in (b) marks the $f_2$ of rect, the LRP rectangle of Fig.~\ref{fig:pso_small_rect_f1}.}
	\label{fig:pso_seeds}
\end{figure*}

Fig.~\ref{fig:pso_seeds} shows how the results of the ten PSO runs differ in each room.
In all three rooms, the best $f_1$ of a run is at most $\sim$6\% and the best $f_2$ at most $\sim$2\% above the best of the ten runs, except for 13 and 15 LRPs in the large room (not shown), where the best $f_2$ values are up to around 6\% and 3\% higher, respectively.
The best $f_1$ clusters around a few discrete values, because \eqref{eq:f1map} averages $T=20$ integer Hamming distances.
With 4 LRPs in the small room and with 12 to 15 LRPs in the large room, a run has fewer than 10 non-dominated solutions.
In all other cases, a run has roughly 10 to 30 non-dominated solutions per number of LRPs.
We conclude that independent PSO runs find $\epsilon$-archives with similar best $f_1$ and $f_2$ and, except for 4 LRPs in the small room and 12 to 15 LRPs in the large room, with diverse trade-offs between them.

\begin{figure*}[h!]
	\centering
	\subfloat[$R=4$, best $f_1$]{%
		\includegraphics[width=0.16\textwidth]{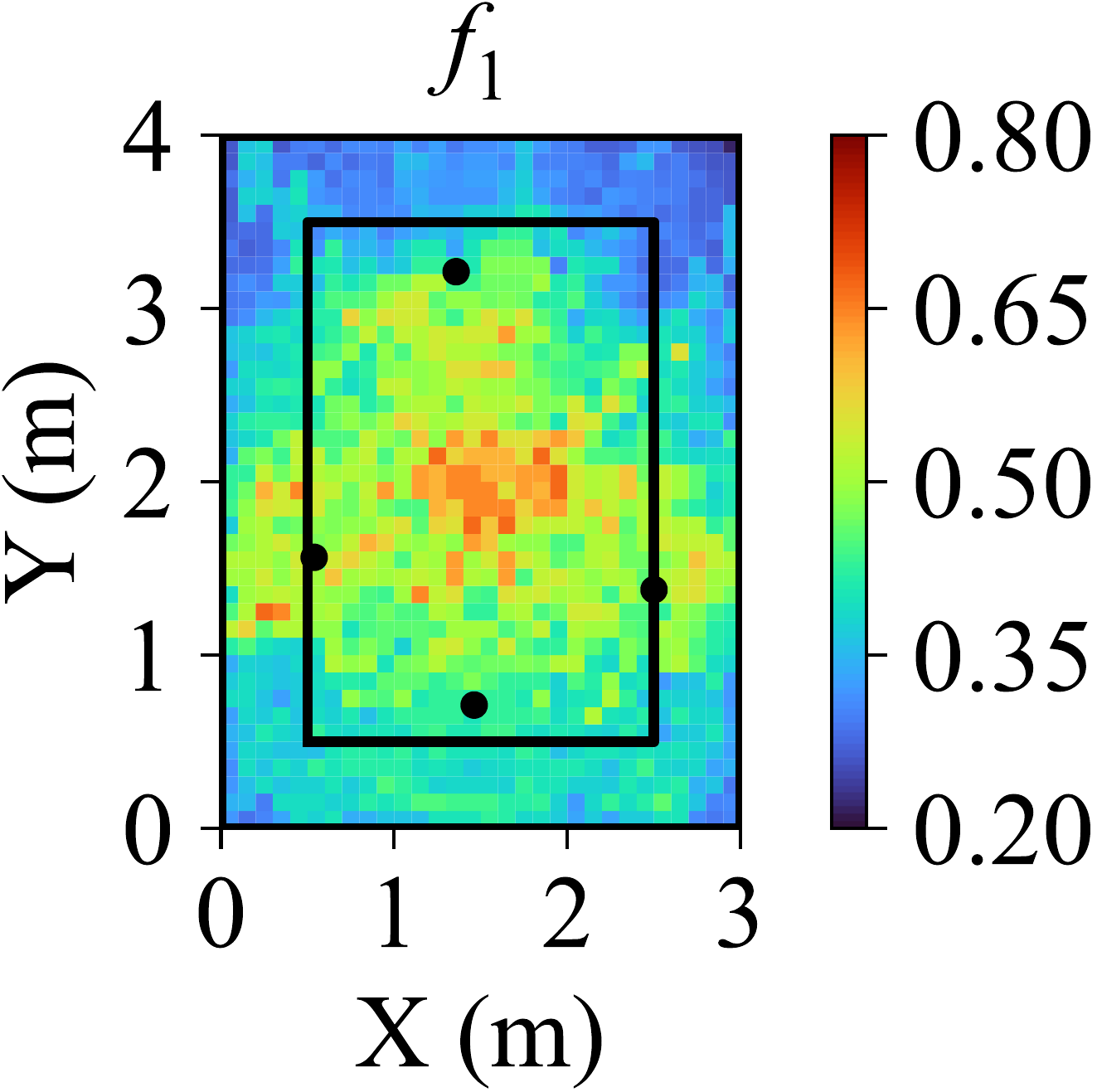}%
		\label{fig:pso_small_min_f1_f1}
	}
	\subfloat[$R=4$, best $f_2$]{%
		\includegraphics[width=0.16\textwidth]{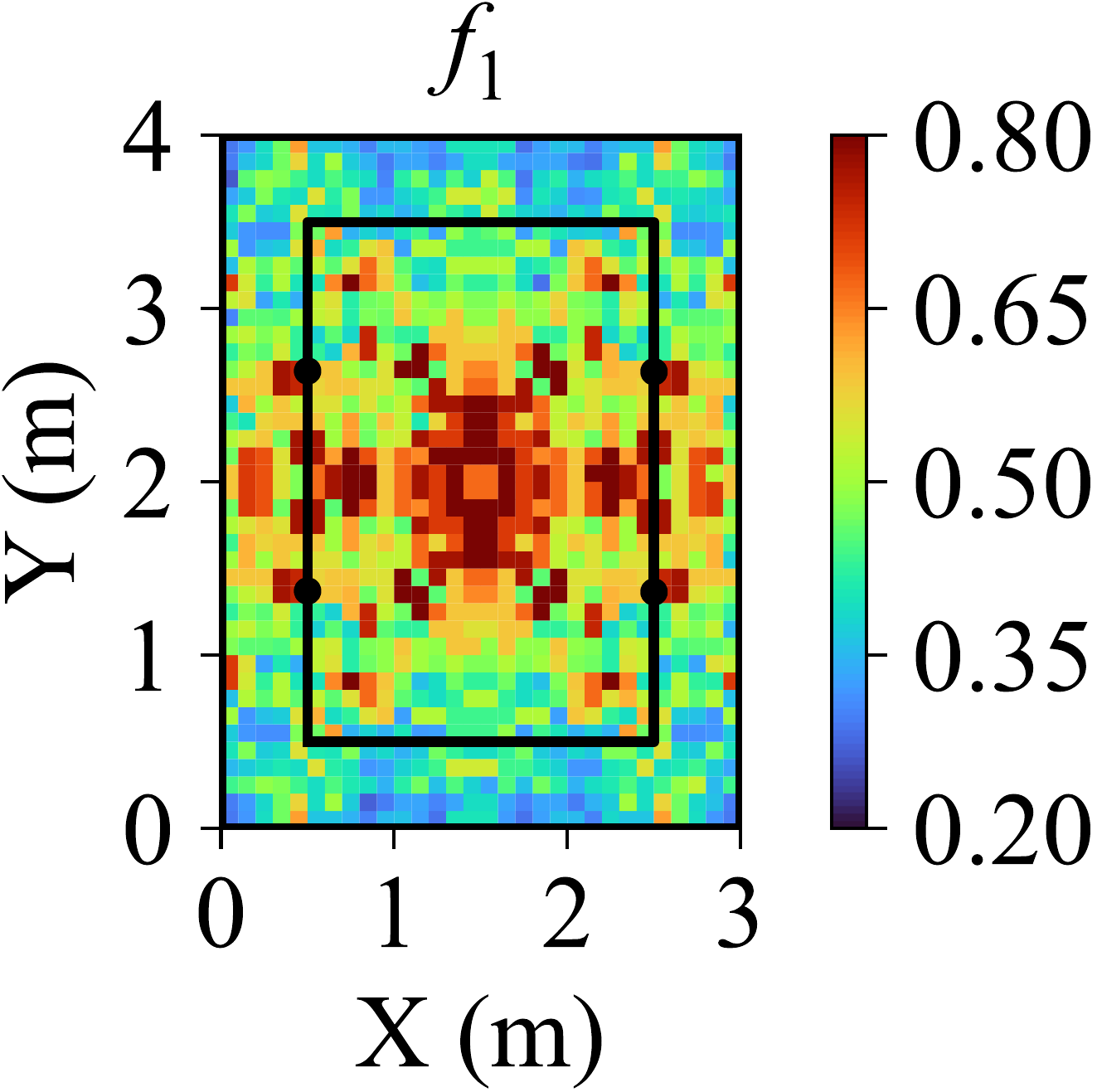}%
		\label{fig:pso_small_min_f2_f1}
	}
	\subfloat[$R=4$ rect]{%
		\includegraphics[width=0.16\textwidth]{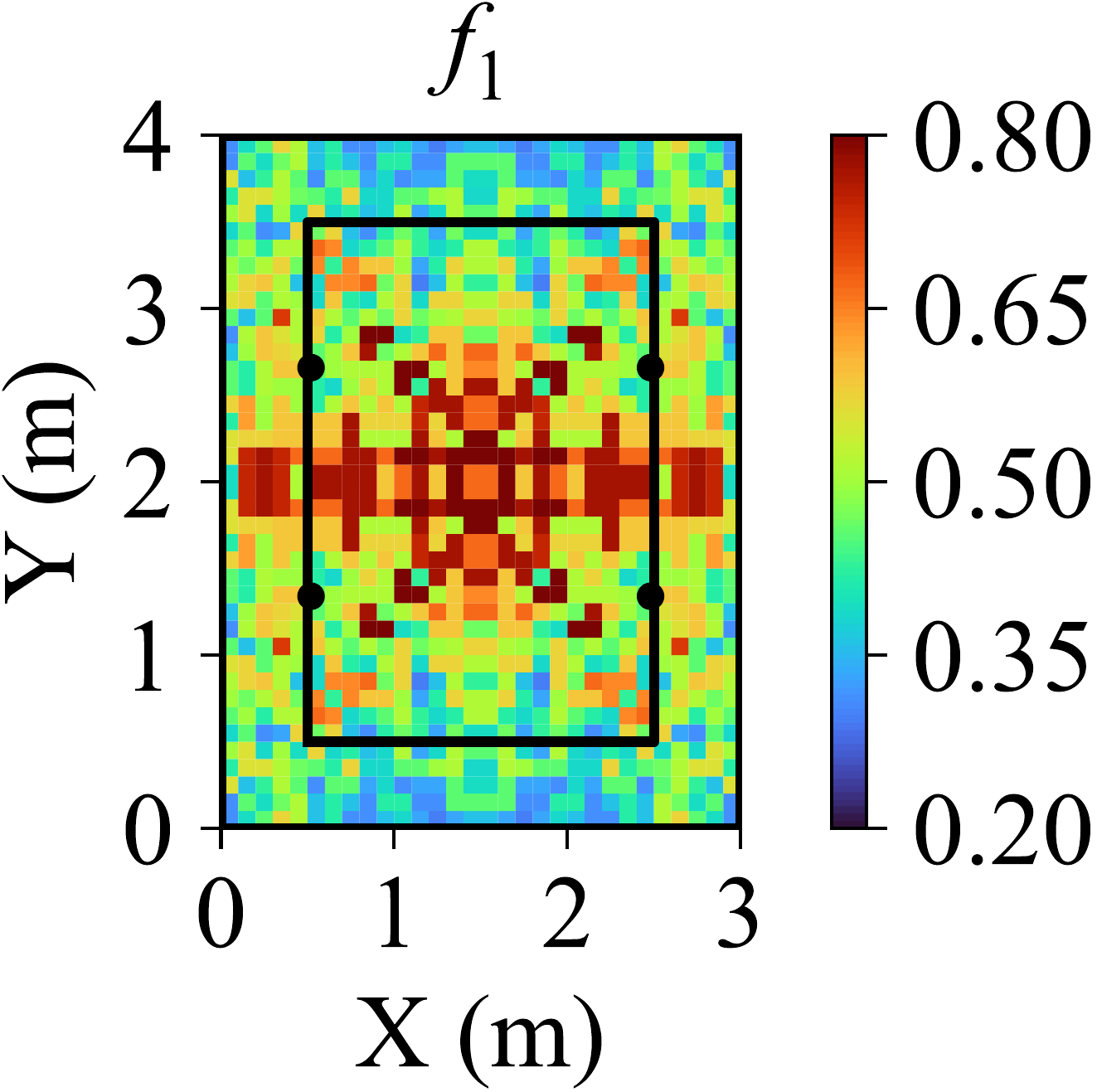}%
		\label{fig:pso_small_rect_f1}
	}
	\subfloat[$R=4$ rand, best $f_1$]{%
		\includegraphics[width=0.16\textwidth]{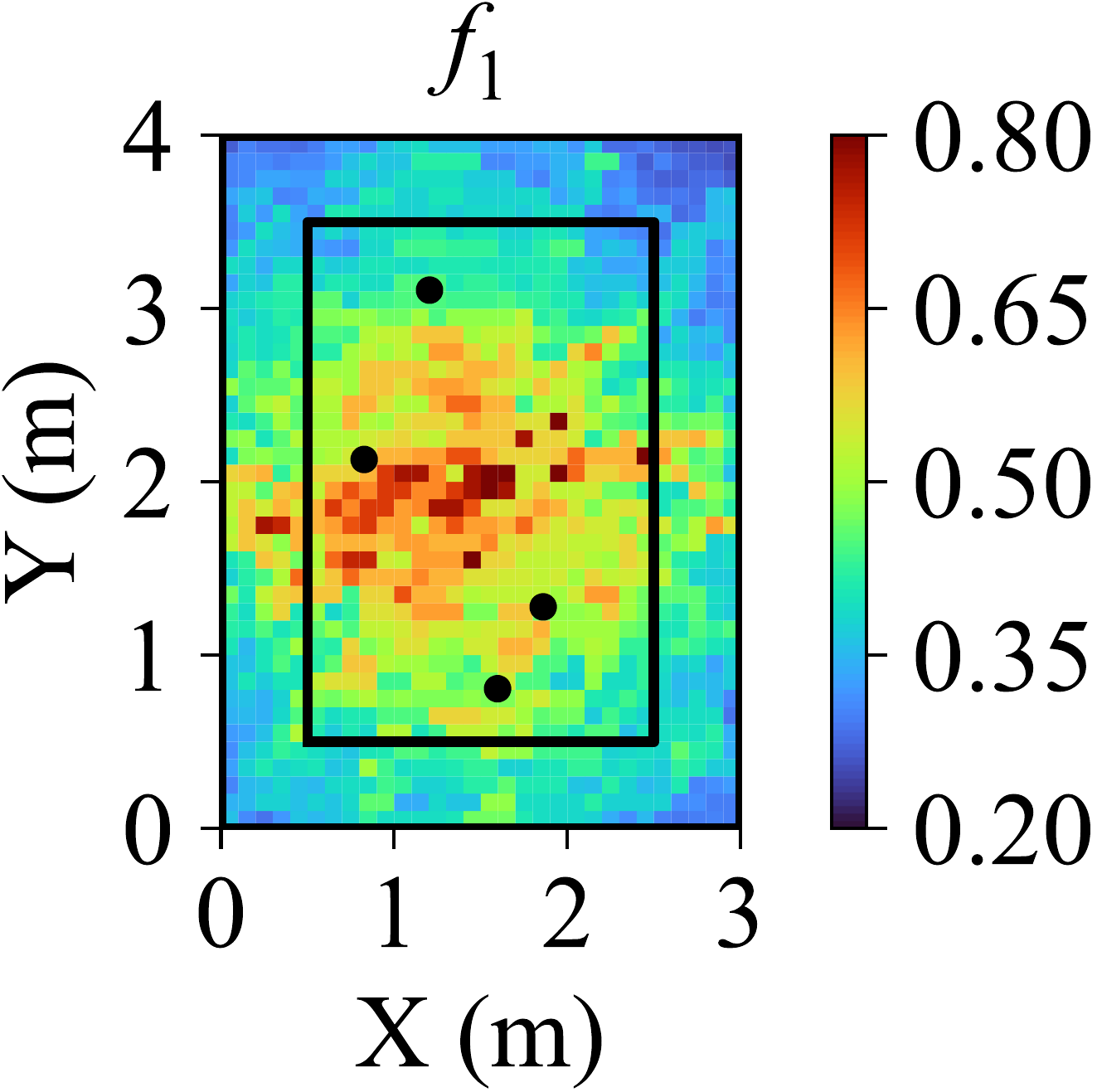}%
		\label{fig:pso_small_f1_rand}
	}
	\subfloat[$R=9$, best $f_1$]{%
		\includegraphics[width=0.16\textwidth]{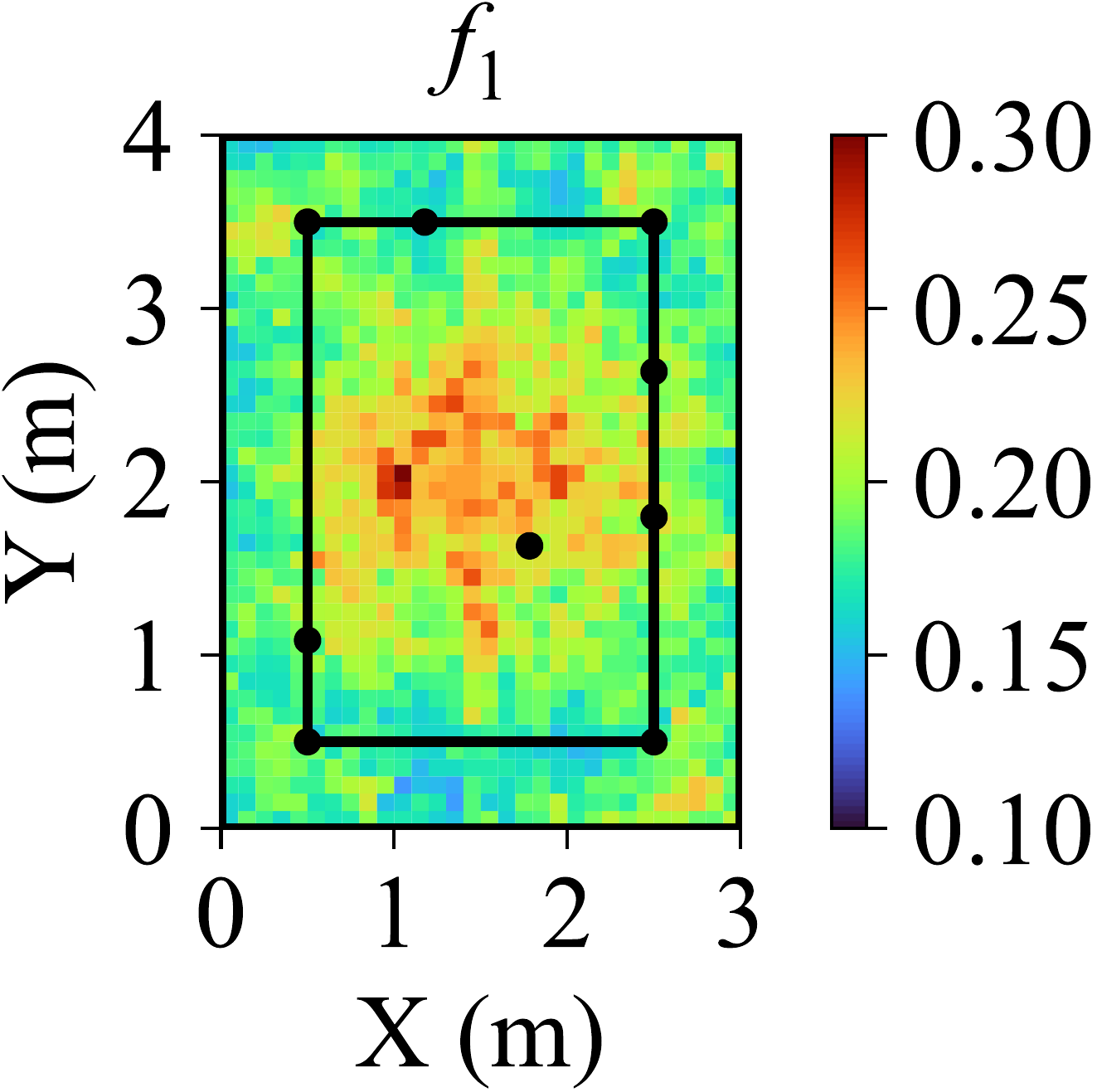}%
		\label{fig:pso_small_max_f1_f1}
	}
	\subfloat[$R=9$, best $f_2$]{%
		\includegraphics[width=0.16\textwidth]{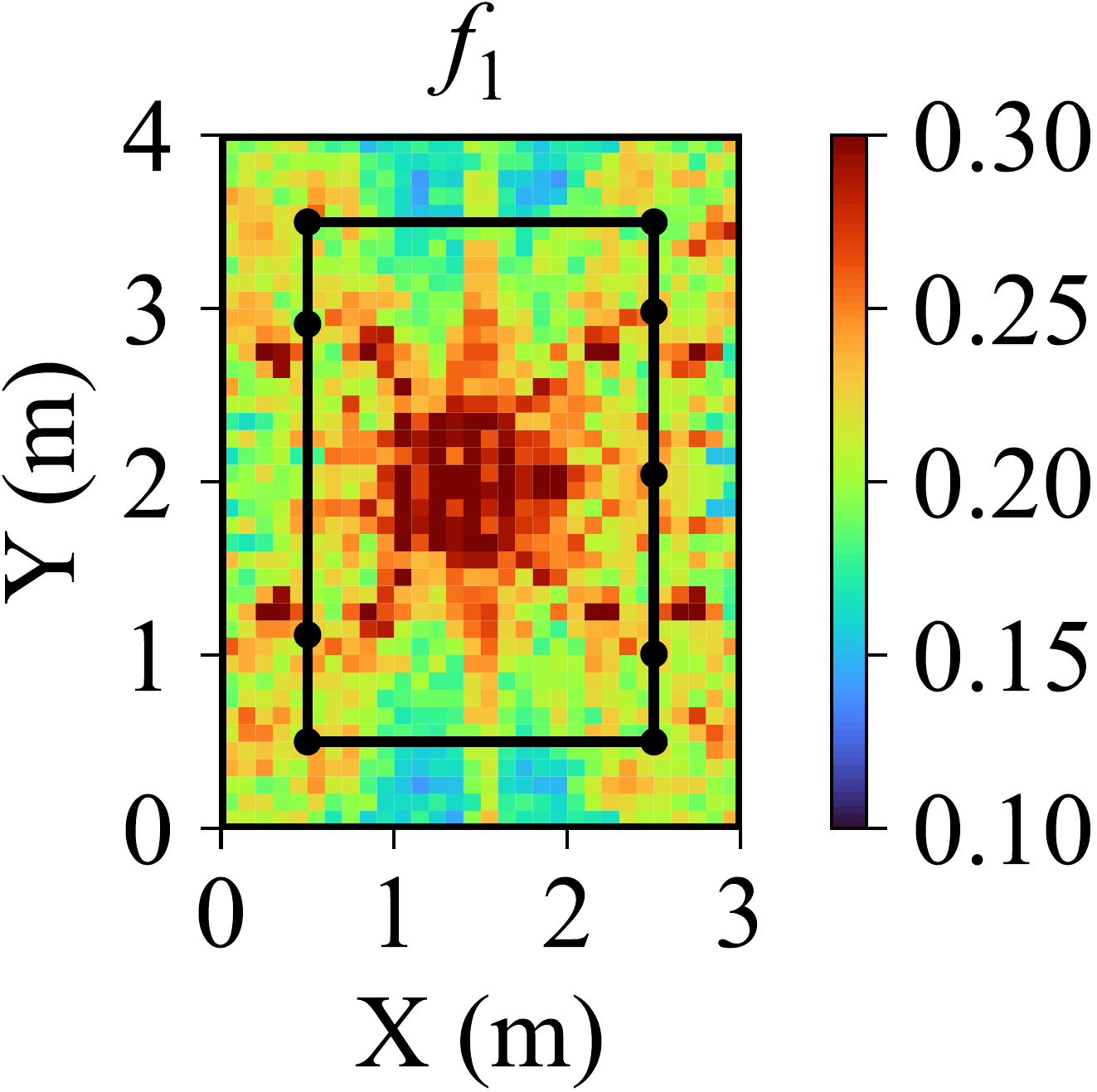}%
		\label{fig:pso_small_max_f2_f1}
	}\\
	\subfloat[$R=4$, best $f_1$]{%
		\includegraphics[width=0.16\textwidth]{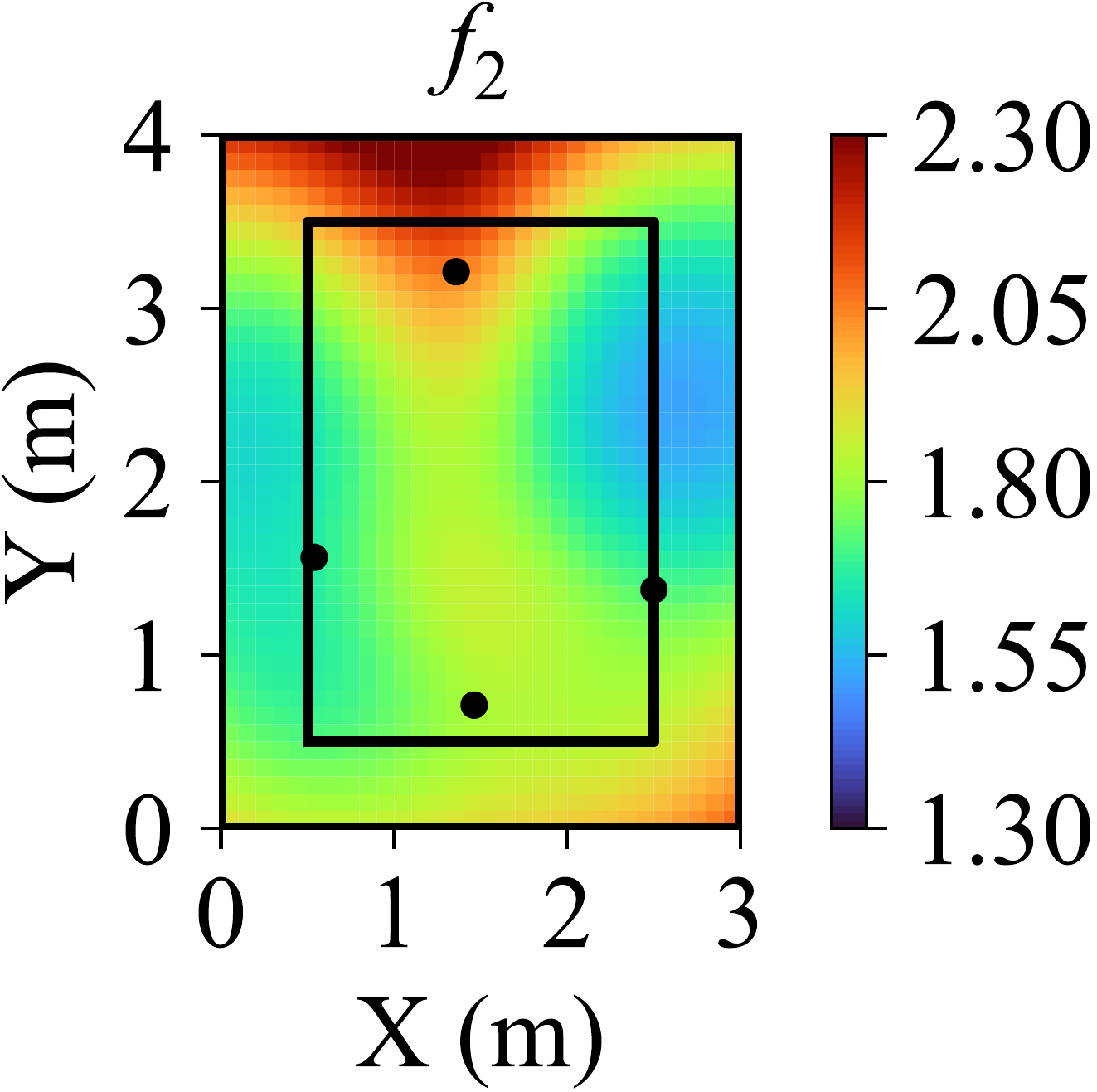}%
		\label{fig:pso_small_min_f1_f2}
	}
	\subfloat[$R=4$, best $f_2$]{%
		\includegraphics[width=0.16\textwidth]{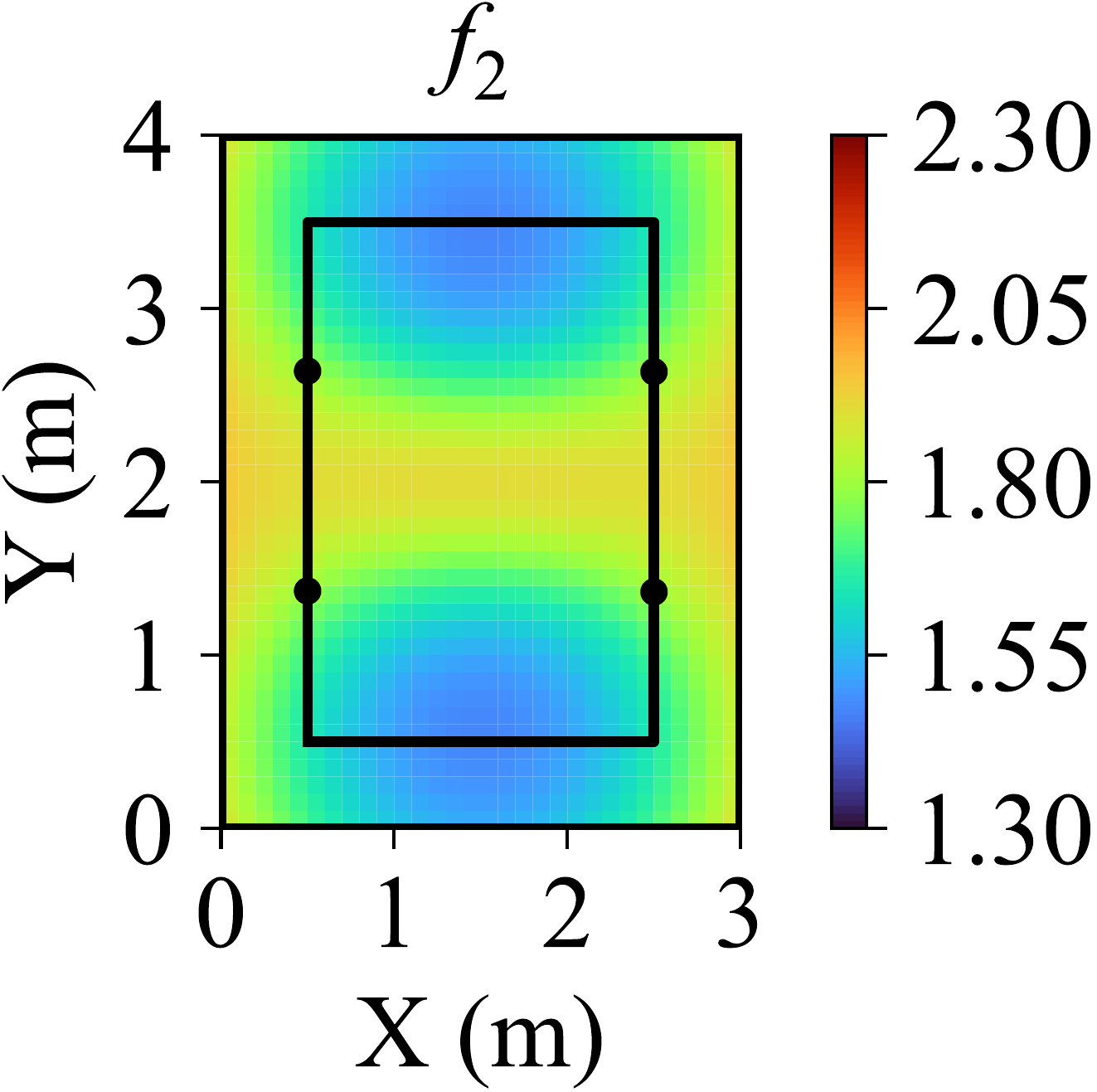}%
		\label{fig:pso_small_min_f2_f2}
	}
	\subfloat[$R=4$ rect]{%
		\includegraphics[width=0.16\textwidth]{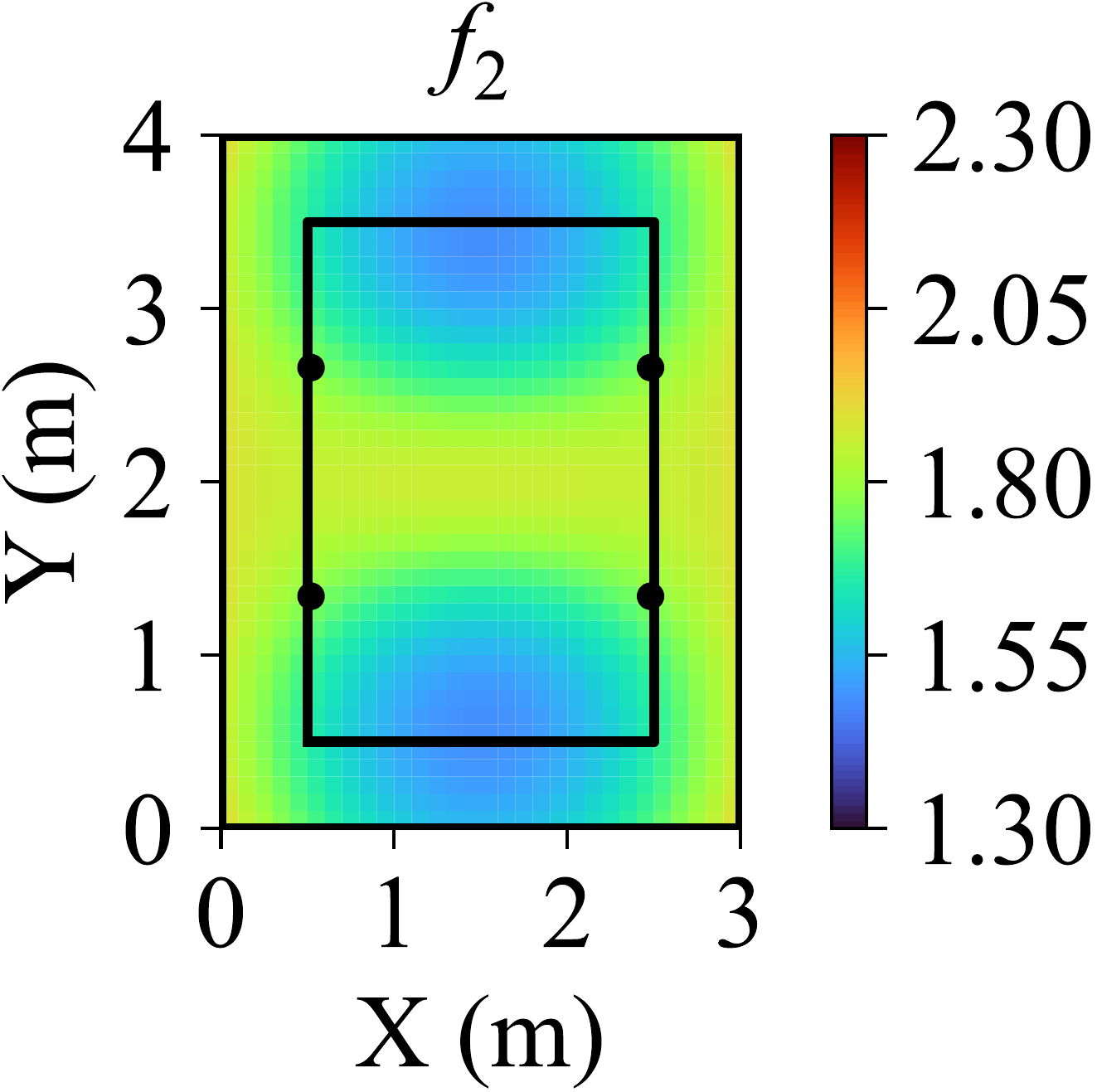}%
		\label{fig:pso_small_rect_f2}
	}
	\subfloat[$R=4$ rand, best $f_2$]{%
		\includegraphics[width=0.16\textwidth]{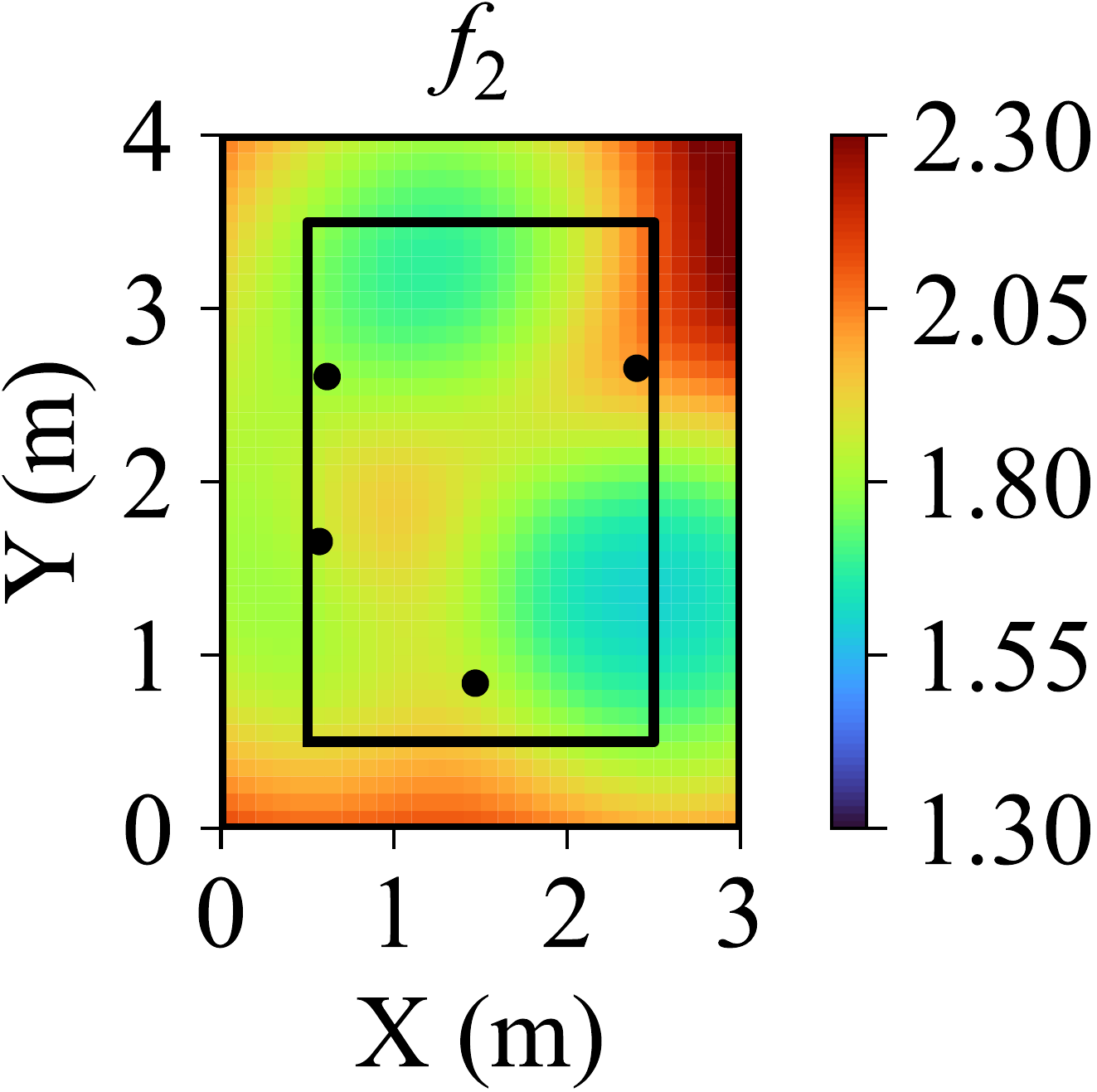}%
		\label{fig:pso_small_f2_rand}
	}
	\subfloat[$R=9$, best $f_1$]{%
		\includegraphics[width=0.16\textwidth]{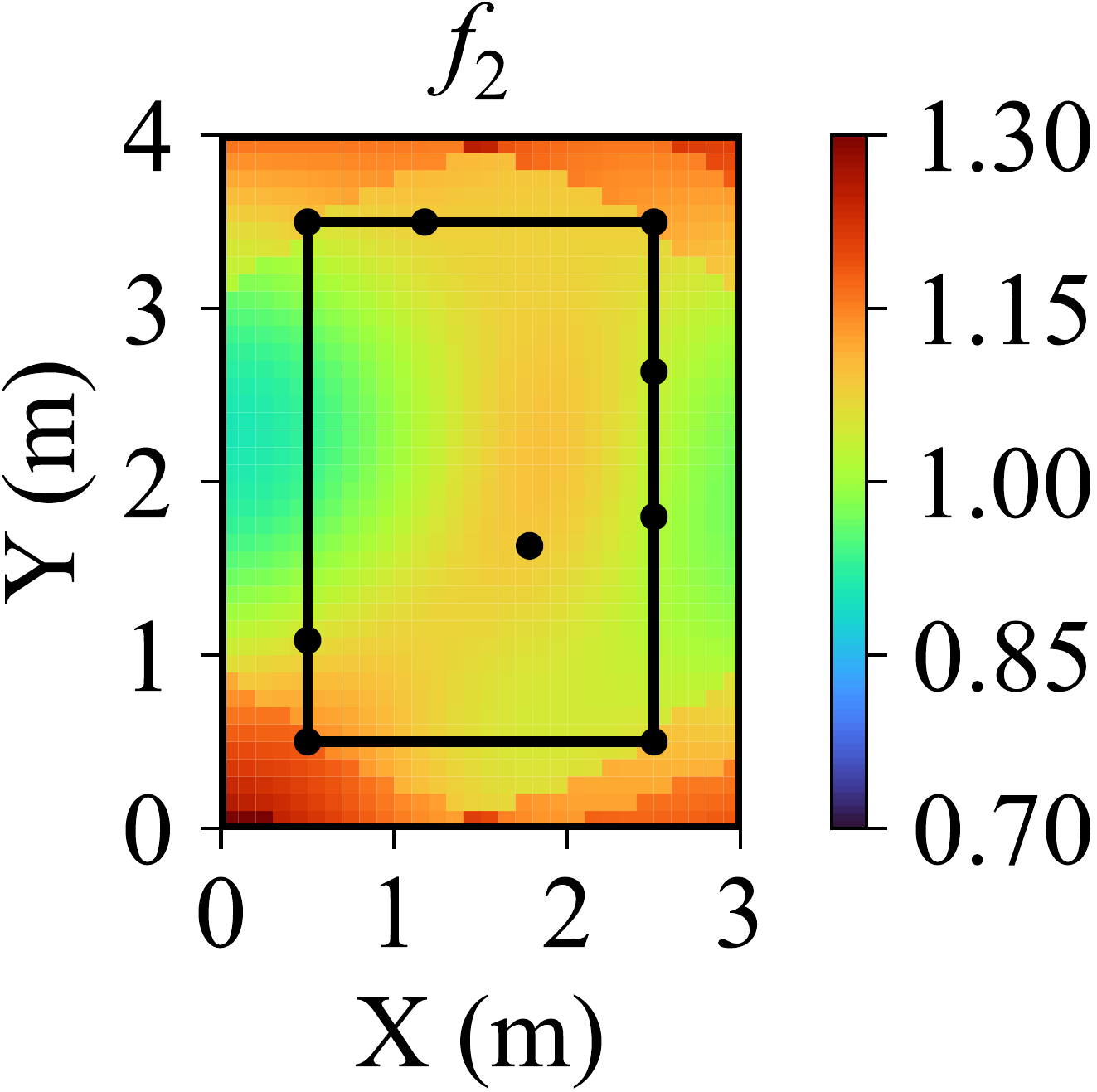}%
		\label{fig:pso_small_max_f1_f2}
	}
	\subfloat[$R=9$, best $f_2$]{%
		\includegraphics[width=0.16\textwidth]{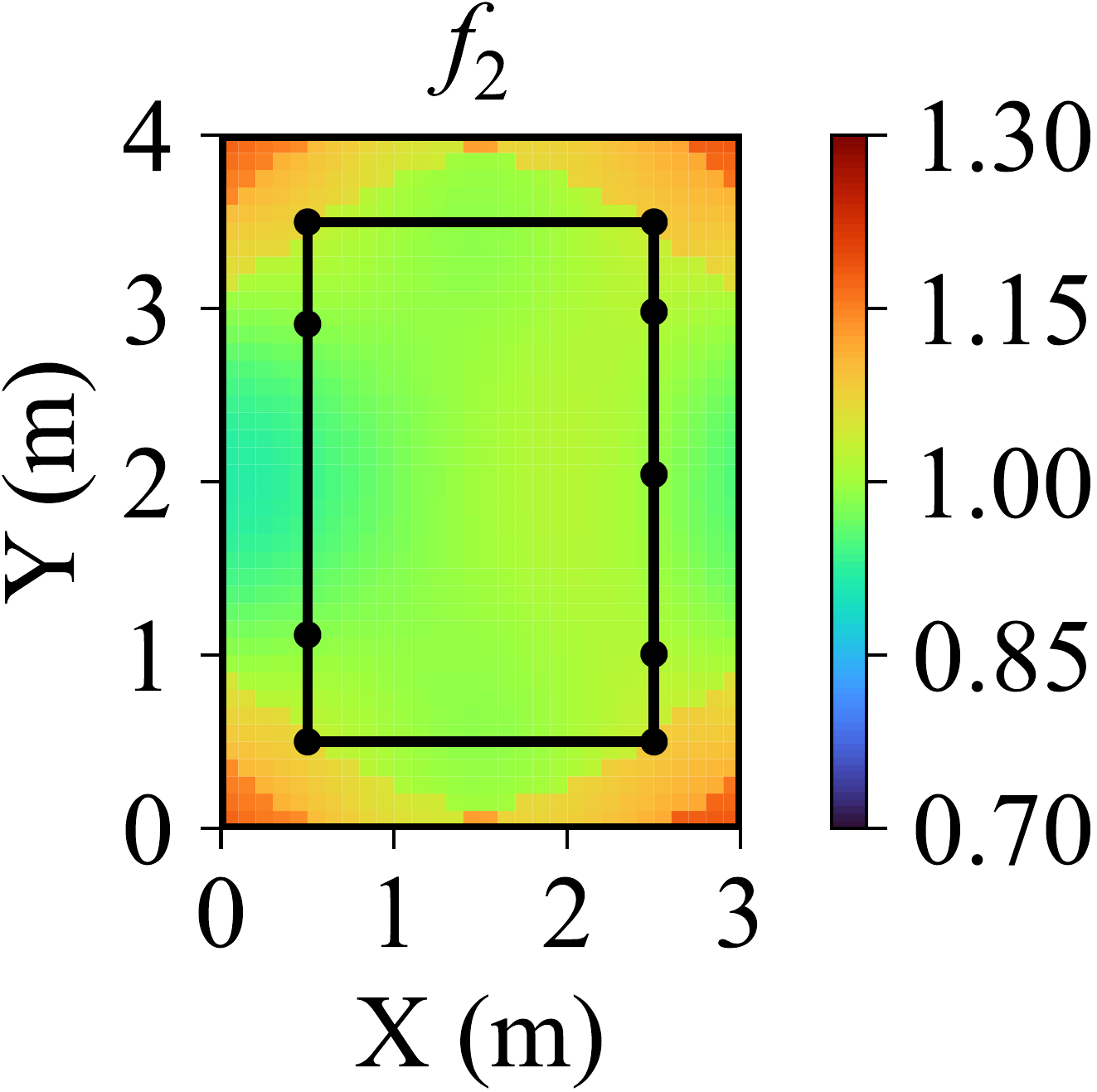}
		\label{fig:pso_small_max_f2_f2}
	}
	\caption{Small room $f_1$ maps (top row) and $f_2$ maps (bottom row) with $R_{\mathrm{min}}=4$ and $R_{\mathrm{max}}=9$ LRPs (black dots). Each column shows the LRP placement with the best $f_1$ or best $f_2$ for the respective number of LRPs, found by our PSO or by random placement (rand), except for the column rect, which shows the feasible LRP rectangle centered in the room with the lowest $f_2$.}
	\label{fig:pso_small}
\end{figure*}

\begin{figure*}[h!]
	\centering
	\subfloat[$R=8$, best $f_1$]{
		\includegraphics[width=0.19\textwidth]{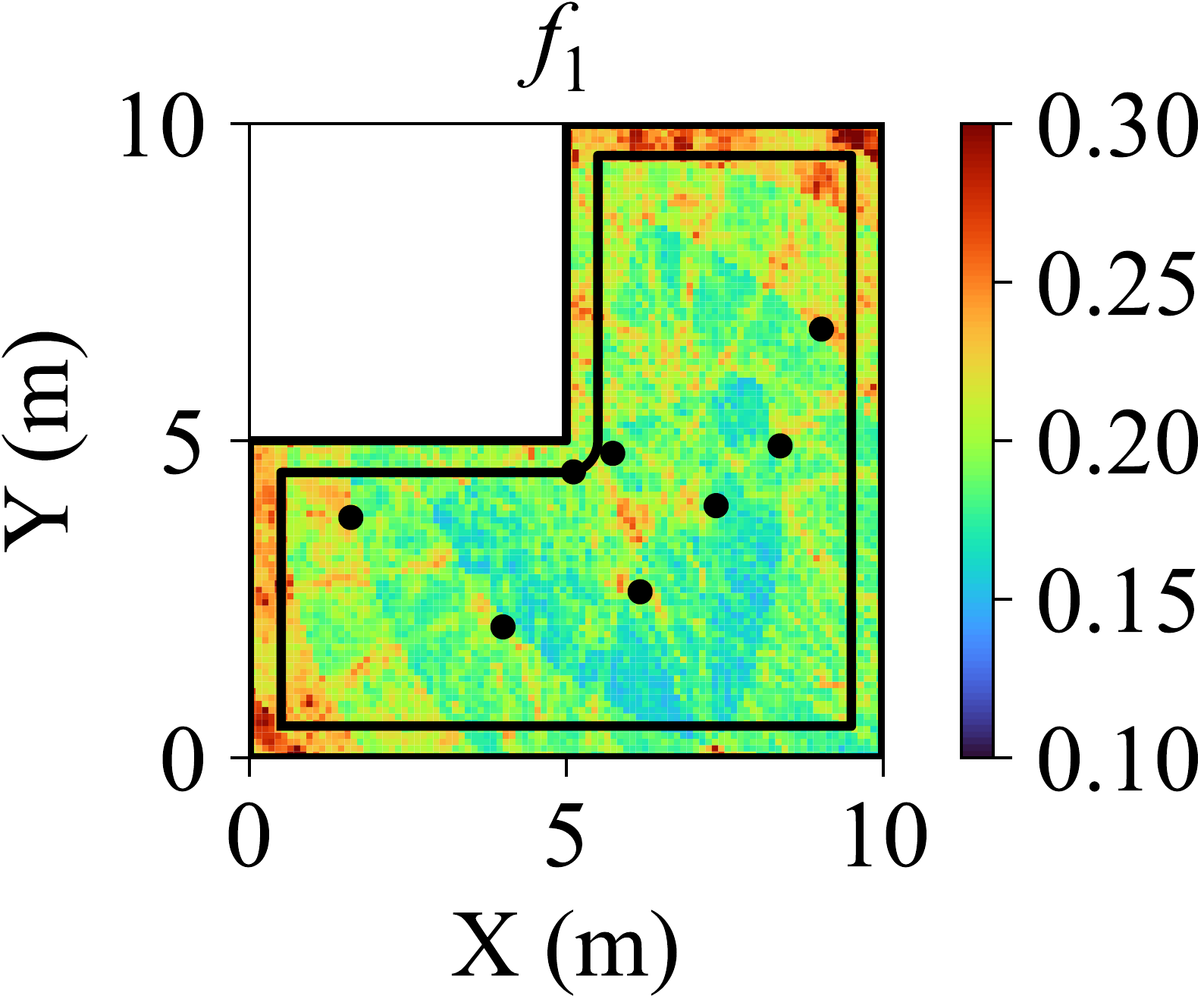}}
	\subfloat[$R=8$, best $f_2$]{
		\includegraphics[width=0.19\textwidth]{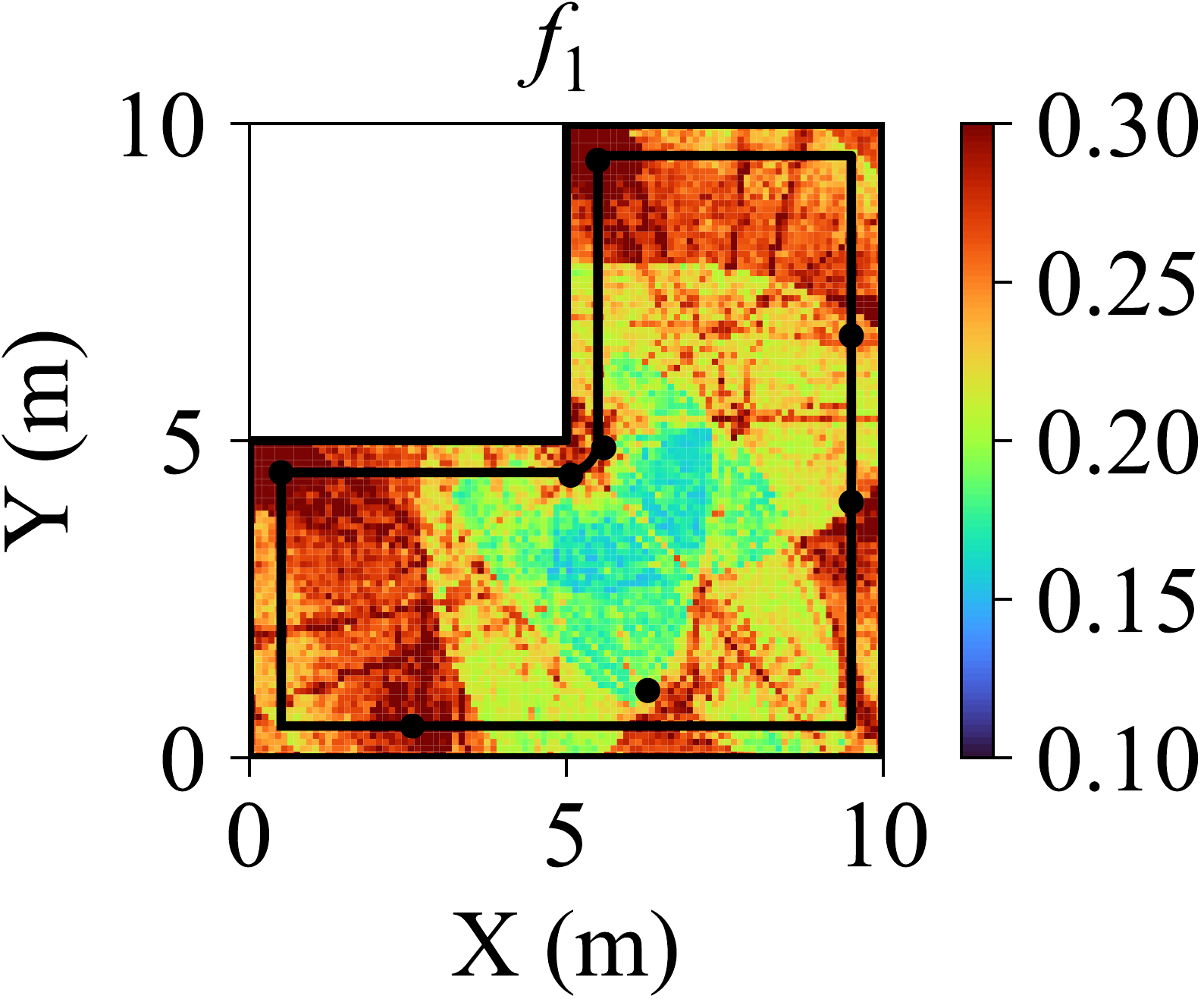}
	\label{fig:pso_medium_min_f2_f1}}
	\subfloat[$R=8$ rand, best $f_1$]{
		\includegraphics[width=0.19\textwidth]{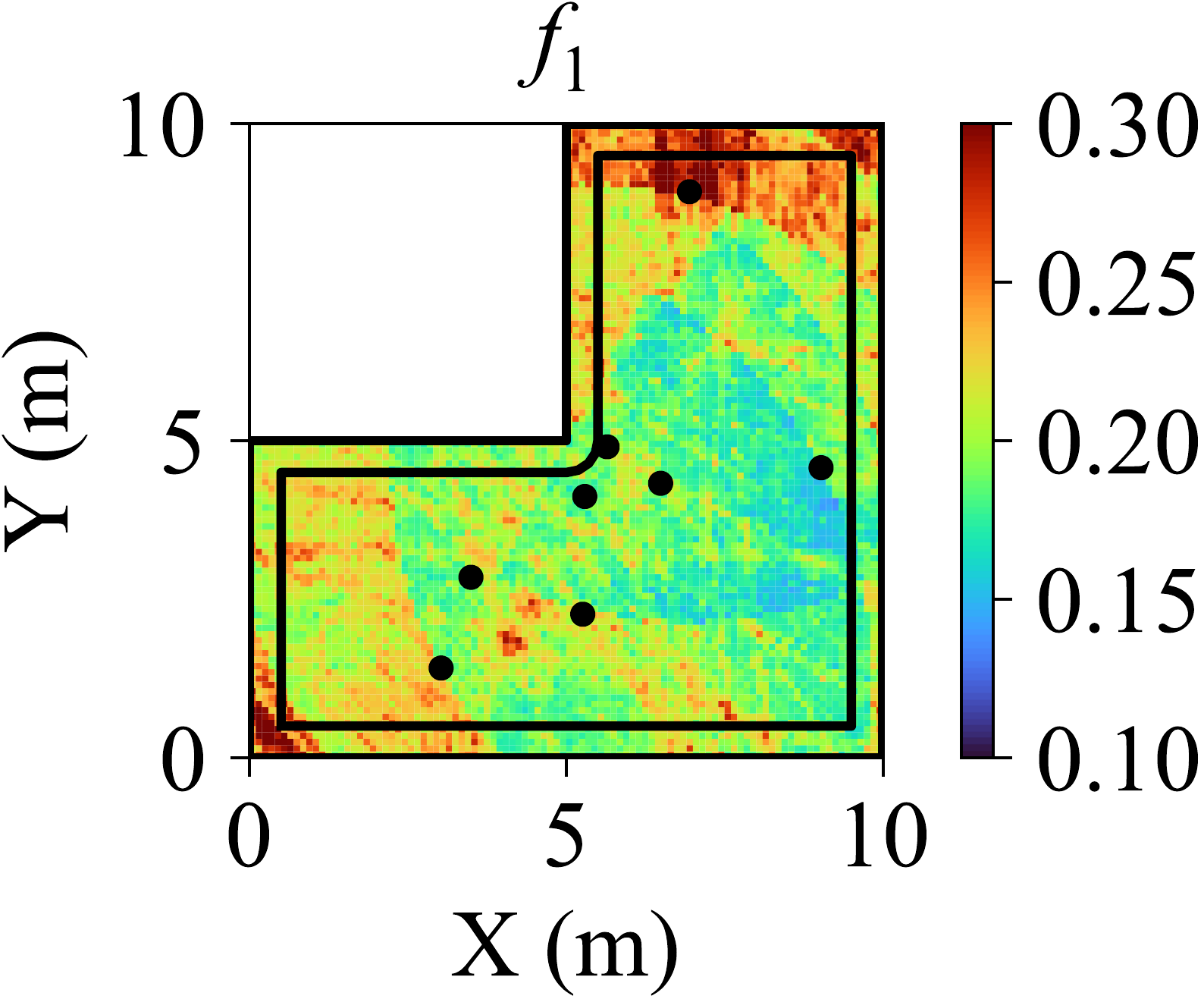}
		\label{fig:pso_medium_f1_rand}}
	\subfloat[$R=18$, best $f_1$]{
		\includegraphics[width=0.19\textwidth]{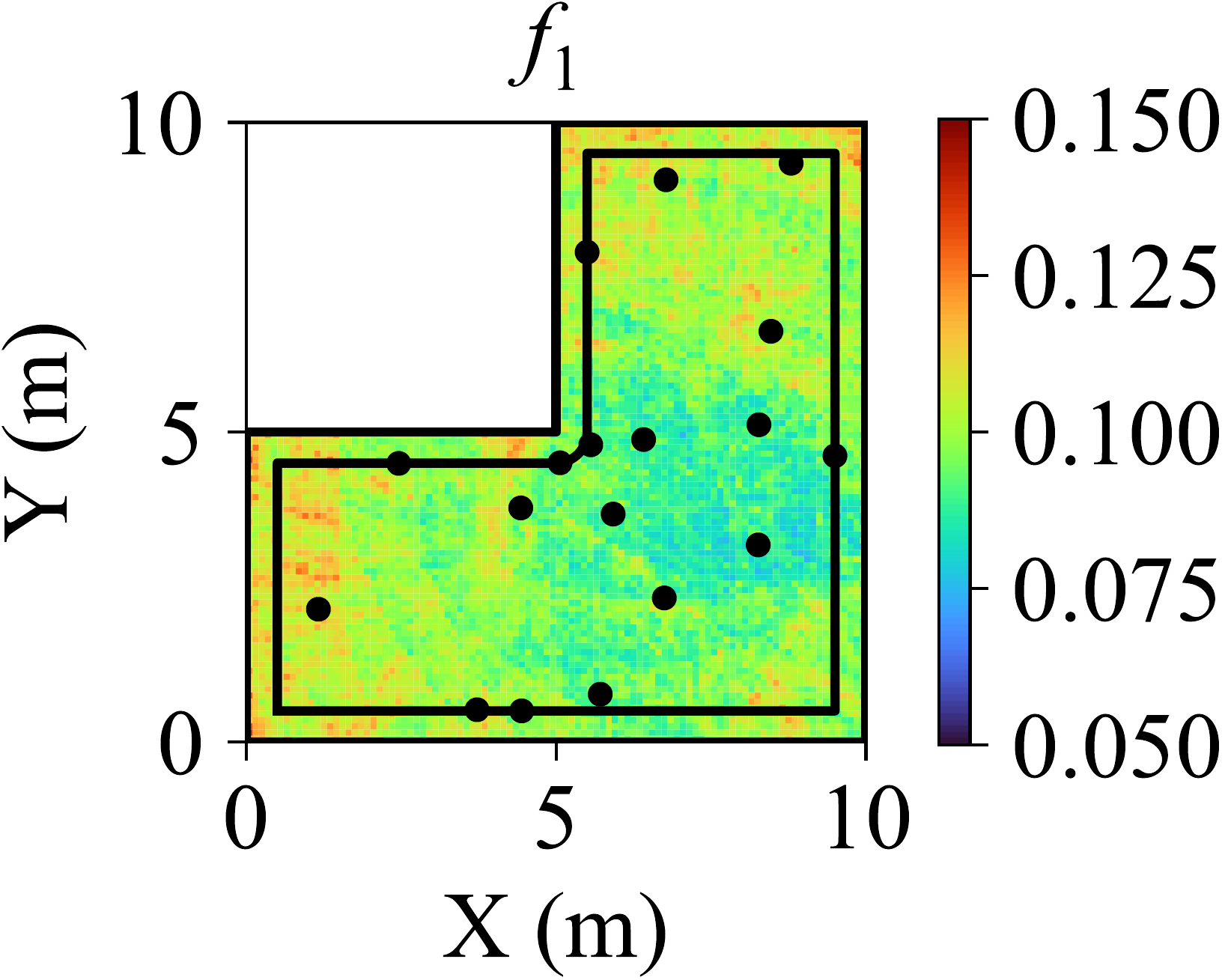}%
	}
	\subfloat[$R=18$, best $f_2$]{
		\includegraphics[width=0.19\textwidth]{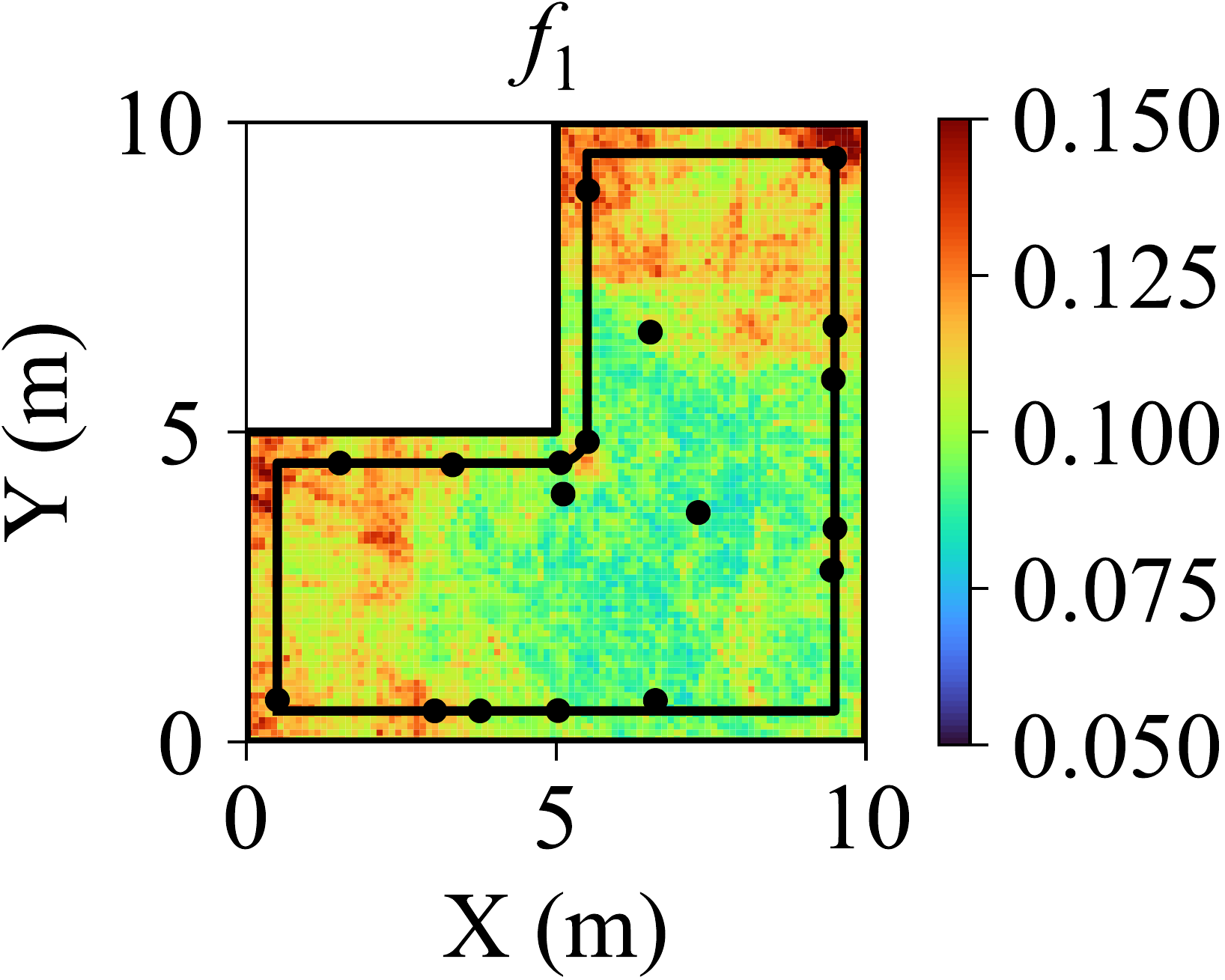}
	}
	\\
	\subfloat[$R=8$, best $f_1$]{
		\includegraphics[width=0.19\textwidth]{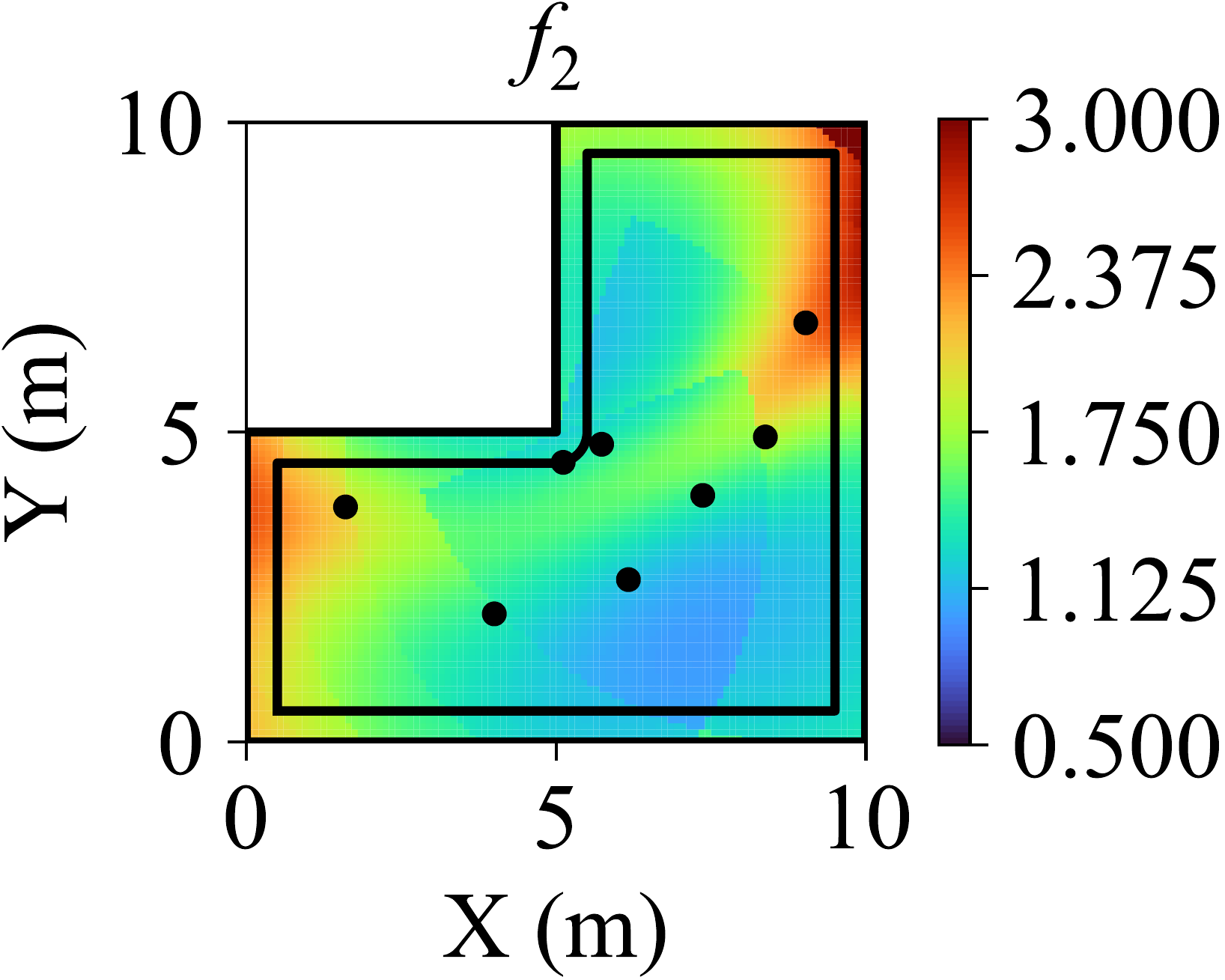}
	}
	\subfloat[$R=8$, best $f_2$]{%
		\includegraphics[width=0.19\textwidth]{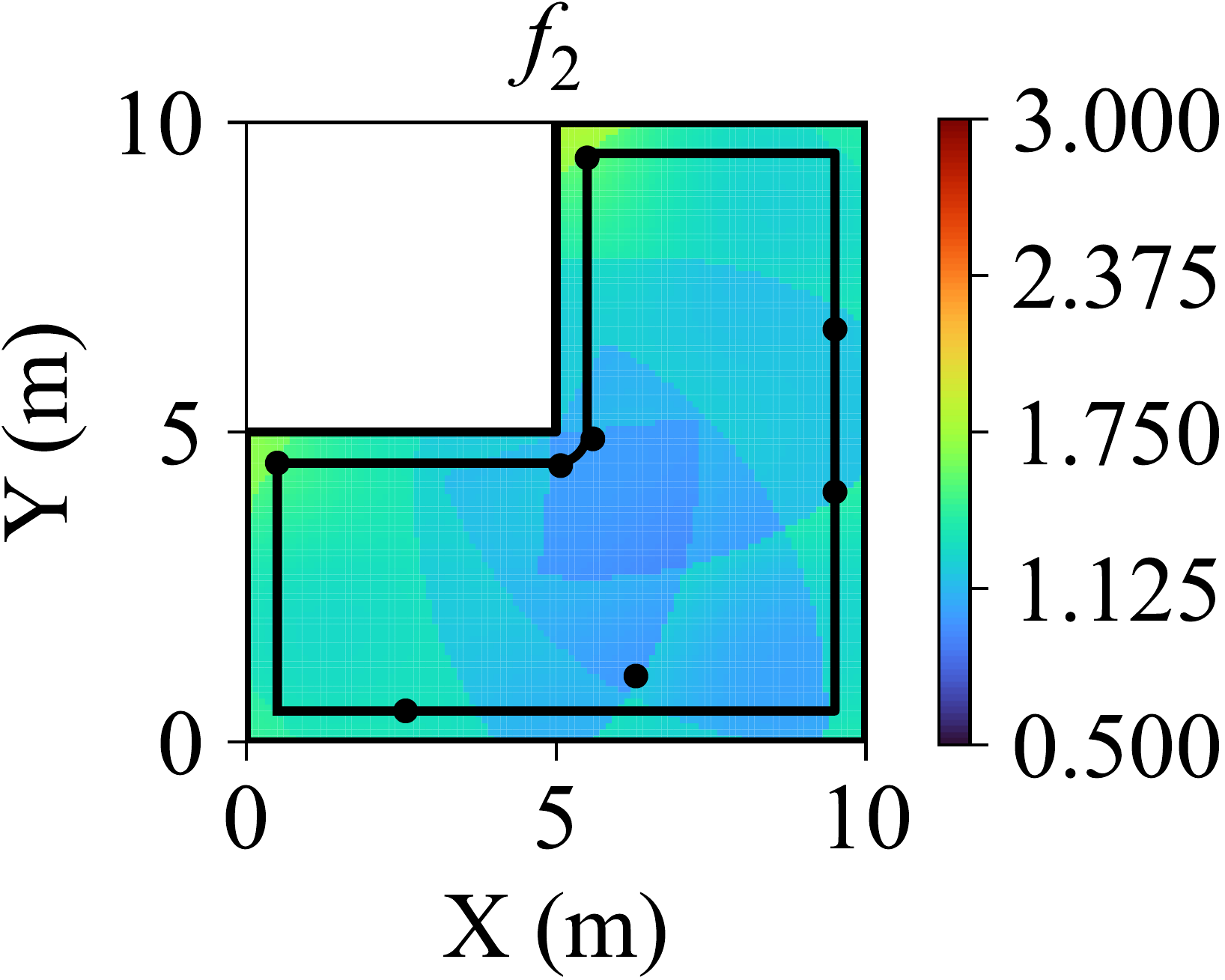}
	}
	\subfloat[$R=8$ rand, best $f_2$]{%
		\includegraphics[width=0.19\textwidth]{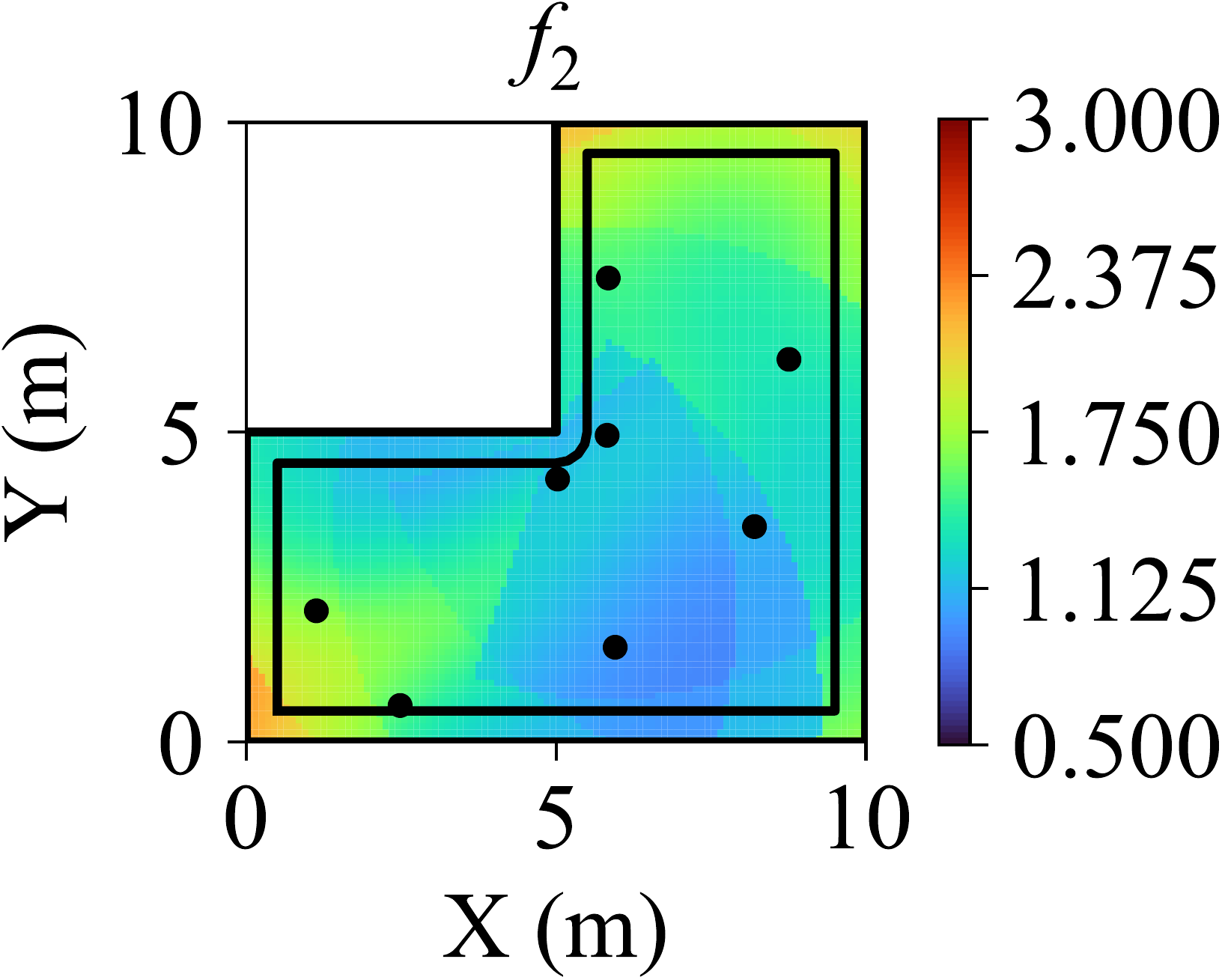}
		\label{fig:pso_medium_f2_rand}
	}
	\subfloat[$R=18$, best $f_1$]{%
		\includegraphics[width=0.19\textwidth]{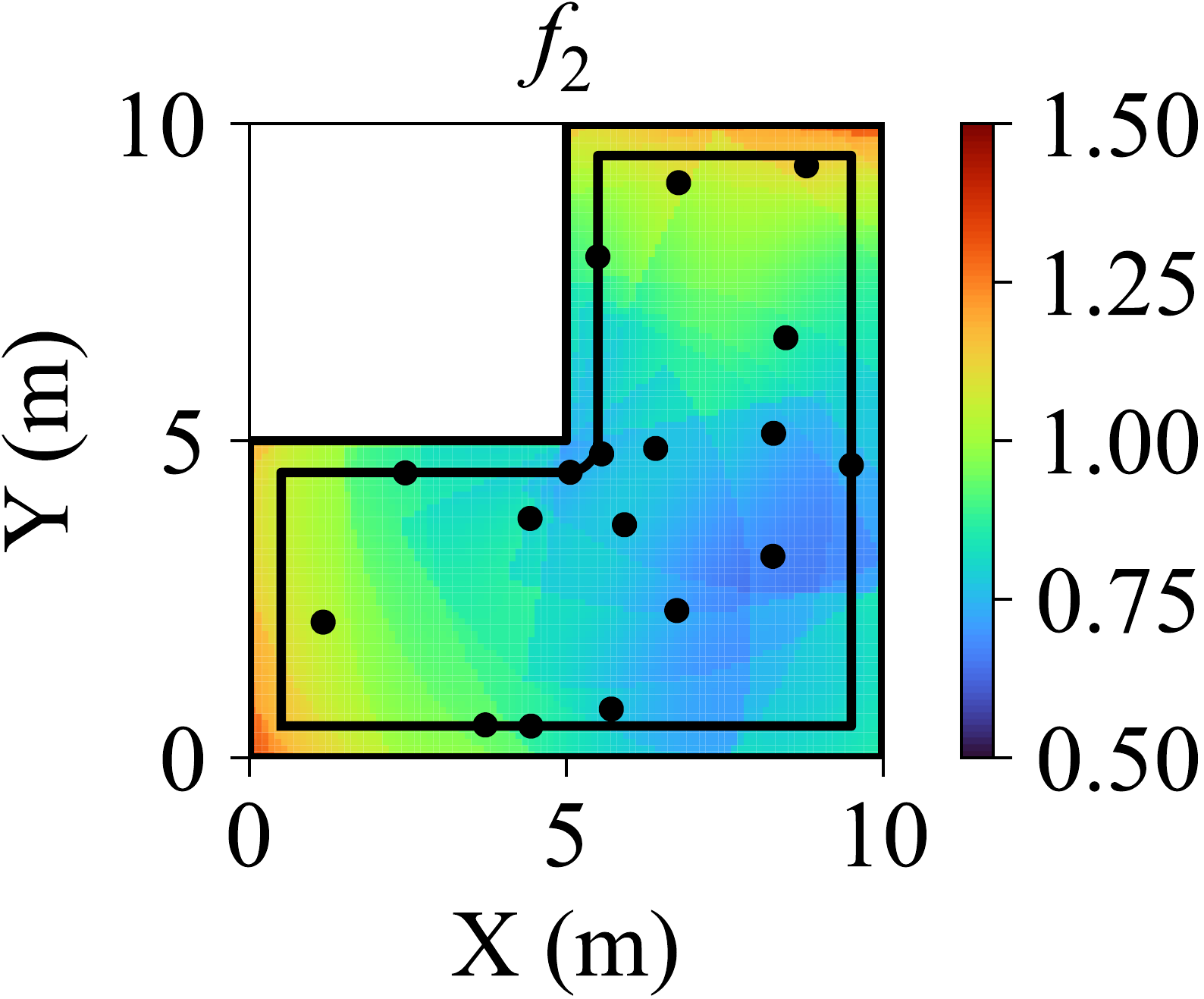}
	}
	\subfloat[$R=18$, best $f_2$]{%
		\includegraphics[width=0.19\textwidth]{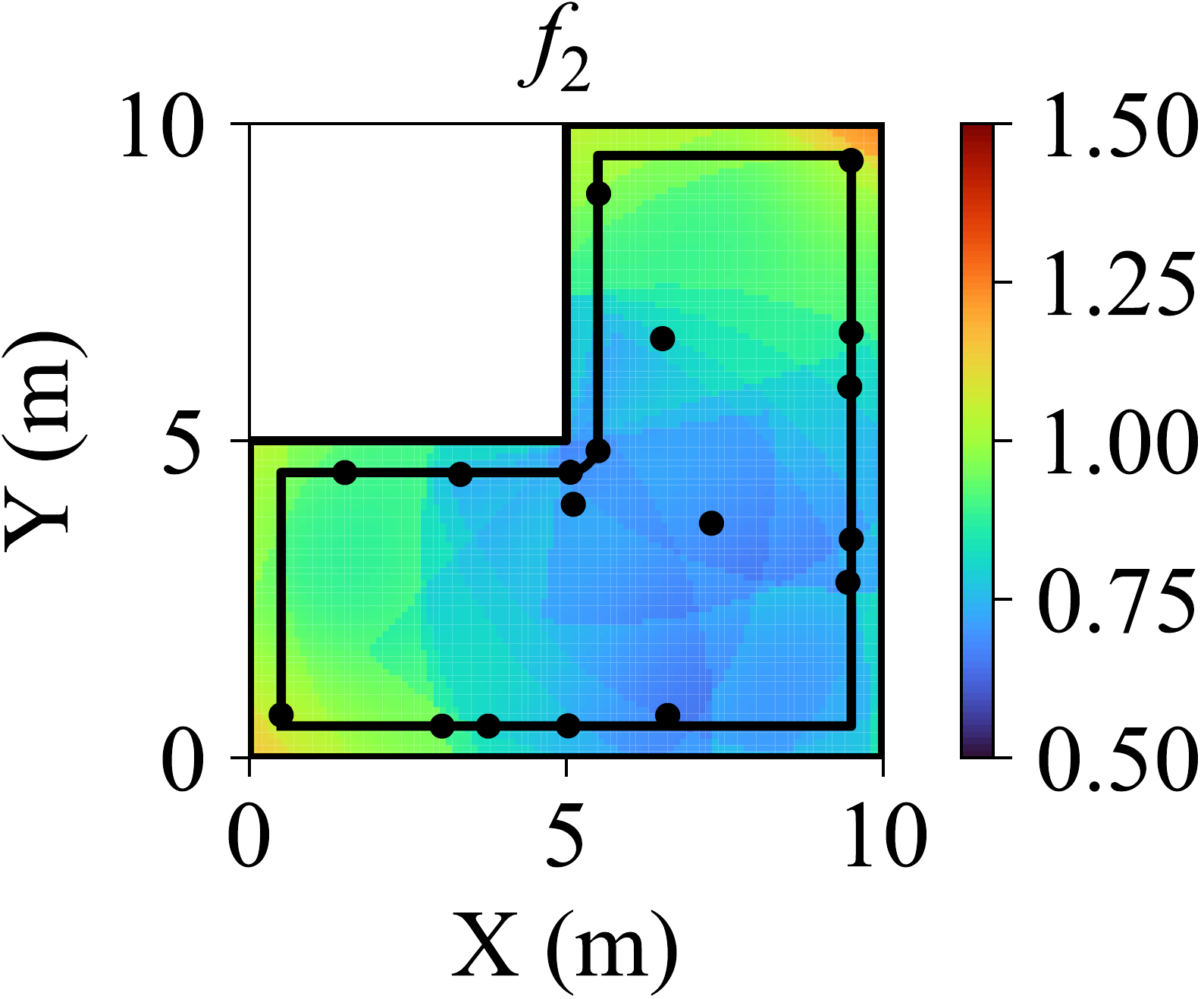}}
	\caption{Medium room $f_1$ maps (top row) and $f_2$ maps (bottom row) with $R_{\mathrm{min}}=8$ and $R_{\mathrm{max}}=18$ LRPs (black dots), arranged as in Fig.~\ref{fig:pso_small}.}
	\label{fig:pso_medium}
\end{figure*}
We visualize the optimized LRP placements for the small room in Fig.~\ref{fig:pso_small}.
Comparing the $f_1$ maps of the best $f_1$ and $f_2$ solutions with $R=4$ LRPs in Figs.~\ref{fig:pso_small_min_f1_f1} and~\ref{fig:pso_small_min_f2_f1}, one sees that in both cases LRPs are spatially spread out, which increases their geometric aperture. We also notice ambiguities (dark red points) that are symmetric w.r.t. the center of the almost rectangular LRP layout in Fig.~\ref{fig:pso_small_min_f2_f1}.

Fig.~\ref{fig:pso_small_rect_f1} shows the feasible LRP rectangle centered in the room with the lowest $f_2$ (rect) for comparison, which we found by a grid search over its side lengths and not with our PSO. With the perfect LRP rectangle, these symmetric fingerprint ambiguities are unresolvable, even with AMR tracking, as shown in Sec.~\ref{sec:exp_loc_small}.
The irregular layout of the best $f_1$ solution in Fig.~\ref{fig:pso_small_min_f1_f1} strongly reduces this ambiguity, but the rectangle yields the best $f_2$ (localization accuracy), as visible when comparing Fig.~\ref{fig:pso_small_min_f1_f2} with Fig.~\ref{fig:pso_small_rect_f2}.
The best $f_2$ solution of our PSO in Figs.~\ref{fig:pso_small_min_f2_f1} and~\ref{fig:pso_small_min_f2_f2} is an almost identical rectangle with the same $f_1$ and a slightly higher $f_2$.
This illustrates that $f_1$ and $f_2$ are conflicting, as the placement with the best $f_2$ has a high ambiguity and vice versa.
Finding a good compromise is non-trivial, which motivates our multi-objective optimization with a non-dominated front instead of a single weighted objective (Sec.~\ref{sec:pareto}).

Figs.~\ref{fig:pso_small_f1_rand} and~\ref{fig:pso_small_f2_rand} depict the best $f_1$ and the best $f_2$ placements out of the 500 feasible random ones with 4 LRPs and their respective $f_1$ and $f_2$ maps for comparison.
Our PSO produces better objective maps.
The $f_1$ map in Fig.~\ref{fig:pso_small_min_f1_f1} and the $f_2$ map in Fig.~\ref{fig:pso_small_min_f2_f2} show overall smaller values than those in Figs.~\ref{fig:pso_small_f1_rand} and~\ref{fig:pso_small_f2_rand}, respectively.
Table~\ref{tab:errors_loc} confirms for all three rooms that the best $f_1$ and the best $f_2$ of the PSO-optimized placements are lower than those of the random placements.

With $R=9$ LRPs, the $f_2$ maps of the best $f_1$ and best $f_2$ solutions in Figs.~\ref{fig:pso_small_max_f1_f2} and~\ref{fig:pso_small_max_f2_f2} have similar shapes.
The PSO has found that strategically placing one LRP inside the room while keeping the other LRPs spread out, as in Fig.~\ref{fig:pso_small_max_f1_f1}, greatly reduces the fingerprint ambiguity in comparison to Fig.~\ref{fig:pso_small_max_f2_f1}.

We repeat the same experiment for the medium room and show the results in Fig.~\ref{fig:pso_medium}.
In all cases, LRPs cluster around the inner corner at (5,5) m to achieve sufficient LRP coverage.
While most LRPs in the best $f_2$ solutions lie on the boundary of $\Omega_{\mathrm{LRP}}$, which again maximizes the aperture, in the best $f_1$ solutions they are inside the room.
This gives much better $f_1$ maps but causes bad $f_2$ values, particularly in the corners of the room.
The best random LRP placements again show poorer results than our PSO-optimized ones.
Between the best $f_1$ and best $f_2$ solutions, the non-dominated front of each number of LRPs offers intermediate trade-offs, which we evaluate in Experiment~2.
We omit the maps for the large room, because they look similar to those for the medium room.

\subsection{Experiment 2: Effect on Localization}
\label{sec:exp_loc}
\subsubsection{Localization Framework}
We evaluate the localization with the RadarLRP framework of Part~I \cite{radarlrp_part1}, which we briefly summarize here.
A raytracing simulator \cite{irs25}, calibrated with real data from our demonstrator, generates the baseband signals of the \gls{CS} radar on the AMR along simulated trajectories, including reflections by the LRPs and by the room (clutter).
From each baseband frame, an \gls{rD} map is computed, and an \gls{OS-CFAR} detection chain extracts the ranges and relative velocities of LRP candidates, including \glspl{FA} from clutter.
A \acrfull{MCL} with \gls{KLD} sampling fuses these detections with simulated odometry.
For each MCL particle, it assigns the predicted ranges of the visible LRPs to the detections by gating and \gls{NN} assignment and weights the particle with the resulting range likelihood.
The \gls{MCL} first resolves the global ambiguity (initialization) and then tracks the AMR (tracking).

\subsubsection{Setup}
We simulate 10 random AMR trajectories per room with $t_{\mathrm{max}}=200$ time steps each (see the Appendix).
The time steps are separated by $\Delta t=\SI{100}{ms}$.
Each trajectory starts at rest, and the AMR reaches its final speed of around $\SI{1.0}{m/s}$ after a linear acceleration over ten time steps.
We simulate baseband signals with $B=\SI{2}{GHz}$, for which simulated reproductions of the real demonstrator experiments are closest to the real data in mean and median error \cite{radarlrp_part1}.
The maximum number of MCL particles $N_{\mathrm{max}}$ is set to \num{15000}, \num{75000}, and \num{150000} for the small, medium, and large rooms, respectively.
Due to the adaptive number of particles of \gls{KLD} sampling, the typical number of particles during tracking is in the range of 500 to 1200 in the small room and 500 to 700 in the medium and large rooms, i.e., close to the lower bound $N_{\mathrm{min}}=500$ \cite{radarlrp_part1}.

As in Part~I \cite{radarlrp_part1}, we use three levels of realism.
The \emph{clutter} scenario simulates the room reflections with the raytracer.
The \emph{no clutter} scenario omits them but keeps the noise, i.e., the LRPs are in free space.
The \emph{theoretical model} bypasses the rD maps and adds i.i.d., zero-mean Gaussian noise with a standard deviation of \SI{5}{cm} to the ideal LRP ranges and with a standard deviation of \SI{5}{cm/s} to the ideal LRP velocities of Sec.~\ref{sec:model}, without any \gls{FA} or miss.
As each LRP is detected independently there, LRP interactions in the rD maps, i.e., mutual distortions of LRP peaks, do not occur.
The clutter and no clutter scenarios thus differ by the clutter, and the no clutter scenario and the theoretical model differ by the LRP interactions in the rD map.

We evaluate the PSO-optimized LRP placements with the best $f_1$ ($f_1$ opt), the best $f_2$ ($f_2$ opt), and intermediate placements (int) from the same non-dominated front, as well as the best random placements for $f_1$ ($f_1$ rand) and $f_2$ ($f_2$ rand).
In the large room, a single random placement has both the best $f_1$ and the best $f_2$ (rand).
In both the small and medium rooms, we evaluate four intermediate placements, int1.1 to int1.4, along the non-dominated front between $f_1$ opt and $f_2$ opt.
To select these placements, we normalize each objective to $[0,1]$ over the front and connect adjacent solutions by straight line segments.
Starting from $f_1$ opt, we select the solutions closest to 20\%, 40\%, 60\%, and 80\% of the total path length as int1.1 to int1.4, respectively.
We report the mean, median, 95th percentile (P95), and maximum of the 2D positioning error, i.e., of the Euclidean distance between the estimated and the true 2D AMR position.
Each localization experiment is run with 5 different random seeds on the same simulated radar signals.
We compute the error statistics per seed over all 10 trajectories and report their mean and standard deviation over the 5 seeds. The published data include videos of the clutter experiments in the small room for all investigated LRP placements to visualize how the LRP placement influences localization.
For the medium and large rooms, they include the videos of $f_1$ opt, $f_2$ opt, and the random placements.

\begin{table*}[h!]
	\centering
	\setlength{\tabcolsep}{5pt}
	\caption{Localization errors in cm of the evaluated LRP placements in the simulation with clutter, together with their objective values $f_1$ and $f_2$ (lower is better). Errors are measured during tracking, i.e., starting at $t=51$ (after $50\cdot\Delta t=\SI{5}{s}$), and given as mean $\pm$ standard deviation over the 5 seeds.}
	\label{tab:errors_loc}
	\begin{tabular}{l r r r r r r}
		\toprule
		 & $f_1$ & $f_2$ & Mean & Median & P95 & Max\\
		\midrule
		\multicolumn{7}{l}{Small room, 4 LRPs (Fig.~\ref{fig:small_clutter_tracking})} \\
		\midrule
		$f_1$ opt & \textbf{0.5714} & 1.7970 & 1.30 $\pm$ 0.03 & 0.52 $\pm$ 0.02 & 5.83 $\pm$ 0.20 & 14.26 $\pm$ 1.53 \\
		int1.1 & 0.6250 & 1.7622 & 1.09 $\pm$ 0.01 & 0.47 $\pm$ 0.01 & 4.98 $\pm$ 0.19 & 12.20 $\pm$ 0.51 \\
		int1.2 & 0.6260 & 1.7564 & 1.11 $\pm$ 0.02 & 0.48 $\pm$ 0.02 & 5.10 $\pm$ 0.13 & 14.23 $\pm$ 1.15 \\
		int1.3 & 0.6667 & 1.7492 & \textbf{1.05} $\pm$ 0.02 & \textbf{0.46} $\pm$ 0.02 & \textbf{4.73} $\pm$ 0.06 & \textbf{11.48} $\pm$ 0.87 \\
		int1.4 & 0.6897 & 1.7287 & 1.06 $\pm$ 0.03 & \textbf{0.46} $\pm$ 0.01 & 4.89 $\pm$ 0.25 & 12.78 $\pm$ 2.26 \\
		$f_2$ opt & 0.7692 & 1.7091 & 123.59 $\pm$ 19.31 & 69.61 $\pm$ 64.71 & 358.72 $\pm$ 9.14 & 419.38 $\pm$ 0.17 \\
		rect & 0.7692 & \textbf{1.7057} & 125.38 $\pm$ 29.13 & 76.71 $\pm$ 81.17 & 359.59 $\pm$ 8.52 & 419.36 $\pm$ 1.00 \\
		$f_1$ rand & 0.6250 & 2.4787 & 1.68 $\pm$ 0.02 & 0.68 $\pm$ 0.03 & 7.21 $\pm$ 0.17 & 17.22 $\pm$ 2.77 \\
		$f_2$ rand & 0.6452 & 1.8537 & 1.37 $\pm$ 0.03 & 0.56 $\pm$ 0.02 & 6.15 $\pm$ 0.12 & 16.91 $\pm$ 2.87 \\
		\midrule
		\multicolumn{7}{l}{Medium room, 8 LRPs (Fig.~\ref{fig:medium_objectives_lab})} \\
		\midrule
		$f_1$ opt & \textbf{0.2410} & 1.5732 & 1.03 $\pm$ 0.03 & 0.52 $\pm$ 0.02 & 3.87 $\pm$ 0.13 & 12.06 $\pm$ 1.07 \\
		int1.1 & 0.2469 & 1.4675 & 1.11 $\pm$ 0.02 & 0.54 $\pm$ 0.01 & 4.04 $\pm$ 0.07 & 10.96 $\pm$ 0.56 \\
		int1.2 & 0.2564 & 1.3313 & 0.98 $\pm$ 0.03 & 0.47 $\pm$ 0.02 & 3.80 $\pm$ 0.19 & 11.92 $\pm$ 1.46 \\
		int1.3 & 0.2703 & 1.2691 & 0.89 $\pm$ 0.02 & \textbf{0.45} $\pm$ 0.02 & 3.58 $\pm$ 0.13 & 8.52 $\pm$ 1.12 \\
		int1.4 & 0.2901 & 1.2228 & 0.85 $\pm$ 0.02 & \textbf{0.45} $\pm$ 0.01 & \textbf{3.20} $\pm$ 0.11 & \textbf{7.26} $\pm$ 0.45 \\
		$f_2$ opt & 0.3175 & \textbf{1.2174} & \textbf{0.84} $\pm$ 0.02 & \textbf{0.45} $\pm$ 0.03 & 3.33 $\pm$ 0.05 & 7.69 $\pm$ 0.59 \\
		$f_1$ rand & 0.2597 & 1.6220 & 1.43 $\pm$ 0.05 & 0.66 $\pm$ 0.04 & 5.43 $\pm$ 0.17 & 22.86 $\pm$ 4.82 \\
		$f_2$ rand & 0.2703 & 1.3677 & 0.88 $\pm$ 0.02 & 0.46 $\pm$ 0.02 & 3.34 $\pm$ 0.10 & 10.55 $\pm$ 1.66 \\
		\midrule
		\multicolumn{7}{l}{Large room, 18 LRPs} \\
		\midrule
		$f_1$ opt & \textbf{0.2128} & 0.9944 & \textbf{0.84} $\pm$ 0.01 & \textbf{0.45} $\pm$ 0.02 & 3.25 $\pm$ 0.12 & \textbf{8.17} $\pm$ 1.17 \\
		$f_2$ opt & 0.2632 & \textbf{0.9470} & 0.96 $\pm$ 0.02 & 0.51 $\pm$ 0.01 & 3.45 $\pm$ 0.13 & 14.05 $\pm$ 4.83 \\
		rand & 0.2299 & 1.0164 & 0.85 $\pm$ 0.02 & 0.46 $\pm$ 0.02 & \textbf{3.08} $\pm$ 0.12 & 11.06 $\pm$ 1.83 \\
		\bottomrule
	\end{tabular}
\end{table*}

\subsubsection{Results: Small Room}
\label{sec:exp_loc_small}
\begin{figure*}[h!]
	\centering

	\subfloat[Initialization: Theoretical model.]{%
	\includegraphics[width=0.31\textwidth]{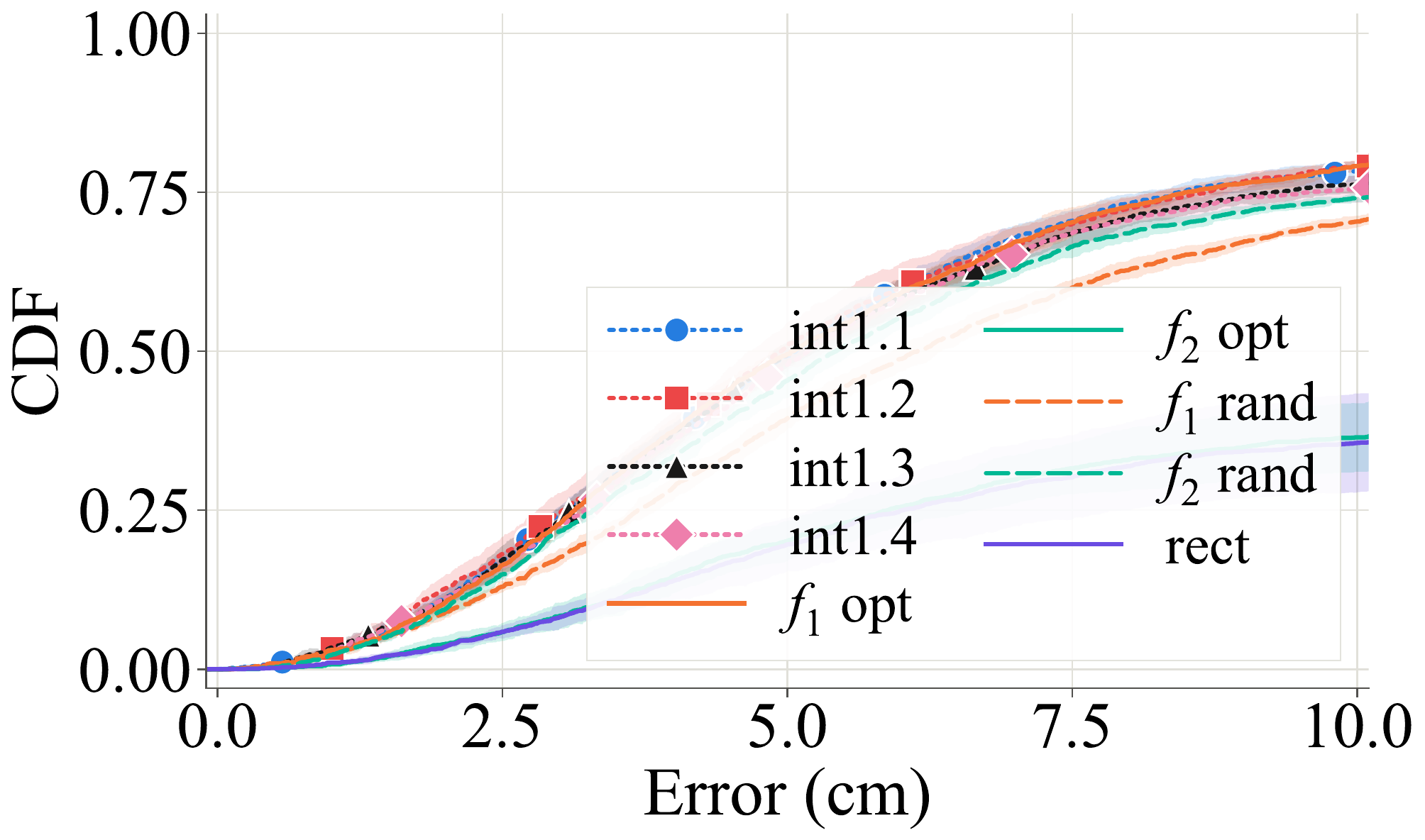}%
	\label{fig:small_ideal_init}
	}\hspace{0.02\textwidth}%
	\subfloat[Initialization: No clutter.]{%
		\includegraphics[width=0.31\textwidth]{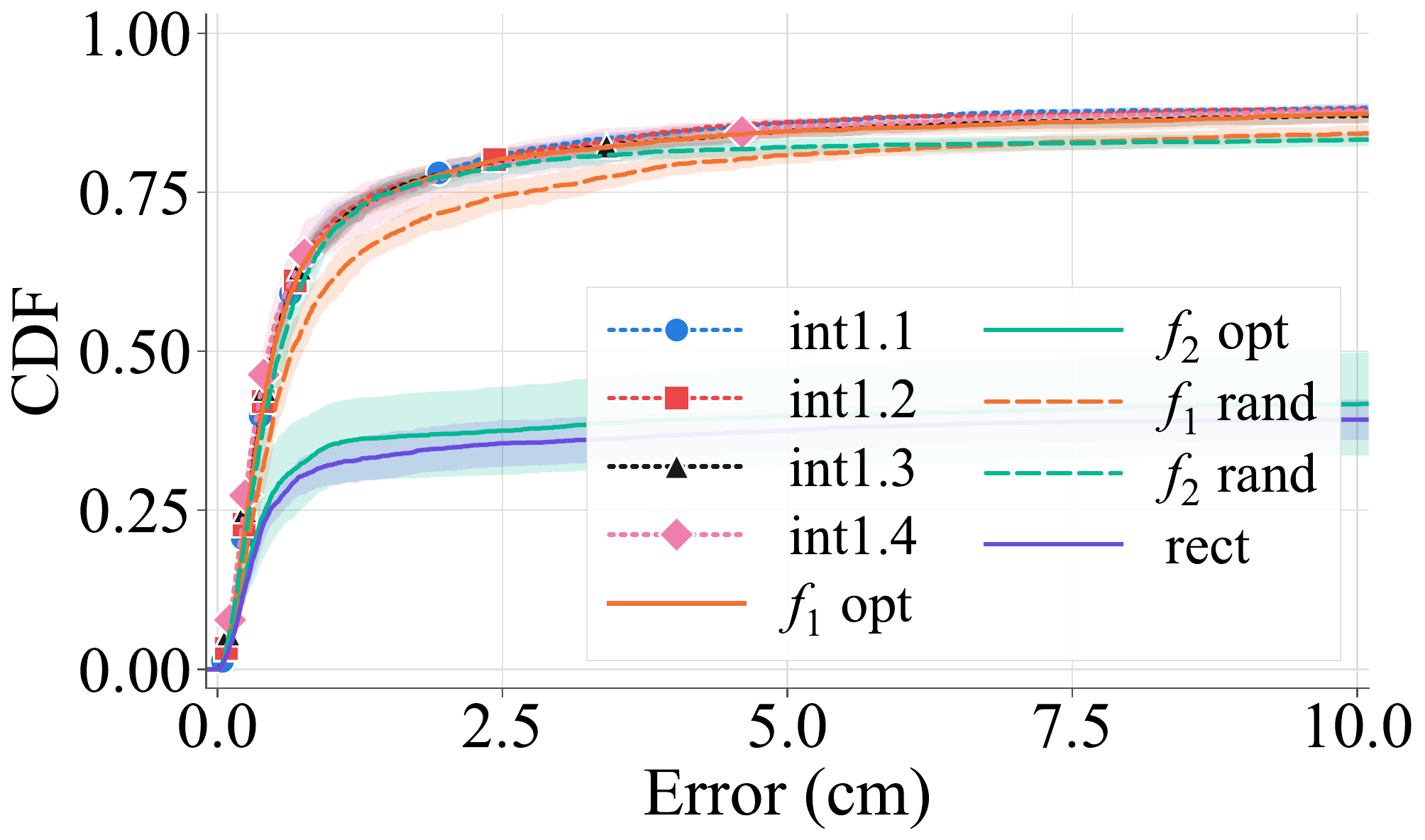}%
		\label{fig:small_freespace_init}
	}\hspace{0.02\textwidth}%
	\subfloat[Initialization: Clutter.]{%
		\includegraphics[width=0.31\textwidth]{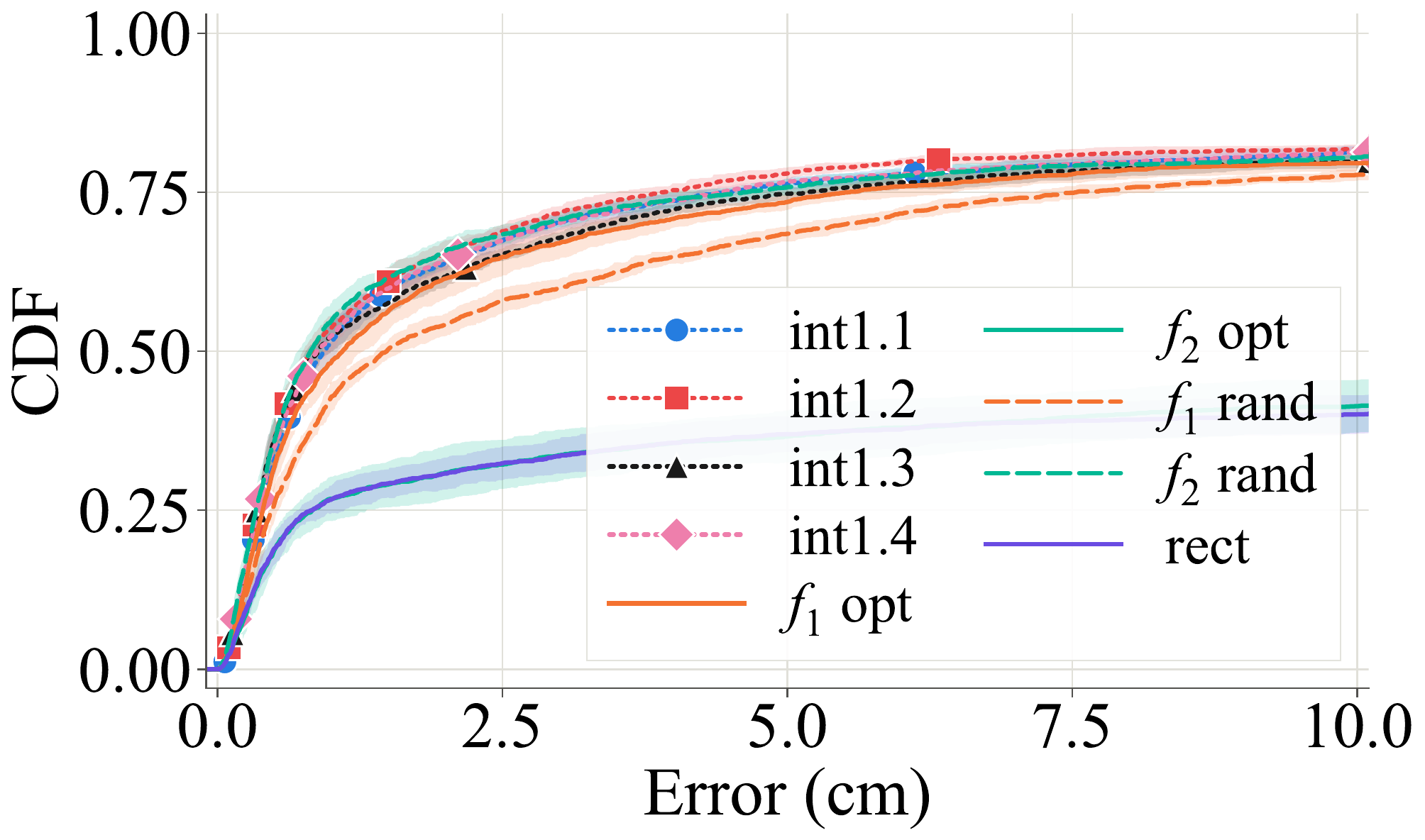}
		\label{fig:small_clutter_init}
	}\\

	\subfloat[Tracking: Theoretical model.]{%
		\includegraphics[width=0.31\textwidth]{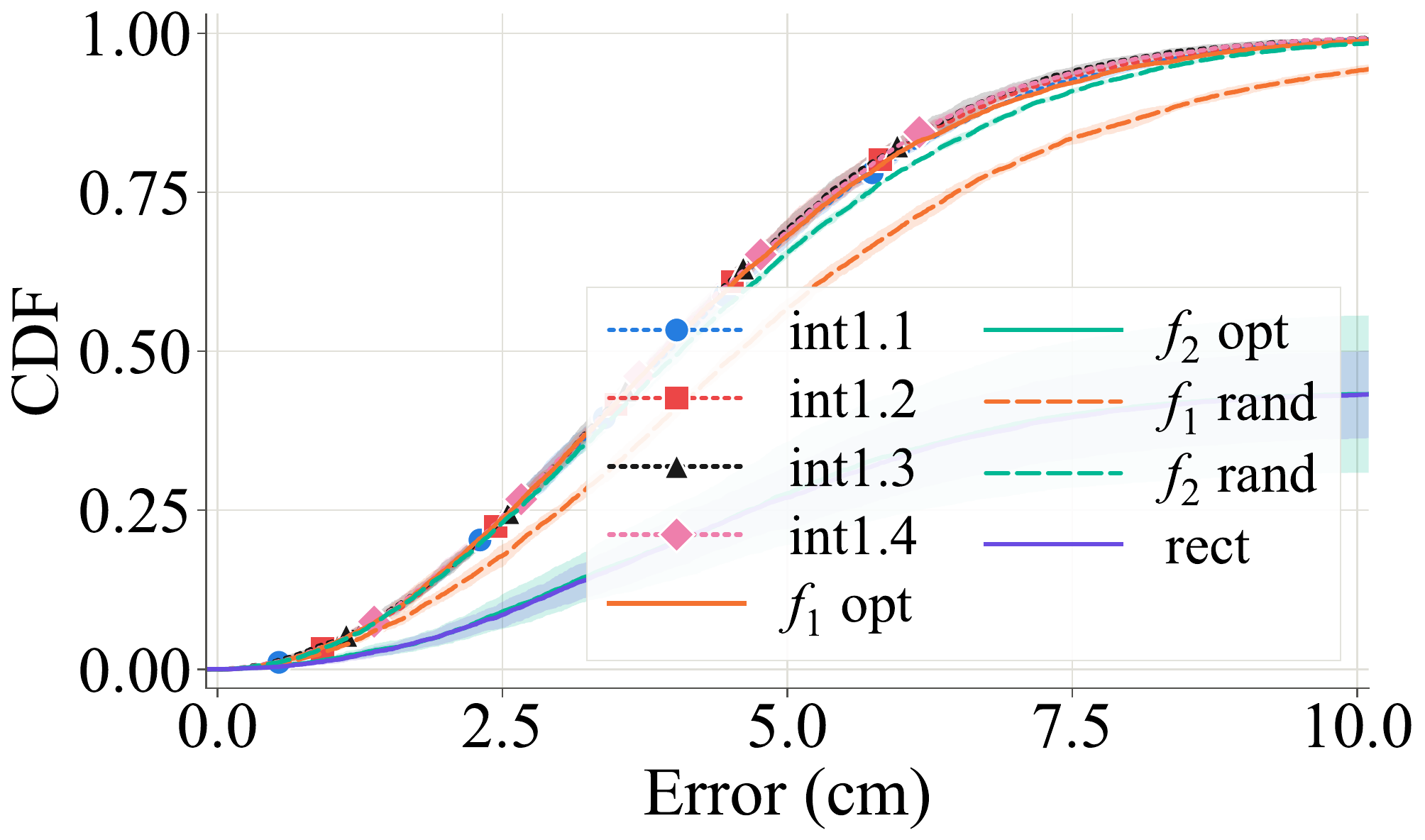}%
		\label{fig:small_ideal_tracking}
	}\hspace{0.02\textwidth}%
	\subfloat[Tracking: No clutter.]{%
		\includegraphics[width=0.31\textwidth]{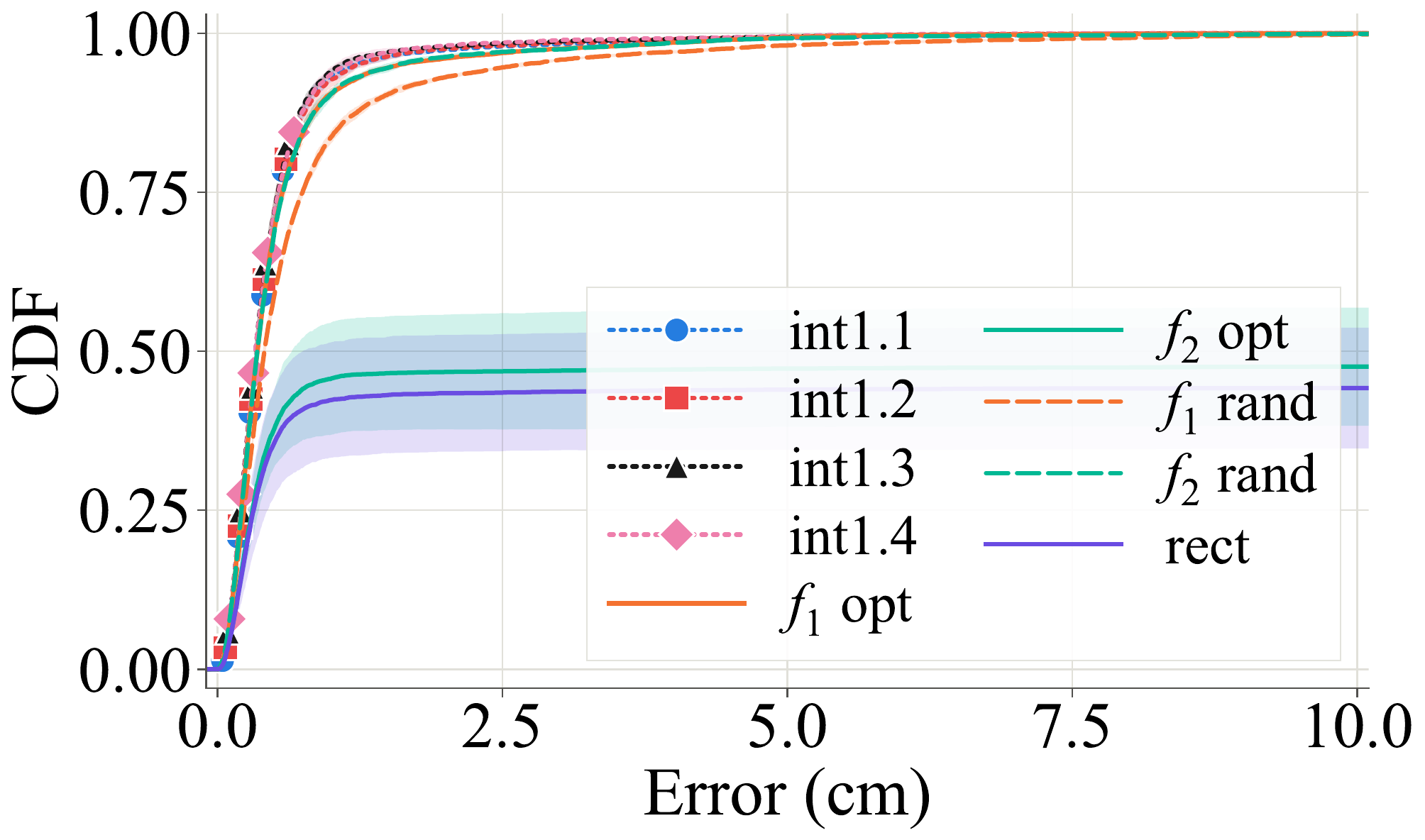}%
	\label{fig:small_freespace_tracking}
	}\hspace{0.02\textwidth}%
	\subfloat[Tracking: Clutter.]{%
		\includegraphics[width=0.31\textwidth]{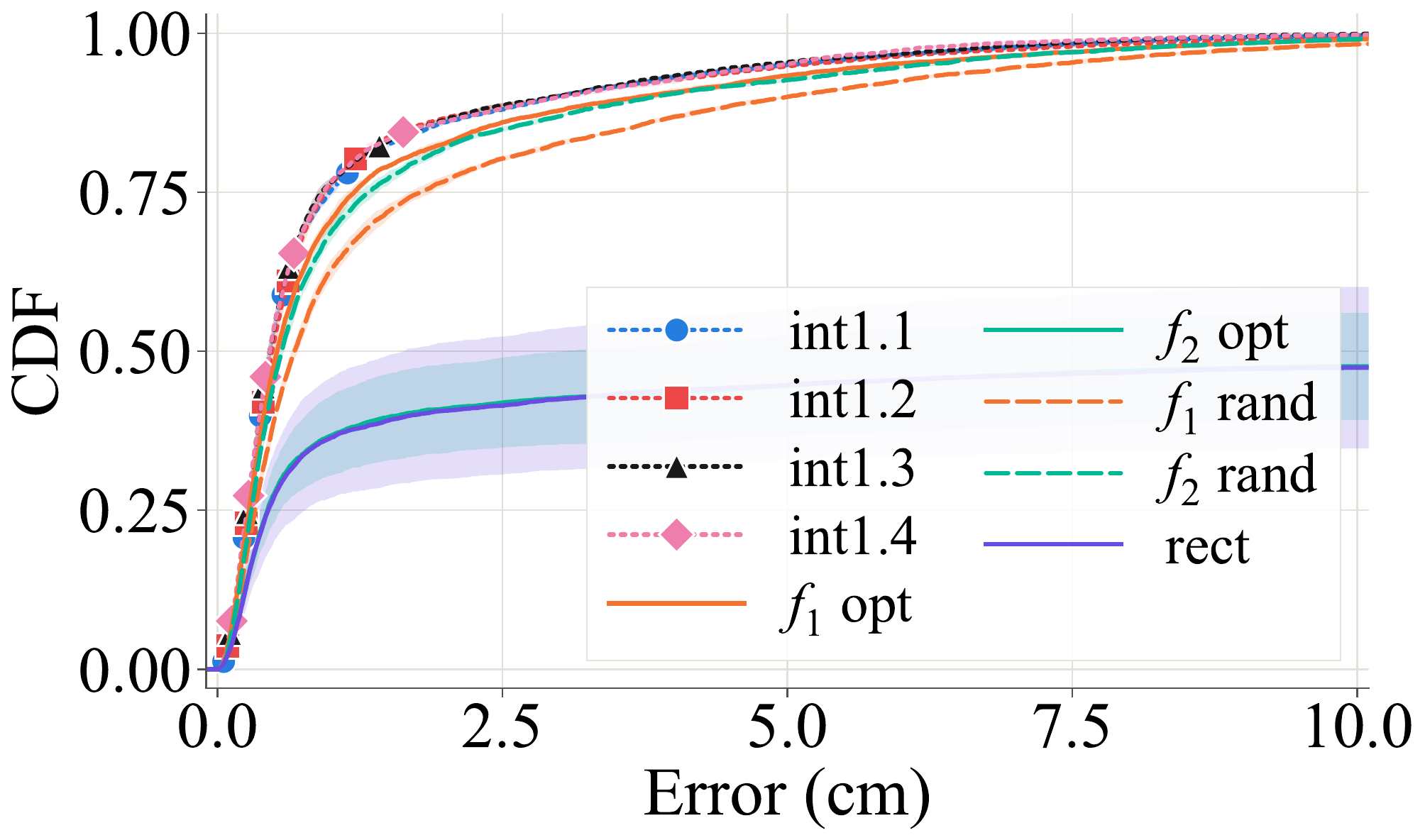}
	\label{fig:small_clutter_tracking}
	}

	\caption{\Glspl{CDF} of 2D positioning errors in the small room with 4 LRPs. The top row shows the errors during the first 50 time steps, i.e., during an initialization period. The bottom row shows the errors starting at time step 51, i.e., during AMR tracking. ``Opt'' are PSO-optimized LRP placements and ``rand'' are the best of 500 random placements. Int1.1 to int1.4 are LRP placements with 4 LRPs from the non-dominated front (see Fig.~\ref{fig:pso_fronts_small} bottom) between the best $f_1$ and $f_2$ placements (Sec.~\ref{sec:exp_loc}), and rect is the LRP rectangle of Fig.~\ref{fig:pso_small_rect_f1}. Each curve is the mean over the 5 seeds, and the shaded band shows $\pm$ one standard deviation.}
	\label{fig:cdf_small}
\end{figure*}

Fig.~\ref{fig:cdf_small} shows the \glspl{CDF} for the small room.
The top row in Fig.~\ref{fig:cdf_small} shows the errors during the first 50 time steps ($50\cdot\Delta t=\SI{5}{s}$), i.e., during initialization.
In the theoretical model (Fig.~\ref{fig:small_ideal_init}), the PSO-optimized placement $f_1$ opt and the placements int1.1 and int1.2 perform similarly and produce the best results.
The placements int1.3, int1.4, and $f_2$ rand are slightly worse. The $f_1$ rand placement is notably worse, although it has the same $f_1$ objective value as the int1.1 placement (see Table~\ref{tab:errors_loc}). Int1.1 being better than $f_1$ rand indicates that low \gls{HDOP} ($f_2$) matters not only for tracking, but also during initialization.
The placement $f_2$ opt has the highest $f_1$ and symmetric ambiguities (see Fig.~\ref{fig:pso_small_min_f2_f1}). Its \gls{CDF} flattens because of large errors from unresolved ambiguities.
The same holds for rect (Fig.~\ref{fig:pso_small_rect_f1}).
Purely optimizing for $f_2$ is susceptible to creating such regular LRP placements that cause positioning ambiguities which are hard to resolve. Without clutter (Fig.~\ref{fig:small_freespace_init}), the behavior is similar to the theoretical model.
Without clutter, $f_1$ opt and int1.1 to int1.4 perform almost identically, and both random placements are slightly worse.
With clutter (Fig.~\ref{fig:small_clutter_init}), the advantage of $f_1$ opt over $f_2$ rand diminishes and both placements give almost identical initialization performance, as do int1.1 to int1.4, whereas other LRP placements are clearly worse.

\begin{figure*}[h!]
	\centering

	\subfloat[Theoretical model.]{%
		\includegraphics[width=0.31\textwidth]{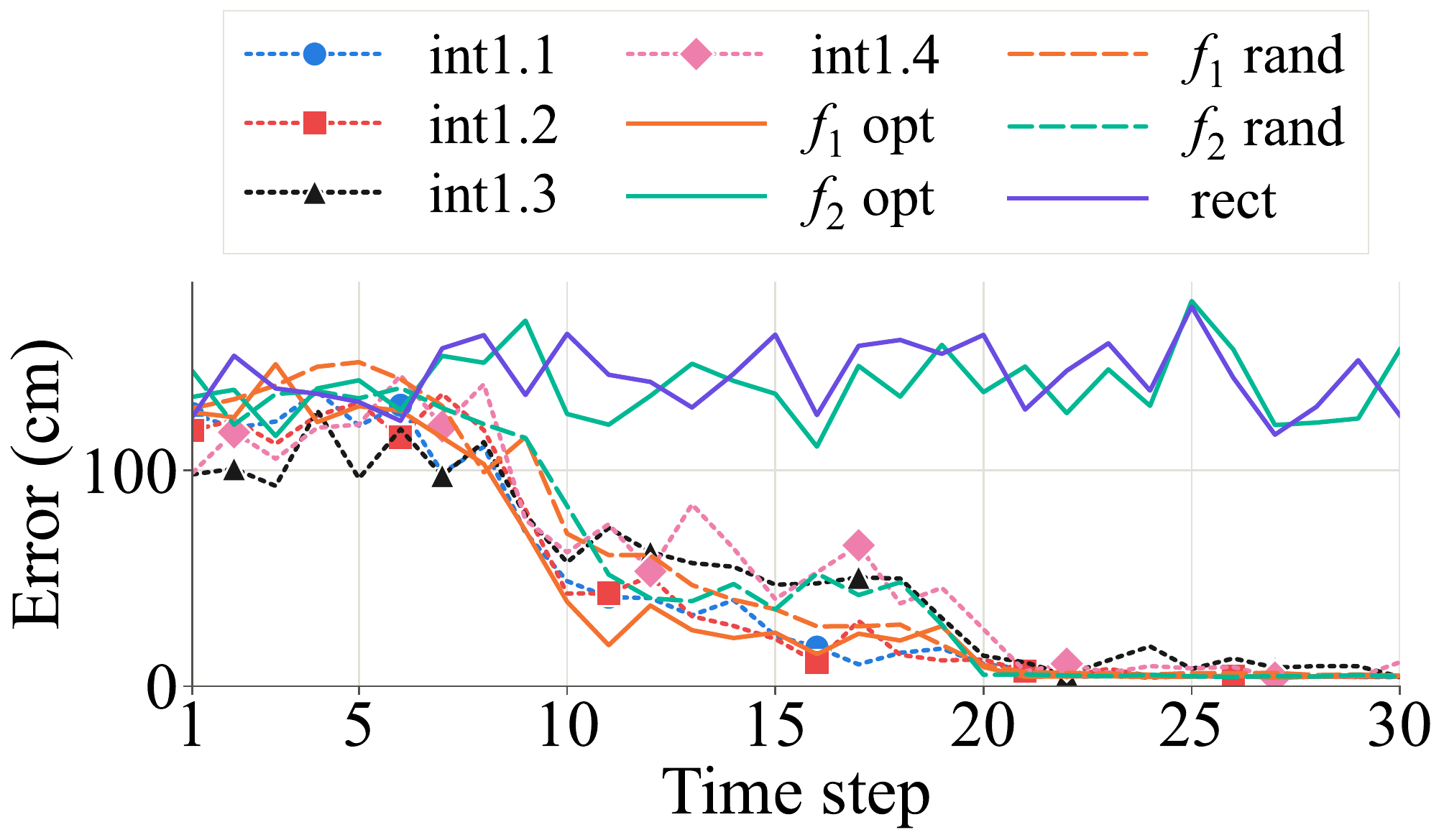}%
	\label{fig:small_ideal_time}
	}\hspace{0.02\textwidth}%
	\subfloat[No clutter.]{%
		\includegraphics[width=0.31\textwidth]{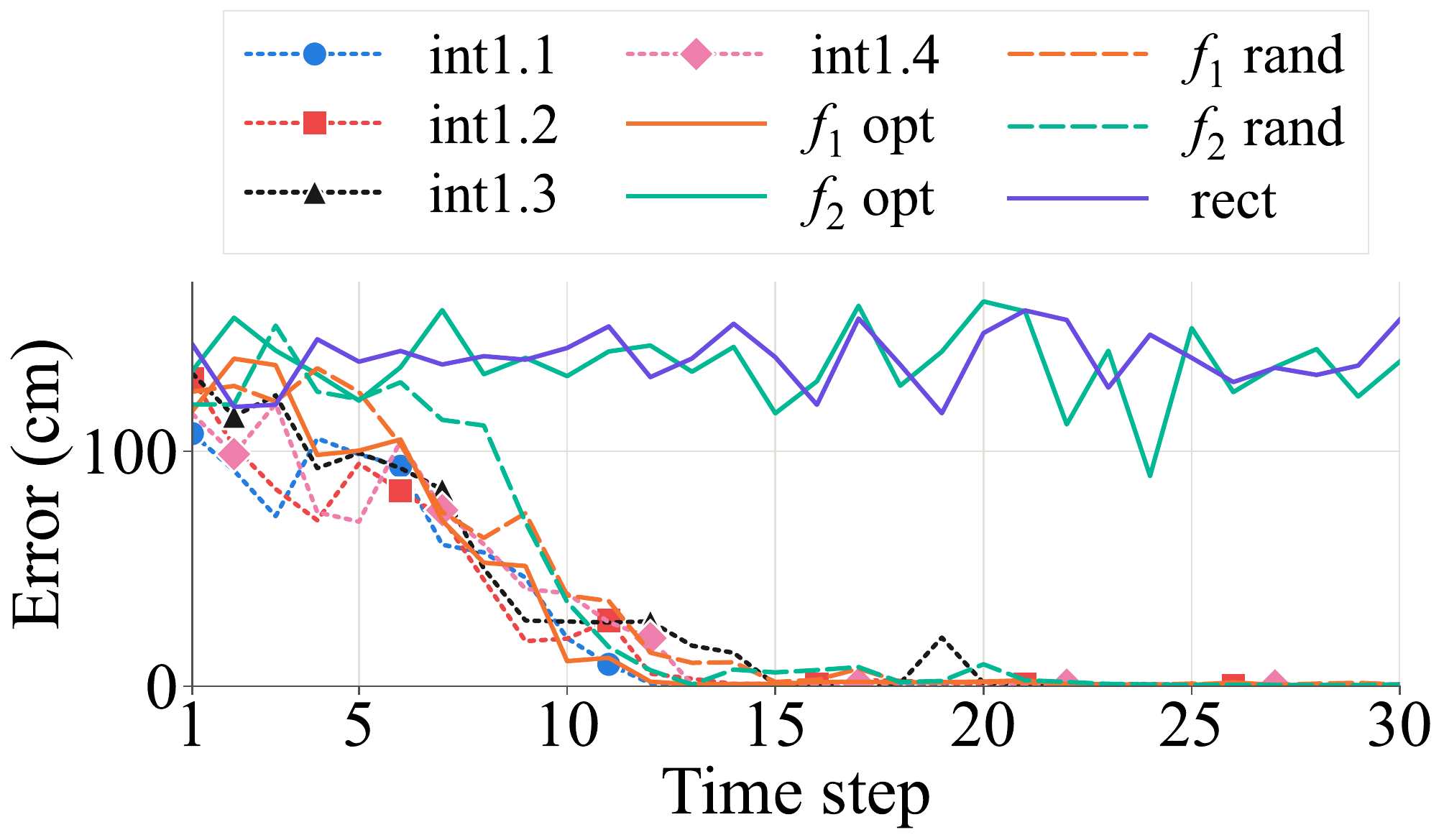}%
	\label{fig:small_freespace_time}
	}\hspace{0.02\textwidth}%
	\subfloat[Clutter.]{%
		\includegraphics[width=0.31\textwidth]{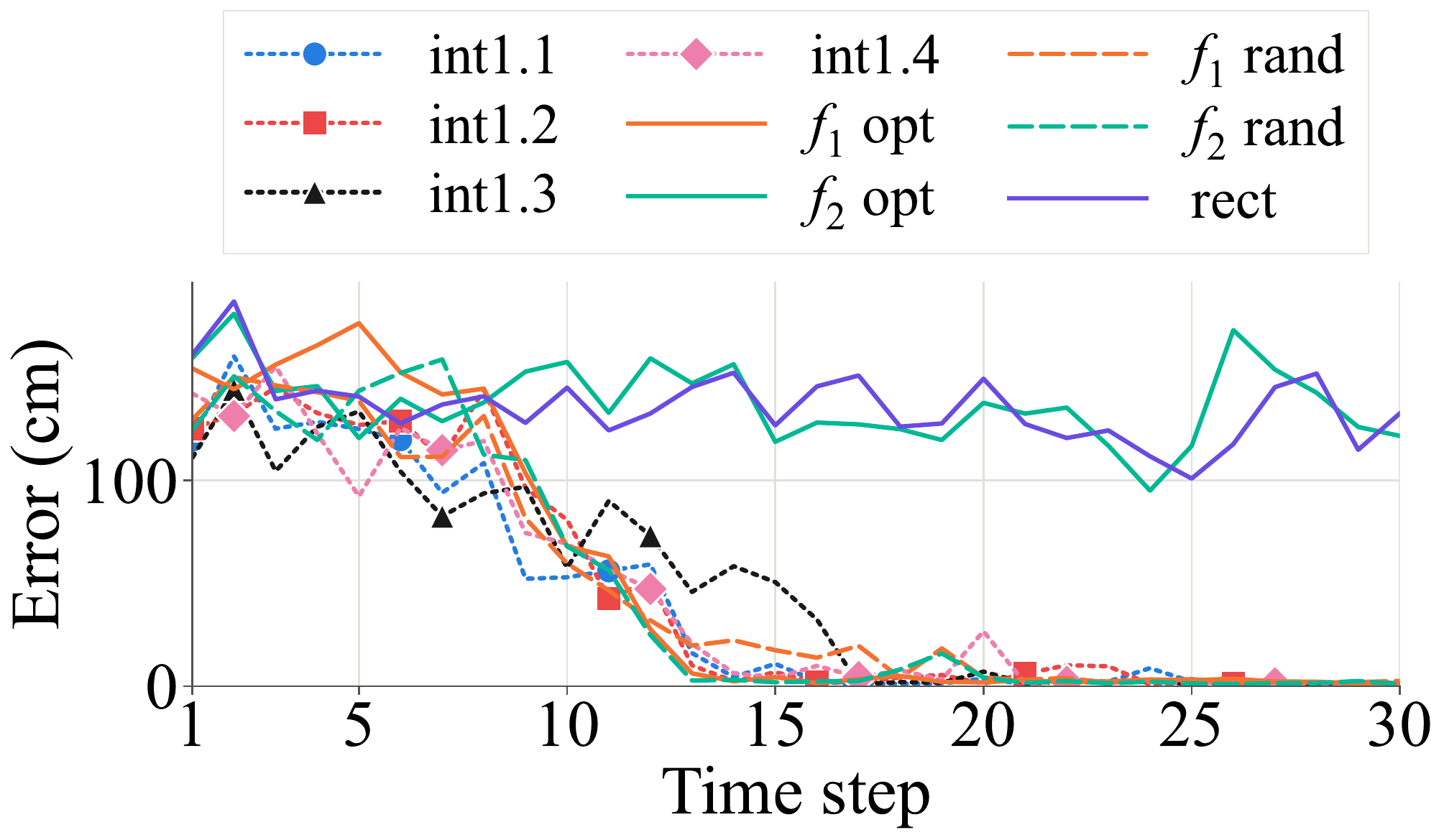}
	\label{fig:small_clutter_time}
	}

	\caption{2D positioning error over the first 30 time steps ($30\cdot\Delta t=\SI{3}{s}$) in the small room with 4 LRPs. Each curve is the mean over the 5 seeds and the 10 trajectories.}
	\label{fig:time_small}
\end{figure*}

Fig.~\ref{fig:time_small} shows the positioning error over the first 30 of these time steps.
The $f_2$ opt and rect placements produce large errors caused by ambiguities that are not resolved at any of the three levels of realism.
All other LRP placements give correct initializations.
With clutter, $f_1$ opt converges fastest.
Its mean error stays below \SI{10}{cm} from $t=13$ on, compared with $t=16$ to $t=23$ for the other placements.
Without clutter, most placements converge equally fast, between $t=11$ and $t=13$, and only int1.3 ($t=20$) and $f_1$ rand ($t=15$) are slower.
The kink in the curves around time step 10 comes from the end of the \gls{MCL}'s warm-up period over the first 10 time steps \cite{radarlrp_part1}, in which only the best four matching LRP ranges, compressed particle weights, and inflated noise standard deviations are used for positioning.

The bottom row in Fig.~\ref{fig:cdf_small} depicts the errors starting from time step 51, i.e., when the filter is in AMR tracking mode.
As in the initialization before, the \glspl{CDF} of the $f_2$ opt and rect placements saturate at around 0.5 at all three levels of realism (Figs.~\ref{fig:small_ideal_tracking}--\ref{fig:small_clutter_tracking}).
Among the other placements, $f_1$ rand is the worst.

In Table~\ref{tab:errors_loc}, $f_2$ opt and rect, which have the highest $f_1$, give by far the largest tracking errors.
The placements int1.1 to int1.4 give the lowest errors in all four statistics (mean \SI{1.05}{cm} to \SI{1.11}{cm}), followed by $f_1$ opt (\SI{1.30}{cm}) and $f_2$ rand (\SI{1.37}{cm}).

In both localization phases, the difference between the \glspl{CDF} of different \gls{LRP} placements other than $f_2$ opt and rect shrinks compared to the theoretical model when considering rD map interactions (no clutter) and clutter. LRP peak distortions from other LRPs and clutter seem to similarly bound the tracking performance. We made similar observations in Part~I \cite{radarlrp_part1}, where the experiments showed that using more LRPs does not necessarily improve the median error.

\subsubsection{Results: Medium and Large Rooms}
\begin{figure*}[h!]
	\centering

	\subfloat[Tracking: Theoretical model.]{%
		\includegraphics[width=0.31\textwidth]{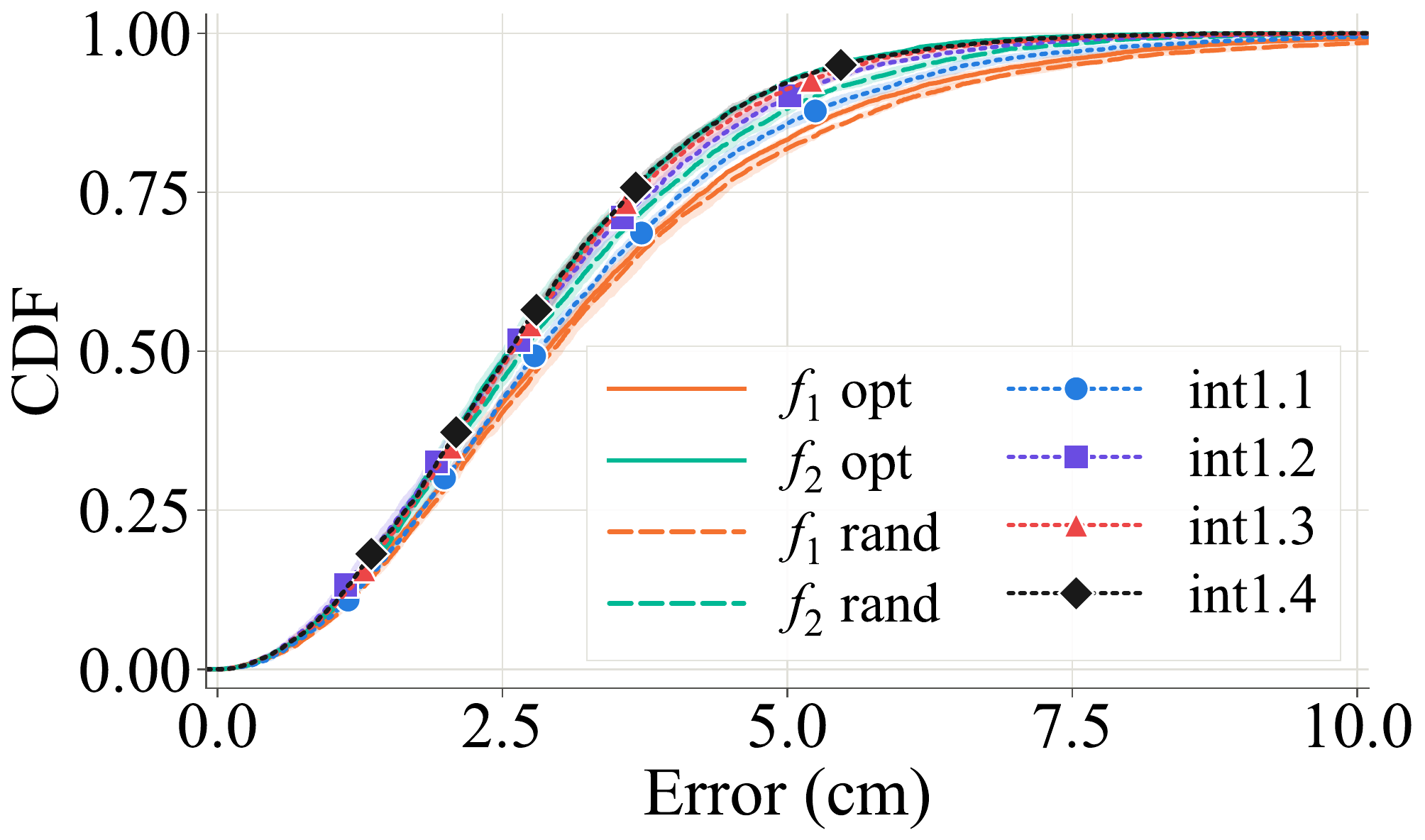}%
	\label{fig:medium_objectives_ideal}
	}\hspace{0.02\textwidth}%
	\subfloat[Tracking: No clutter.]{%
		\includegraphics[width=0.31\textwidth]{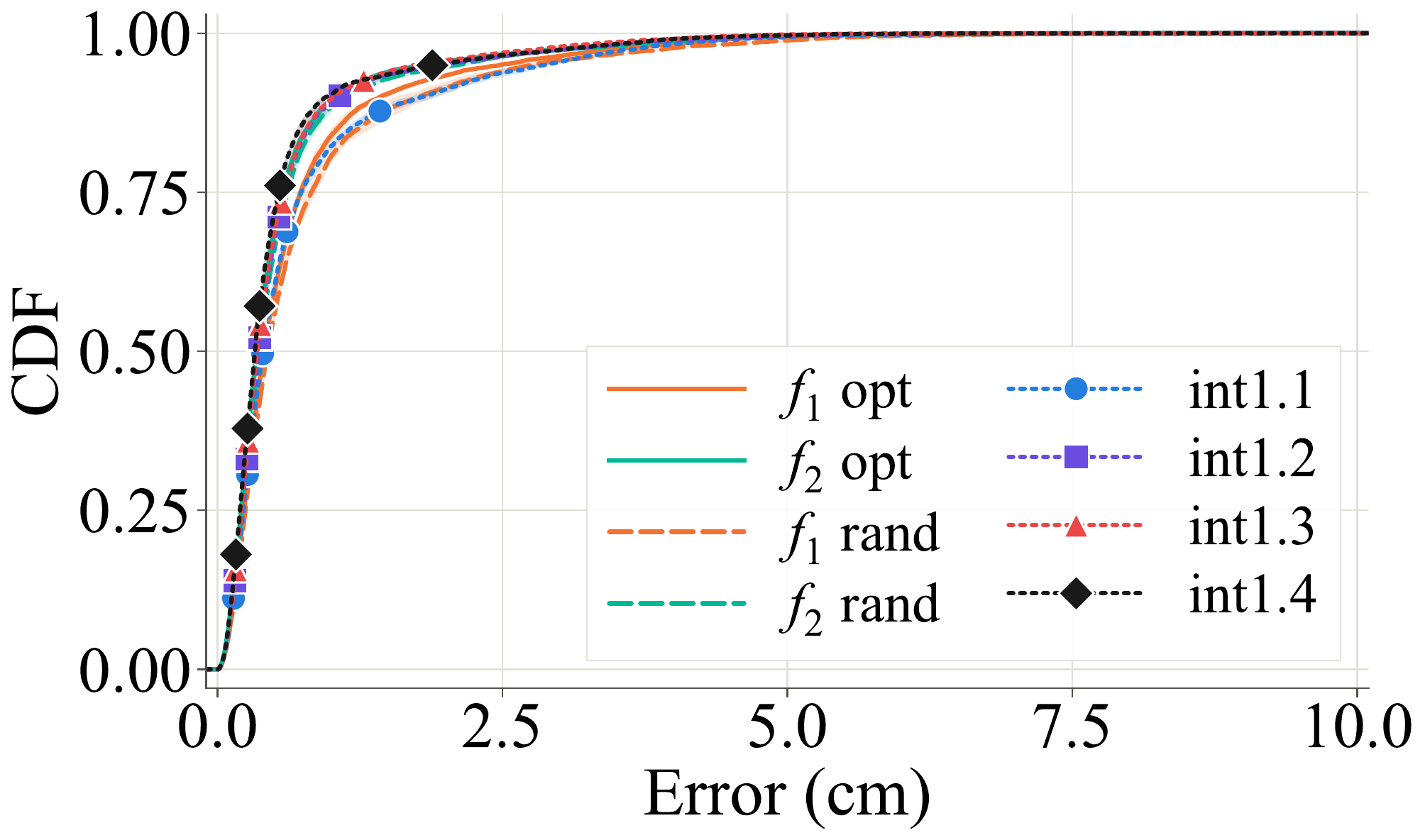}%
	\label{fig:medium_objectives_freespace}
	}\hspace{0.02\textwidth}%
	\subfloat[Tracking: Clutter.]{%
		\includegraphics[width=0.31\textwidth]{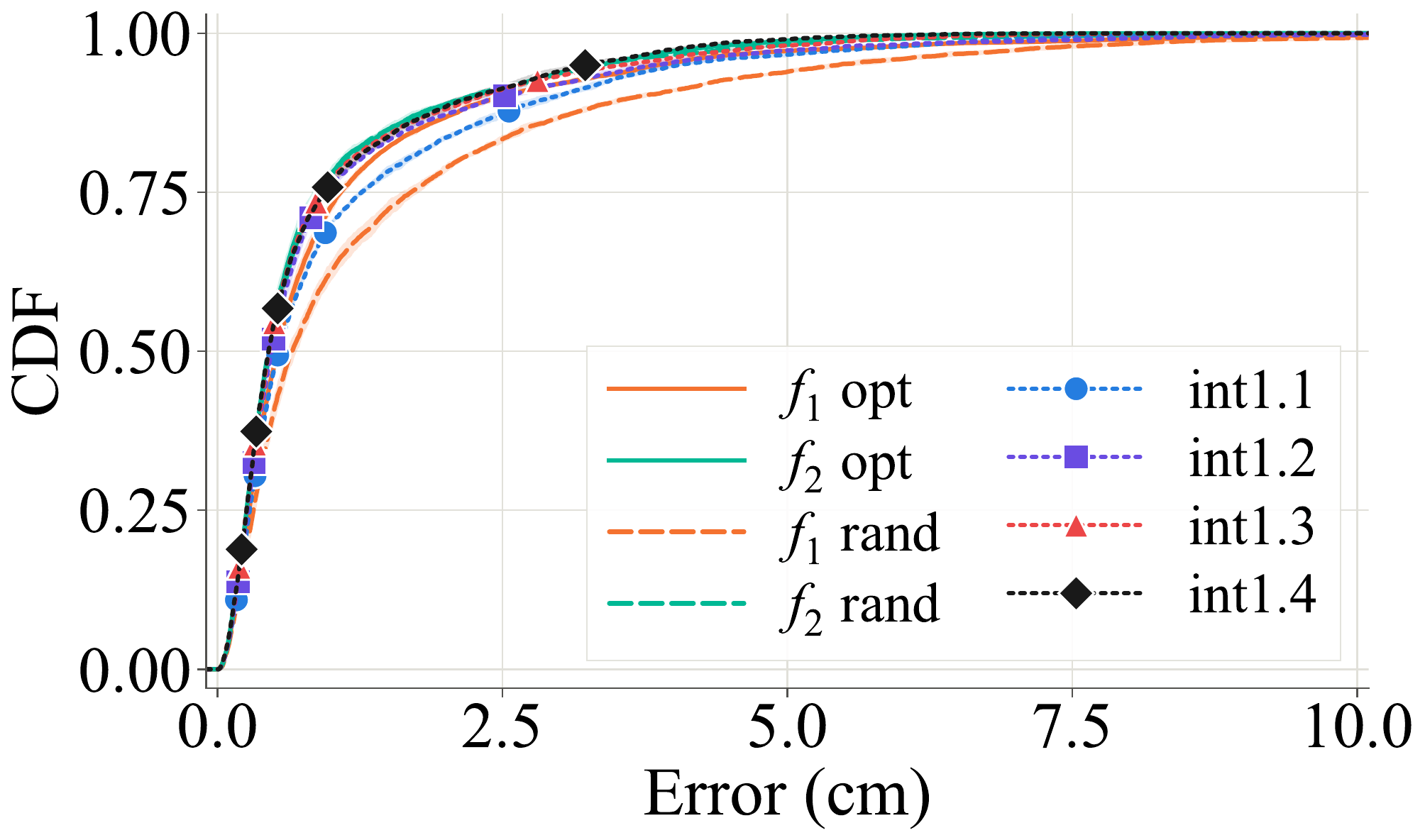}
	\label{fig:medium_objectives_lab}
	}

	\caption{\Glspl{CDF} of 2D positioning errors during tracking in the medium room with 8 LRPs. ``Int1.1'' to ``int1.4'' are the four placements with 8 LRPs selected from the non-dominated front (see Fig.~\ref{fig:pso_fronts_medium} bottom) between the best $f_1$ and $f_2$ solutions with 8 LRPs, with ``int1.1'' being closest to ``$f_1$ opt'' and ``int1.4'' being closest to ``$f_2$ opt''. Each curve is the mean over the 5 seeds, and the shaded band shows $\pm$ one standard deviation.}
	\label{fig:cdf_medium}
\end{figure*}

Fig.~\ref{fig:cdf_medium} depicts the tracking CDFs in the medium room for the evaluated LRP placements, i.e., the six placements selected from the non-dominated front with 8 LRPs in Fig.~\ref{fig:pso_fronts_medium} and the best random placements.

In all cases, a clear trend in the tracking is visible, where LRP placements with lower $f_2$ (and higher $f_1$) perform better.
With clutter, the mean error drops from \SI{1.03}{cm} for $f_1$ opt to \SI{0.84}{cm} for $f_2$ opt (see Table~\ref{tab:errors_loc}).
This is in contrast to the small room, where the placements with the lowest $f_2$ ($f_2$ opt and rect) fail. Comparing Fig.~\ref{fig:pso_small_min_f2_f1} with Fig.~\ref{fig:pso_medium_min_f2_f1}, one observes that the medium room with 8 LRPs has overall much lower ambiguity than the small room with 4 LRPs ($f_1=0.3175$ vs. $f_1=0.7692$ for $f_2$ opt, see Table~\ref{tab:errors_loc}).
The overall reduced ambiguity seems to shift the importance from the $f_1$ objective to the $f_2$ objective.

With clutter (Fig.~\ref{fig:medium_objectives_lab}), $f_2$ opt and int1.4, which is optimized strongly, but not purely for $f_2$, are the best LRP placements (see Table~\ref{tab:errors_loc}).
The placement $f_2$ opt has the lowest mean error, and int1.4 has the lowest P95 and maximum error.
In both rooms, int1.3 and int1.4 are among the best placements.
During initialization, the \gls{MCL} resolves the global ambiguity within the first 25 time steps with all eight placements. We therefore omit the initialization results of the medium room.

For the large room, our PSO found LRP placements with as few as 12 LRPs.
With random placement, finding 500 feasible LRP placements with 14 LRPs is already computationally intractable.
We therefore ran the experiments with 18 LRPs, for which finding 500 feasible random LRP placements was much faster.
Among these 500 placements, rand has both the best $f_1$ and the best $f_2$. We omit the CDFs and only list the error statistics in Table~\ref{tab:errors_loc}.
While the PSO-optimized placements have better objective values, the difference in localization performance between all LRP placements is marginal.
In Table~\ref{tab:errors_loc}, $f_1$ opt and rand give almost identical errors, whereas $f_2$ opt has an about \SI{0.1}{cm} higher mean error and the highest maximum error, mostly from two of the ten trajectories.
With 18 LRPs, low ambiguity and good LRP geometries are guaranteed almost anywhere in the room, and the performance of all placements seems to be similarly limited by LRP interactions and clutter.

\subsubsection{Summary}
Optimizing $f_1$ and $f_2$ improves AMR initialization and tracking performance, but which objective matters more depends on the room.
Our PSO produced the best LRP placements and the LRP placements with the lowest number of required LRPs.
Brute-force random placement already creates good LRP placements, but is limited to small, simple room shapes.
The good performance of random placement is partly a result of our constraints \eqref{eq:max_LRPs}--\eqref{eq:roomboundary} that enforce suitable LRP layouts with sufficient LRP coverage and distance between LRPs.
However, even with these constraints, the $f_1$ values of the 500 feasible random placements in the medium room with 8 LRPs range from 0.2597 ($f_1$ rand) to 0.9091 and the $f_2$ values from 1.3677 ($f_2$ rand) to 2.7839.
Hence, an arbitrary random LRP placement likely performs much worse than an optimized one.

LRP placements with better objective values tend to lead to better downstream localization performance.
However, the objectives do not perfectly predict it. For instance, initialization with clutter worked similarly well for $f_2$ rand and $f_1$ opt in the small room, although $f_1$ opt dominates $f_2$ rand.
Unmodeled effects seem to limit this correlation.
Neither objective captures how wall reflections and other indoor clutter, or interactions between LRPs in the rD map, degrade the LRP detection and thereby the localization \cite{radarlrp_part1}.

\section{Discussion}
\label{sec:discussion}
Several directions remain open for the LRP placement optimization.

\textbf{Objectives:}
LRPs always interact with each other in the rD map to some degree.
We already reduce these interactions with $f_1$ and with the minimum spatial distance between LRPs \eqref{eq:min_distance}.
However, this seems insufficient and requires a deeper investigation.
One could, e.g., add a third objective $f_3$ that penalizes similar LRP ranges among the $R_i$ visible LRPs in each grid element $i$. Further, the current objectives might be extended with \gls{SNR} or Doppler information.

\textbf{Optimization algorithm:}
Our \gls{VND-MO} PSO functions well, but the PSO particles might be replaced by more advanced agents in the form of deep \gls{RL}.
A comparison with other multi-objective algorithms and ablations of our extensions remain open. Since a preliminary \gls{PSO} version without the force-based models and the permutation-invariant velocity update struggled to find feasible LRP placements, similar to random placement, benchmarking against other meta-heuristic optimizers likely requires extending those algorithms with such operations.
Holes in the $\epsilon$-archives could be filled with more particles and iterations, or by merging the $\epsilon$-archives of independent PSO runs.
Integrating a local search step into the PSO might yield further refined solutions, e.g., the perfect LRP rectangle rect instead of the almost rectangular $f_2$ opt placement in the small room (Sec.~\ref{sec:exp_pso}).

\textbf{Complex room geometries:}
In the boundary condition routine (Sec.~\ref{sec:boundary_cond}), an LRP may get stuck if a wall separates it from its nearest gravitation center.
In such cases, the routine could allow the LRP to jump across the wall or directly to the gravitation center.

\textbf{Non-empty rooms:}
Racks and machinery can cause additional \gls{NLOS} conditions.
Since our room model (Sec.~\ref{sec:model}) accounts only for walls, it may overestimate the number of visible LRPs.

\section{Conclusion}
\label{sec:con}
We presented the LRP placement optimization of our \gls{CS} radar-based \gls{IPS} RadarLRP, whose passive LRP position references cannot be identified.
We formulated the LRP placement as a constrained, multi-objective optimization problem with a variable number of LRPs and two conflicting objectives $f_1$ (fingerprint ambiguity) and $f_2$ (\gls{HDOP}).
Our proposed \gls{VND-MO} \gls{PSO} algorithm fuses and extends ideas from meta-heuristic optimization and placement optimization to tackle this complex LRP placement problem.
In three rooms, it produced better LRP placements than random placement and the LRP placements with the lowest number of required LRPs.

The downstream benchmarks with raytracing-simulated baseband signals and the localization framework of Part~I \cite{radarlrp_part1} showed that LRP placements with better objective values tend to lead to better localization. The importance of each objective depends on the room.
Interactions between LRPs and with clutter in the rD maps, which our objectives do not model, limit this correlation.

Finally, our PSO may be adapted to other placement problems.
With $f_2$ (\gls{HDOP}), it can, e.g., directly optimize the position reference placement of many ranging-based indoor localization systems like \gls{UWB} systems or other radar-based backscatter systems.

\appendix[Simulated AMR Trajectories]
\begin{figure*}[h!]
	\centering
	\subfloat[Small room.]{%
		\includegraphics[width=0.31\textwidth]{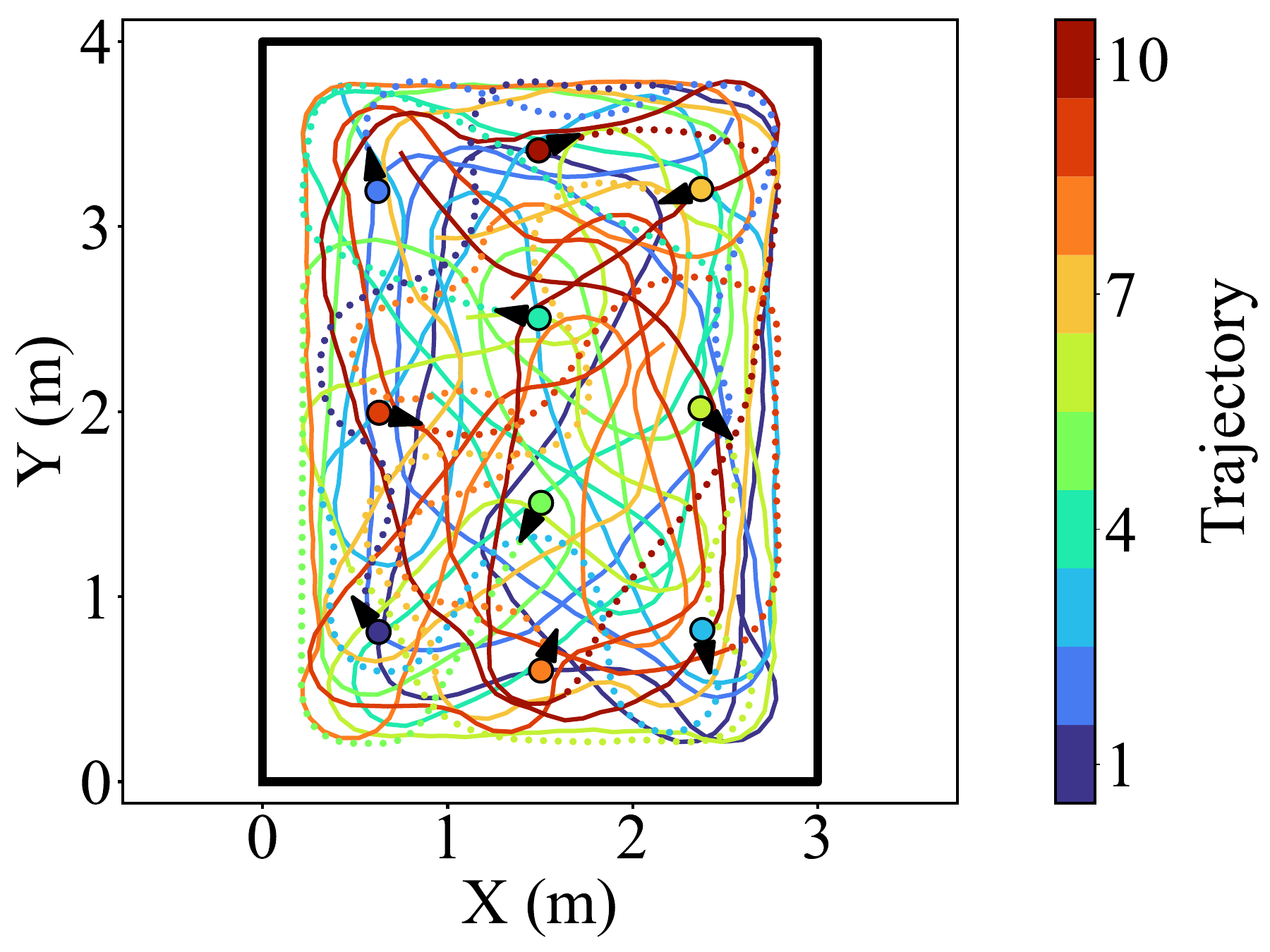}%
		\label{fig:trajectories_small}
	}\hspace{0.02\textwidth}%
	\subfloat[Medium room.]{%
		\includegraphics[width=0.31\textwidth]{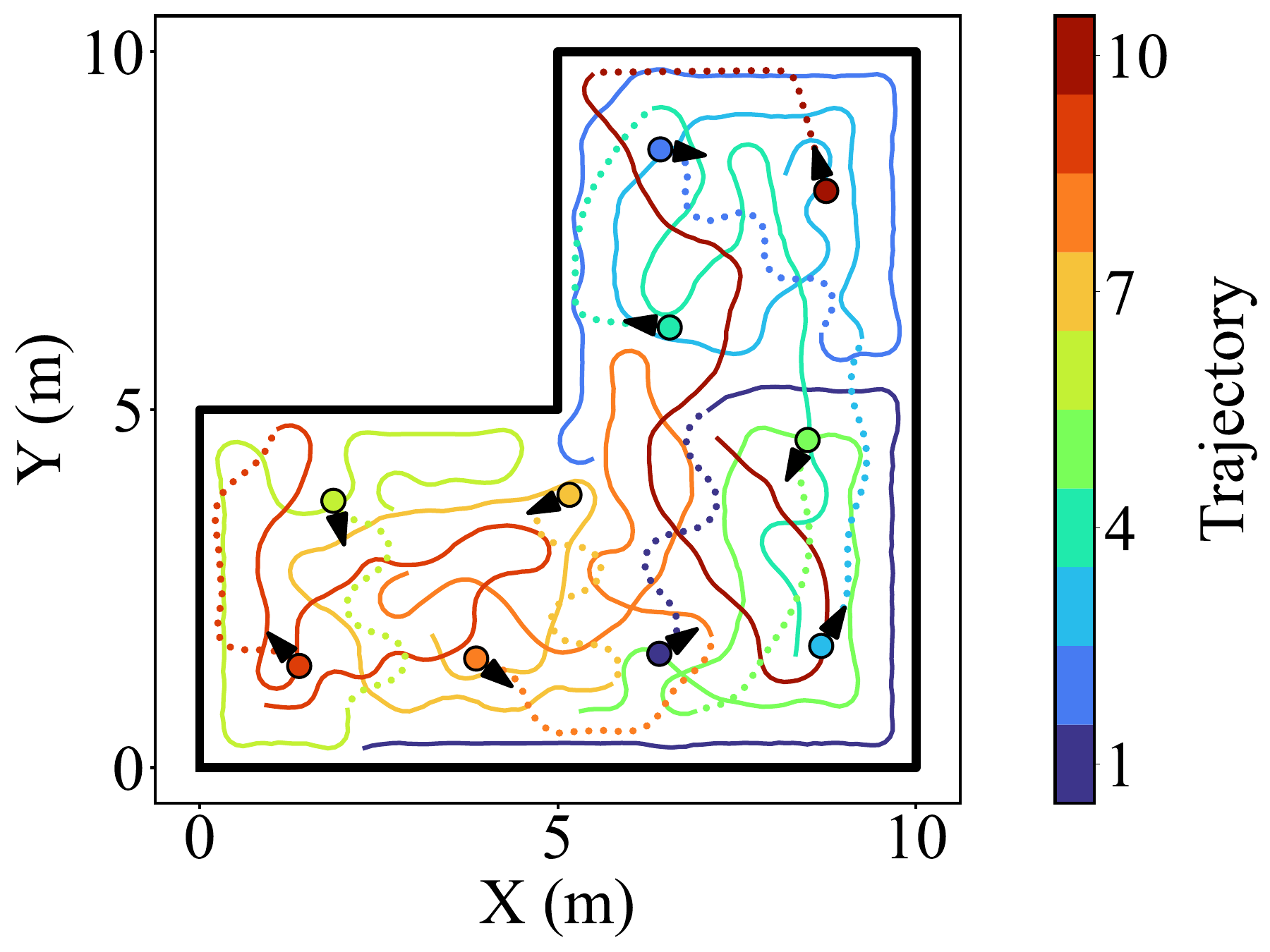}%
		\label{fig:trajectories_medium}
	}\hspace{0.02\textwidth}%
	\subfloat[Large room.]{%
		\includegraphics[width=0.31\textwidth]{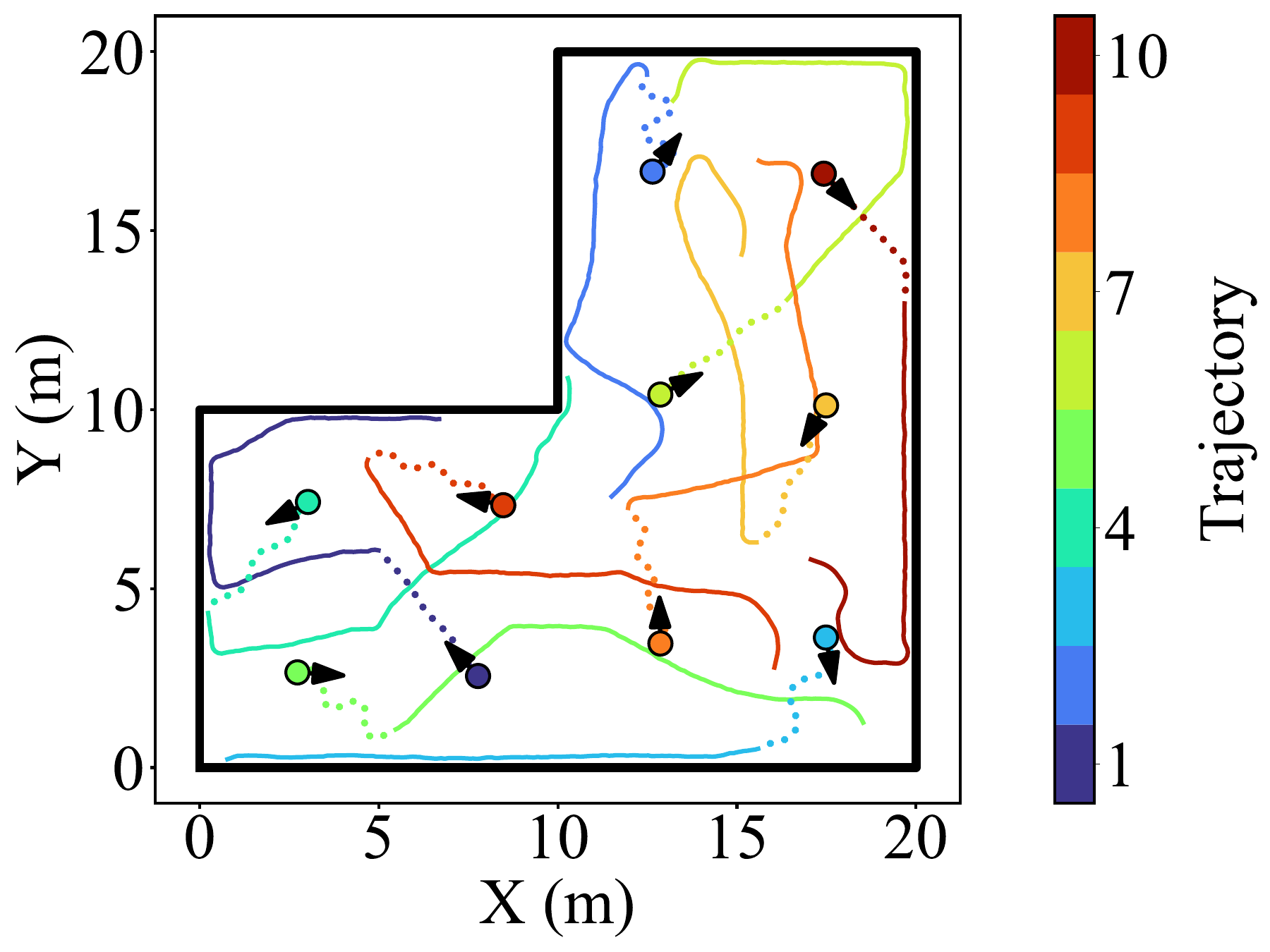}
		\label{fig:trajectories_large}
	}
	\caption{The 10 simulated AMR trajectories per room. Dots mark the start positions and arrows the start headings. Dotted lines show the first 50 time steps (initialization) and solid lines the 150 evaluated time steps (tracking). Each trajectory has its own color.}
	\label{fig:trajectories}
\end{figure*}
Fig.~\ref{fig:trajectories} shows the 10 simulated AMR trajectories per room of Experiment~2 (Sec.~\ref{sec:exp_loc}).
Part~I \cite{radarlrp_part1} uses the same trajectories in the medium room.
The first 50 time steps of a trajectory (dotted) form its initialization phase, in which the \gls{MCL} resolves the global ambiguity, and the remaining 150 time steps (solid) are evaluated during tracking.
The trajectories are planned such that the start positions are spread evenly over the room, the start headings evenly over the full circle, and the driving styles of the initialization phases range from straight to weaving.

\section*{Acknowledgment}
We thank our colleague Pascal Schlachter for his initial work on the RadarLRP system.

The authors acknowledge that ChatGPT and Claude were used to test ideas in code, to extend and review the published repository, for additional literature research, and to draft and improve text in all sections.
The authors reviewed and edited all generated text and code and take full responsibility for the content of this article.

\section*{References}
\bibliographystyle{IEEEtran}
\bibliography{ref}
\vspace{11pt}
\begin{IEEEbiography}[{\includegraphics[width=1in,height=1.25in,clip,keepaspectratio]{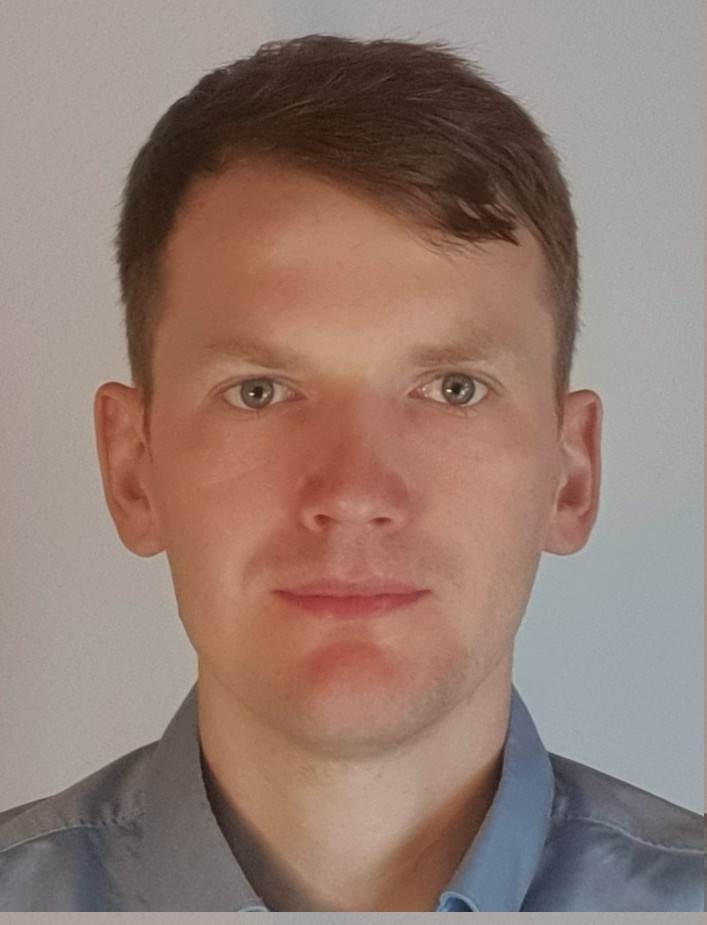}}]{Sven Hinderer}
	received the B.Sc. and M.Sc. degrees in electrical engineering and information technology from the University of Stuttgart in 2015 and 2018, respectively. From 2019 to 2022, he was with Fraunhofer FHR, Wachtberg, Germany, studying the application of deep learning in passive surveillance. Since 2022, he has been with the Institute of Signal Processing and System Theory, University of Stuttgart, Germany, pursuing his Ph.D. in low-cost indoor localization. His research interests include localization and tracking, machine learning, radar, audio, and computer vision.
\end{IEEEbiography}
\begin{IEEEbiography}[{\includegraphics[width=1in,height=1.25in,clip,keepaspectratio]{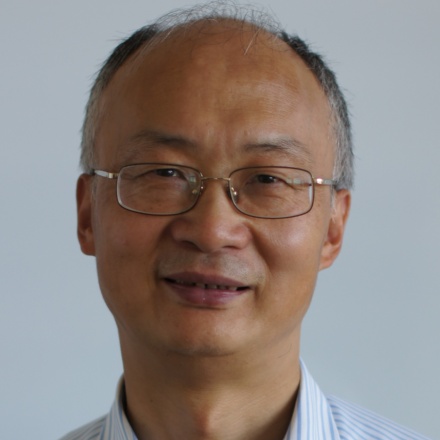}}]{Bin Yang}(Senior Member, IEEE) received the
	Dipl.-Ing. and Ph.D. degrees in electrical engineering in Germany. He is a Full Professor and
	the head of the Institute of Signal Processing and System Theory, University of Stuttgart,
	Germany. His research interests include methods
	and algorithms of statistical signal processing,
	machine learning, and in particular deep learning.
	The research spectrum covers discriminative models, generative models, self-supervised learning,
	domain adaptation, anomaly detection, and causal reasoning, in connection
	with a variety of applications like medical imaging, autonomous driving,
	radar, speech, localization, and semiconductor test.
\end{IEEEbiography}

\end{document}